\documentclass[11pt]{article}

\usepackage[letterpaper, margin=1in]{geometry}
\usepackage[T1]{fontenc}
\usepackage[utf8]{inputenc}
\usepackage{lmodern}          %
\usepackage{sourcesanspro}    %
\usepackage{microtype}
\usepackage{latexsym}
\usepackage{amsmath}
\usepackage{amssymb}
\usepackage{xspace}
\usepackage{graphicx}
\usepackage[table]{xcolor}     %
\usepackage{booktabs}
\usepackage{multirow}
\usepackage{array}
\usepackage{arydshln}         %
\usepackage{adjustbox}        %
\usepackage{pgfplots}         %
\pgfplotsset{compat=1.18}
\usepgfplotslibrary{groupplots}  %
\usepackage{tikz}             %
\usetikzlibrary{positioning, arrows.meta, fit, backgrounds}
\usepackage[most]{tcolorbox}  %
\usepackage{titlesec}
\usepackage[titles]{tocloft}
\usepackage[font=small, labelfont={sf,bf}, labelsep=quad, skip=6pt]{caption}
\usepackage{natbib}
\usepackage[section]{placeins}  %
\usepackage{flafter}             %

\definecolor{ai2pink}{HTML}{F0529C}       %
\definecolor{ai2teal}{HTML}{105257}       %
\definecolor{ai2dark}{HTML}{0A2B35}       %
\definecolor{ai2link}{HTML}{407579}       %
\definecolor{ai2green}{HTML}{0FCB8C}
\definecolor{ai2purple}{HTML}{B11BE8}
\definecolor{ai2beige}{HTML}{FBF4EE}      %
\definecolor{ai2pinklight}{HTML}{FBECF3}  %

\titleformat{\section}{\sffamily\Large\bfseries\color{ai2dark}}{\thesection}{0.75em}{}
\titleformat{\subsection}{\sffamily\large\bfseries\color{ai2dark}}{\thesubsection}{0.75em}{}
\titleformat{\subsubsection}{\sffamily\normalsize\bfseries\color{ai2teal}}{\thesubsubsection}{0.75em}{}
\titleformat{\paragraph}[runin]{\sffamily\normalsize\bfseries\color{ai2dark}}{}{0pt}{}
\titlespacing*{\paragraph}{0pt}{6pt plus 2pt minus 1pt}{0.6em}
\newtcolorbox{ai2abstract}{enhanced, colback=ai2beige, colframe=ai2beige, boxrule=0pt, arc=3pt,
  left=14pt, right=14pt, top=10pt, bottom=10pt,
  overlay={\node[anchor=north east, inner sep=0pt]   %
           at ([xshift=-14pt, yshift=-11pt]frame.north east) {\includegraphics[height=15pt]{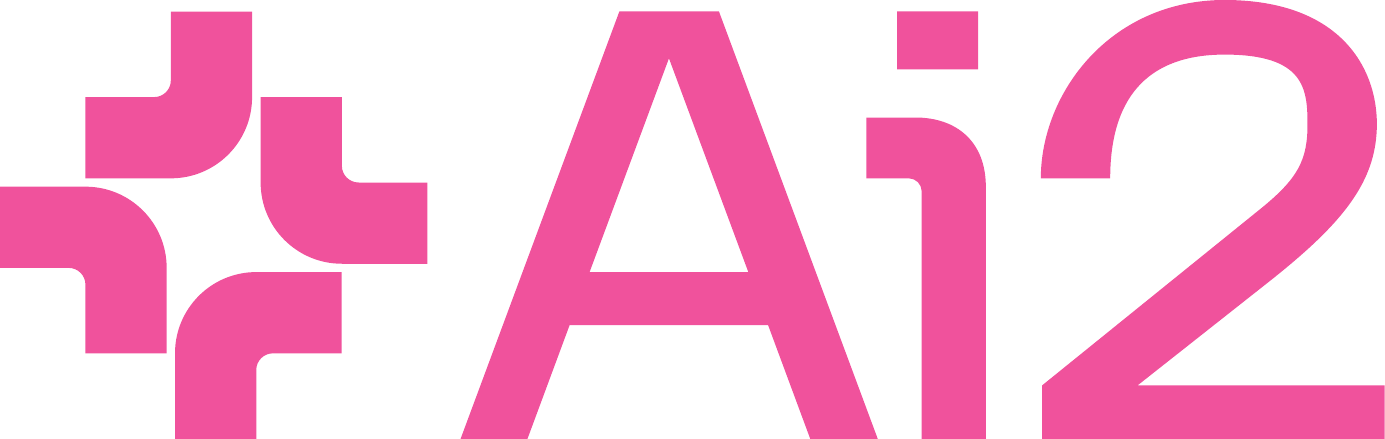}};}}
\renewenvironment{abstract}{\begin{ai2abstract}{\sffamily\bfseries\large\color{ai2dark}Abstract\par}\vspace{4pt}}{\end{ai2abstract}}

\usepackage[colorlinks=true, linkcolor=ai2link, citecolor=ai2link, urlcolor=ai2link]{hyperref}
\AtBeginDocument{\color{ai2dark}}
\newcommand{\specterthree}{SPECTER3\xspace}
\newcommand{\spectertwo}{SPECTER2\xspace}
\newcommand{\suite}{SPECTER-Bench\xspace}   %
\newcommand{\zerank}{zerank-2\xspace}
\newcommand{\harrier}{harrier-0.6B\xspace}

\colorlet{revcolor}{black}
\newcommand{\rev}[1]{{#1}}
\definecolor{unfcolor}{HTML}{B11BE8}
\newcommand{\unf}[1]{{#1}}
\colorlet{latecolor}{black}
\newcommand{\latenew}[1]{{#1}}

\newcommand{\ntraintasks}{11\xspace}
\newcommand{\ndev}{28\xspace}
\newcommand{\ntest}{54\xspace}

\begin{document}

\newcommand{\titleicon}[1]{\raisebox{-0.2\height}{\includegraphics[height=1.15em]{figures/icons/#1}}}
\thispagestyle{plain}
\begin{flushleft}
  {\sffamily\bfseries\fontsize{30}{36}\selectfont\color{ai2pink}\specterthree\par}
  \vspace{6pt}
  {\sffamily\Large Embeddings for scientific search and patent retrieval
\par}
  \vspace{8pt}
  {\sffamily\bfseries Shriya~Atmakuri\textsuperscript{*}, Dany~Haddad\textsuperscript{*}, Varsha~Kishore, Aryeh~Tiktinsky, Doug~Downey, Sergey~Feldman, Amanpreet~Singh\textsuperscript{*}\par}
  \vspace{4pt}
  {\small Allen Institute for AI \quad \texttt{shriyaa@allenai.org}\par}
  \vspace{6pt}
  {\small
  \begin{tabular}{@{}c@{\hspace{4pt}}>{\sffamily\bfseries}l l@{}}
    \titleicon{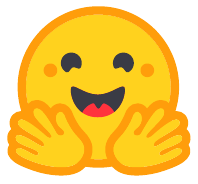} & Models: & \href{https://huggingface.co/collections/allenai/specter3}{allenai/specter3} \\
    \titleicon{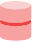} & Data: & \href{https://huggingface.co/datasets/allenai/specter-bench}{allenai/specter-bench} \\
    \titleicon{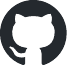} & Code: & \href{https://github.com/allenai/specter3}{github.com/allenai/specter3} \\
  \end{tabular}\par}
\end{flushleft}
\begingroup\renewcommand{\thefootnote}{}\footnotetext{\textsuperscript{*}Core contributors.\quad We used Claude Opus 5.5 (Anthropic) to assist in writing this report.}\endgroup
\vspace{2pt}  %

\begin{abstract}
Embedding-based retrieval of scientific documents powers literature search, recommendation, and reviewer matching. \texttt{\spectertwo}, released in 2023, is still one of the most popular models for these tasks. Since then, embedding models built on large language models, trained with instructions, and capable of handling longer contexts have moved the field forward. We introduce \texttt{\specterthree}, a family of embedding models for scientific papers and patents at 270M (small), 0.6B (base/late) and 4B (large) parameters, accompanied by \texttt{\suite}, a collection of \ntraintasks training tasks, along with \ndev development and \ntest test sets. We source the query-candidate pairs from Asta research-assistant usage logs, the Semantic Scholar paper and patent citation graphs as well as public datasets. We supplement the hard negatives mined during construction with BM25 candidates for each query, and further remove likely false negatives using a learned cross-encoder (for training sets) or relabeling with \texttt{GPT-6.1} (for evaluation sets). A carefully constructed recipe ladder and ablations on the development sets measure what each training decision contributes: hard and in-batch negatives, first stage false negative filtering, distillation with a strong cross encoder teacher, per-task teacher gating, and a second stage teacher-based row selection. On the ranking task, \texttt{\specterthree-base} gains .065 nDCG@10 over its base model on the trained tasks and .033 on held-out tasks, and is .107 ahead of \texttt{\spectertwo} overall. In fact, our smaller trained models are on par or better than the larger general embedding baselines, as evident when comparing \texttt{\specterthree-base} (.828) with \texttt{Octen-Embedding-4B} (.822) and \texttt{\specterthree-small} (.802) with \texttt{\harrier} (.792). \texttt{\specterthree-large} matches its reranker teacher on the trained tasks (.843 vs .839) but lags on held-out tasks (.901 vs .934). In whole-corpus retrieval, \texttt{\specterthree-base} gets a recall@100 of .824 against .796 for its base model, and \texttt{\specterthree-large} (.838) leads every embedder. With Matryoshka training and quantization, \texttt{\specterthree-base}'s 1,024-bit binary codes (128 bytes per paper, recall@100 .802) outperform the float embeddings of the current production model that serves Semantic Scholar's snippet search API (.774, 4 KB per paper). \texttt{\specterthree-late}, a multi-vector model trained from \texttt{pplx-embed-v2-late} on the same data and teacher, rises from \latenew{.771} to \latenew{.824} nDCG@10 on the test sets, level with \texttt{\specterthree-base} (\latenew{.828}): training on \texttt{\suite} helps a multi-vector model \latenew{more than} a single-vector one. We present a comprehensive analysis of our data curation and training design and also release the models, the data, and the evaluation code.
\end{abstract}

\clearpage
\setcounter{tocdepth}{3}
\begingroup\linespread{0.93}\selectfont  %
\tableofcontents
\endgroup
\clearpage

\section{Introduction}
\label{sec:intro}

Embeddings of scientific documents are used in tasks that require papers to be retrieved at scale: literature search and recommendation, claim evidence support, reviewer assignment, author disambiguation, and, increasingly, patent search. With the advent of research agents, these also power the search APIs used by the agents for retrieval. Models trained specifically for this domain with citation signals, namely,  \spectertwo \citep{singh2023scirepeval} and SciNCL \citep{ostendorff2022scincl}, remain widely used for tasks such as reviewer matching \citep{openreview_affinity_scores}, author disambiguation \citep{subramanian2021s2and}, and paper recommendation feeds.

The field of representation learning has evolved considerably since \spectertwo. Current models start from decoder LLMs pre-trained on large volumes of data, then further train on large scale query-candidate pairs with natural-language task instructions. Smaller models are distilled from stronger teachers, can process context in the order of thousands of tokens, and are trained for accuracy even when compressed \citep{qwen3emb2025, gemini2025emb, jina5, embeddinggemma2025}. General-purpose embedding models trained with these techniques already outperform \spectertwo on scientific retrieval (\S\ref{sec:main}). Recent work fine-tunes these models for individual scientific tasks and reports gains on those tasks \citep{zheng2026citerag,pandey2026muses,jung2026cpr,liner2026academic,lyu2026syntra}, but evidence of whether domain-specific training improves modern embedding models across a broad set of scientific tasks, including held-out ones, is still incomplete.

Three problems make this evidence challenging to obtain.  First, \textbf{training data is noisy}: hard negatives mined from citation graphs, search, or retrieval runs often contain documents that are in fact relevant, and training on them teaches the model the wrong signal \citep{nvretriever2024, hardneg2025}. Second, \textbf{evaluation data is similarly noisy}: relevance labels derived from citations or clicks are incomplete, so a model that retrieves an uncited but ultimately relevant paper is penalized. Finally, \textbf{training recipes are reported as a whole}: technical reports usually combine many components at once, so it is unclear which ones carry the gains, and gains on the training tasks often do not transfer to held-out tasks.

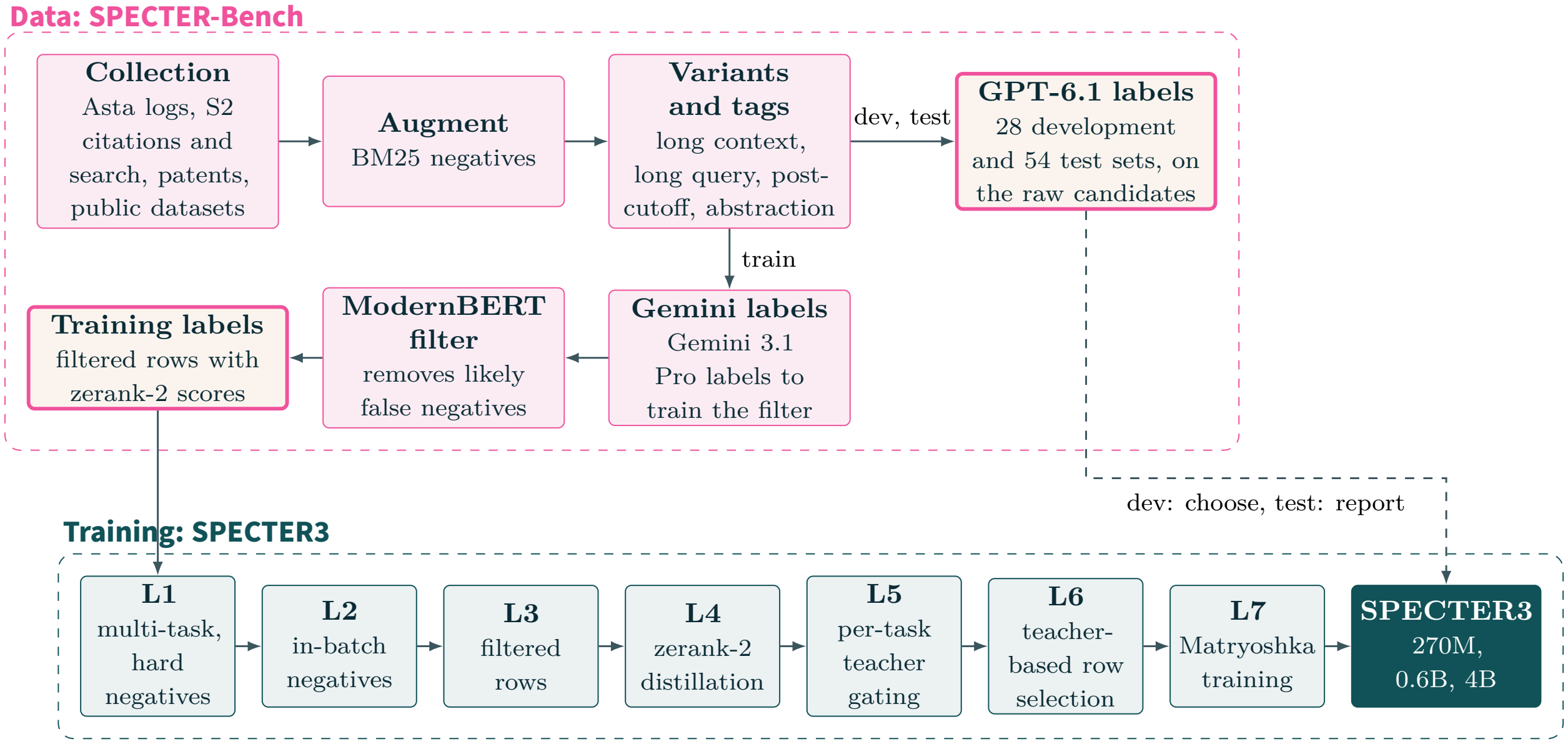
\begin{figure}[!tbp]
  \centering
  \resizebox{\textwidth}{!}{%
  \begin{tikzpicture}[
      font=\footnotesize,
      box/.style={draw, rounded corners=2pt, align=center, minimum height=11mm, inner sep=2.5pt, text=ai2dark},
      dbox/.style={box, text width=26mm, minimum height=15mm, draw=ai2pink, fill=ai2pinklight},
      tbox/.style={box, text width=16mm, minimum height=14mm, draw=ai2teal, fill=ai2teal!8},
      obox/.style={box, text width=28mm, draw=ai2pink, fill=ai2beige, very thick},
      mbox/.style={box, text width=20mm, minimum height=14mm, draw=ai2teal, fill=ai2teal, text=white},
      arr/.style={-{Latex[length=1.6mm]}, semithick, draw=ai2dark!80},
      grp/.style={dashed, rounded corners=5pt, inner sep=2.5mm},
      glab/.style={anchor=south west, font=\sffamily\small\bfseries, inner sep=1.5pt}]
    \node[dbox] (col) {\textbf{Collection}\\{\scriptsize Asta logs, S2 citations and search, patents, public datasets}};
    \node[dbox, right=5mm of col] (aug) {\textbf{Augment}\\{\scriptsize BM25 negatives}};
    \node[dbox, right=5mm of aug] (var) {\textbf{Variants and tags}\\{\scriptsize long context, long query, post-cutoff, abstraction}};
    \node[obox, right=12mm of var] (gpt) {\textbf{GPT-6.1 labels}\\{\scriptsize \ndev development and \ntest test sets, on the raw candidates}};
    \node[dbox, below=7mm of var] (gem) {\textbf{Gemini labels}\\{\scriptsize Gemini 3.1 Pro labels to train the filter}};
    \node[dbox] (fil) at (aug |- gem) {\textbf{ModernBERT filter}\\{\scriptsize removes likely false negatives}};
    \node[obox] (trl) at (col |- gem) {\textbf{Training labels}\\{\scriptsize filtered rows with \zerank scores}};
    \draw[arr] (col) -- (aug);
    \draw[arr] (aug) -- (var);
    \draw[arr] (var) -- node[above, font=\scriptsize] {dev, test} (gpt);
    \draw[arr] (var) -- node[right, font=\scriptsize] {train} (gem);
    \draw[arr] (gem) -- (fil);
    \draw[arr] (fil) -- (trl);
    \coordinate (t0) at (col |- trl.south);
    \node[tbox, below=19mm of t0] (l1) {\textbf{L1}\\{\scriptsize multi-task, hard negatives}};
    \node[tbox, right=3mm of l1] (l2) {\textbf{L2}\\{\scriptsize in-batch negatives}};
    \node[tbox, right=3mm of l2] (l3) {\textbf{L3}\\{\scriptsize filtered rows}};
    \node[tbox, right=3mm of l3] (l4) {\textbf{L4}\\{\scriptsize \zerank distillation}};
    \node[tbox, right=3mm of l4] (l5) {\textbf{L5}\\{\scriptsize per-task teacher gating}};
    \node[tbox, right=3mm of l5] (l6) {\textbf{L6}\\{\scriptsize teacher-based row selection}};
    \node[tbox, right=3mm of l6] (l7) {\textbf{L7}\\{\scriptsize Matryoshka training}};
    \node[mbox, right=3mm of l7] (mod) {\textbf{\specterthree}\\{\scriptsize 270M, 0.6B, 4B}};
    \foreach \a/\b in {l1/l2, l2/l3, l3/l4, l4/l5, l5/l6, l6/l7, l7/mod} \draw[arr] (\a) -- (\b);
    \draw[arr] (trl.south) -- ++(0,-4mm) -| (l1.north);
    \coordinate (ylow) at ([yshift=-6mm]gem.south);
    \draw[arr, dashed] (gpt.south) -- (gpt.south |- ylow) -| node[pos=0.25, below=1pt, font=\scriptsize] {dev: choose, test: report} (mod.north);
    \begin{scope}[on background layer]
      \node[grp, draw=ai2pink, fit=(col)(aug)(gem)(fil)(var)(trl)(gpt)] (gd) {};
      \node[grp, draw=ai2teal, fit=(l1)(l2)(l3)(l4)(l5)(l6)(l7)(mod)] (gt) {};
    \end{scope}
    \node[glab, text=ai2pink] at (gd.north west) {Data: \suite};
    \node[glab, text=ai2teal] at (gt.north west) {Training: \specterthree};
  \end{tikzpicture}}%
  \caption{\suite curation and \specterthree training pipeline. \emph{Data} (top): we collect the tasks, add BM25 negatives and the long-input, post-cutoff and abstraction variants; the training rows are cleaned by a ModernBERT false-negative filter trained on Gemini labels, while every development and test set is relabeled by GPT-6.1 on its augmented, unfiltered candidates (\S\ref{sec:bench}). \emph{Training} (bottom): the recipe ladder, in which each step adds to the previous one (\S\ref{sec:training}); the released models are L7 at three sizes, retrained on the released training data. Development sets choose every option and checkpoint; test sets only report the final models.}
  \label{fig:pipeline}
\end{figure}

We introduce \specterthree, a family of embedding models for scientific papers and patents, and \suite, the collection of tasks that we compiled to train and evaluate them. Figure~\ref{fig:pipeline} shows the pipeline and Table~\ref{tab:tasks} shows a breakdown of \suite, which consists of both symmetric (document-to-document) and asymmetric (query-to-document) retrieval tasks.
We source \ntraintasks training tasks, 8 of which come from Ai2's Asta research-assistant usage logs, Semantic Scholar's paper and patent citation graph links, search clicks, and author disambiguation. \rev{The remaining three come from existing public datasets.} We supplement the negatives with candidates mined with BM25 in most tasks, remove likely false negatives from training rows with a ModernBERT cross-encoder filter, and relabel the raw development and test set candidates with GPT-6.1, so that models are scored against judged relevance. We then train \specterthree with \rev{an} InfoNCE contrastive objective over hard and in-batch negatives, along with distillation from the \zerank reranker \citep{zerank2, zelo2025}, and ablate the contribution of each component in a controlled ladder of training runs, each adding to the previous step and trained from the same base model.

We organize the study around the research questions in Table~\ref{tab:rqs}. Our main findings are:
\begin{itemize}
  \item \textbf{In-batch negatives are essential.} On the development sets they give the largest gain (.024 nDCG@10) and overturn the held-out loss of training on hard negatives alone \rev{($-$.011 against the base model becomes $+$.010)}; false-negative filtering adds .005 and reranker distillation .008 on held-out tasks (\S\ref{sec:ladder}).
  \item \textbf{The gains generalize.} On the test sets \specterthree-base improves on its base model by .065 on the trained tasks, .033 on the held-out tasks and .020 on the test-only sets (\S\ref{sec:main}).
  \item \textbf{The student reaches its teacher except on held-out tasks.} \specterthree-large matches \zerank on the trained tasks (.843 vs .839) and the test-only sets (.829 vs .831) but trails it on the held-out tasks (.901 vs .934) (\S\ref{sec:main}).
  \item \textbf{Small models and quantization go a long way.} Each \specterthree model is on par with or ahead of general embedders several times its size, training adds less at 4B than at 0.6B ($+$.023 vs $+$.037 over the base model), and \specterthree-base's 128-byte binary codes score .802 for recall@100, against .824 for its float embeddings and .796 for its untrained base (\S\ref{sec:compression}).
\end{itemize}

\begin{table}[!htbp]
  \centering
  \small
  \begin{tabular}{@{}l p{0.70\columnwidth} l@{}}
    \toprule
    & Research question & \S \\
    \midrule
    RQ1 & Do modern embedders beat \spectertwo on scientific and patent tasks, and how far are they from rerankers? & \ref{sec:main} \\
    RQ2 & Does training on our data improve both the trained tasks and held-out tasks? & \ref{sec:main} \\
    RQ3 & Which parts of the loss matter: hard negatives, in-batch negatives, false-negative masking? & \ref{sec:ladder}, \ref{sec:choices} \\
    RQ4 & Are in-batch false negatives worth masking? & \ref{sec:ladder}, \ref{sec:choices} \\
    RQ5 & What does the reranker teacher add through distillation, row selection and per-task gating? & \ref{sec:ladder}, \ref{sec:choices} \\
    RQ6 & Does training on long-context rows and abstraction queries help? & \ref{sec:choices}, \ref{sec:abstractions} \\
    RQ7 & Do task instructions matter, and should symmetric tasks be prompted? & \ref{sec:choices} \\
    RQ8 & How do model size and compression (Matryoshka, binary) trade off? & \ref{sec:main}, \ref{sec:compression} \\
    RQ9 & Do gains hold on queries after the training cutoff, and how much do the test sets overlap with the training data? & \ref{sec:temporal} \\
    RQ10 & How long should candidate documents be: passages or whole papers? & \ref{sec:longctx} \\
    RQ11 & Does training on our data help a late-interaction (multi-vector) model, and does it beat a single vector? & \rev{\ref{sec:late}} \\
    \bottomrule
  \end{tabular}
  \caption{Research questions and the sections that answer them.}
  \label{tab:rqs}
\end{table}

\noindent Our contributions are:
\begin{enumerate}
  \item \suite: \ntraintasks training tasks with BM25-augmented, higher quality filter-cleaned negatives, and \ndev development and \ntest test sets covering scientific papers and patents, relabeled with \mbox{GPT-6.1} (\S\ref{sec:bench}).
  \item A controlled recipe ladder and comprehensive design-choice ablations on the development sets that isolate the effect of each training component on trained and held-out tasks (\S\ref{sec:ablations}).
  \item \specterthree models at 270M, 0.6B and 4B parameters, with Matryoshka and binary variants, that improve on \spectertwo and their base models (\S\ref{sec:specter3}, \S\ref{sec:main}).
  \item Test-set results under various settings -- ranking and whole-corpus retrieval, by domain, training cutoff, aggregation for sets of papers, long contexts, abstraction queries, compressed embeddings and late interaction (\S\ref{sec:results}).
\end{enumerate}

\section{Related Work}
\label{sec:related}

\paragraph{Scientific document embeddings}
Citation-informed contrastive learning has been the standard recipe for scientific document embeddings: SPECTER fine-tunes SciBERT \citep{beltagy2019scibert} on citation triplets \citep{cohan2020specter}, SciNCL samples positives and negatives from citation-graph neighborhoods \citep{ostendorff2022scincl}, and SPECTER2 adds task-format adapters trained on the SciRepEval benchmark \citep{singh2023scirepeval}. More recent work adapts language models to science and technology more broadly \citep{indus2024, scitbert2026}, learns semantic rather than citation similarity from LLM-generated summaries \citep{semcse2025}, or unifies paper-to-paper and question-to-paper retrieval in one space \citep{unifar2026}. %
\specterthree differs from this work in three ways: it starts from instruction-tuned LLM embedders rather than SciBERT, it trains on query-to-paper and query-to-passage tasks drawn from real research-assistant usage alongside citation tasks, and it is evaluated on relevance labels re-collected with an LLM rather than on citation proxies alone.  Other recent work fine-tunes strong general embedding models toward single scientific tasks \citep{zheng2026citerag,pandey2026muses,jung2026cpr,liner2026academic,lyu2026syntra}.  By contrast, we target task-independent scientific embedding models, and we train across 11 tasks and evaluate on held-out tasks.

\paragraph{Patent embeddings and retrieval}
Patent retrieval has its own datasets and models. PatentMatch pairs patent claims with prior-art passages \citep{risch2020patentmatch}; PaECTER applies SPECTER-style citation training to patents \citep{ghosh2024paecter}; PatenTEB collects 15 retrieval, classification, paraphrase and clustering tasks (2.06M examples) and trains the patembed family \citep{patenteb2025}; DAPFAM evaluates in- and out-of-domain prior-art retrieval at the patent-family level \citep{dapfam2025}; and Sophia-Bench tests 12 query types over 10K queries \citep{qaecter2026}. A recent study questions patent-specific models: general-purpose embedders outperform patent-specific ones on CLEF-IP \citep{clefip2026}; see \citet{patentsurvey2024} for a survey. SciTBERT's PatRepEval evaluates papers and patents together \citep{scitbert2026}. \specterthree trains one model on both papers and patents, including patent-to-paper citations, and reports a patent slice separately.

\paragraph{Rerankers and deciders}
Cross-encoder rerankers remain stronger than bi-encoders at ranking a candidate pool. zerank-2 \citep{zerank2} is trained with zELO \citep{zelo2025}, which converts pairwise relevance judgments from an ensemble of LLMs into ELO-style scores and distills them into a reranker. LLM ``decider'' models such as pplx-decider \citep{pplxdecider2026} answer whether a query should return a candidate. We use zerank-2 as the teacher for distillation and for training-row selection, and report zerank-2, pplx-decider and their ensemble as a ceiling.

\paragraph{Training modern embedding models}
Current general-purpose embedders start from decoder LLMs and combine large-scale weakly supervised pre-training with curated fine-tuning and instructions \citep{qwen3emb2025, gemini2025emb, embeddinggemma2025, jina5, kalm2025, kalmv2, nvembed2024}. Our base models, harrier \citep{harrier2026} and Octen \citep{octen2026}, follow this approach. False negatives among mined hard negatives are a known failure mode, handled by positive-aware mining thresholds \citep{nvretriever2024}, guide-model masking of in-batch negatives \citep{gistembed2024}, or LLM relabeling of training data \citep{hardneg2025, arhn2026}. Distilling cross-encoder scores into bi-encoders \citep{listwisekd2025, bixse2025} is the main way to transfer reranker quality. For deployment, Matryoshka training makes embeddings truncatable \citep{mrl2022}, though many models are already robust to moderate truncation \citep{mrlornot2026}, and quantization-aware training targets int8 and binary indexes \citep{pplxv1}. For long documents, contextual and late-chunking approaches embed passages with document context \citep{latechunking2024, conteb2025, pplxv2ctx}. \specterthree combines a ModernBERT false-negative filter, reranker distillation and Matryoshka training, and measures each piece's contribution in one controlled ladder (\S\ref{sec:ladder}).

\section{\suite}
\label{sec:bench}
\label{sec:data}

\suite contains \ntraintasks training tasks, \ndev development and \ntest test sets covering scientific papers and patents (Table~\ref{tab:tasks}). Every task has the same format: a query (or anchor document), one positive document and a list of negatives. Figure~\ref{fig:pipeline} (top) shows how we build it: we collect the tasks, add BM25 negatives, create long-input, post-cutoff and abstraction variants, remove likely false negatives from the training rows with a learned filter, and relabel the development and test sets with GPT-6.1 on their unfiltered candidates.

\subsection{Why a new benchmark}
\label{sec:bench-why}

SciRepEval \citep{singh2023scirepeval} is the standard benchmark for scientific document embeddings and the training data of \spectertwo. Most of its tasks compare papers with papers through citation, co-view and metadata signals. Six things have changed since it was built.

\paragraph{Age and new training data.} SciRepEval no longer separates current models well. The eleven models we score on both, \specterthree included, span .787--.840 on SciRepEval against .682--.867 on the science test sets of \suite, and fine-tuning on \suite moves SciRepEval by at most .006 (\S\ref{sec:domain}).

\paragraph{Retrieval for research assistants.} Systems built on retrieval-augmented generation, such as Ai2 Scholar QA \citep{singh2025scholarqa} and Paper Finder \citep{bragg2026astabench}, retrieve passages for user queries, claims and long requests, not only similar papers. \suite therefore includes these real world tasks along with paper similarity.

\paragraph{Real usage.} Four training tasks (quote, paper, statement and abstractive descriptions) and two kinds of variant (three sets: whole-paper quote, long-query quote and long-query paper) come from the usage logs of these assistants, so the queries are the ones users actually ask.

\paragraph{Variants.} Three variants test additional settings the original sets do not: \emph{long context}, where each candidate passage is replaced by its whole paper; \emph{agentic retrieval}, where queries carry the search criteria a search agent generated based on a user's request; and \emph{training contamination}, through test splits that cover papers and queries from after the training cutoff for citations, patent citations, search and MeSH (\texttt{\_out}).

\paragraph{Label quality.} Relevance derived from citations, clicks or quotes is incomplete, and mined negatives are often relevant. We clean the training negatives with a learned filter and relabel the development and test sets with GPT-6.1 (\S\ref{sec:data-clean}, \S\ref{sec:data-labels}).

\paragraph{Patents and abstraction.} Patent citations and PatentMatch are training tasks, and PatenTEB and PatRepEval are test-only sets. The abstractive-descriptions task asks for passages about a member of a class that the query names only by the class (``a kinase inhibitor'' instead of a specific drug), and a tag on the quote test set separates such abstract queries from specific ones.

 We release only text we are allowed to share; for external sets without a redistribution license we release scripts that rebuild the data from the original source. Training rows have hard negatives, drawn from the same neighborhood as the positive rather than at random. Each training task contributes at most 100K rows. To test generalization, a large portion of the evaluation comes from tasks we never train on.

\subsection{Tasks}
\titleformat{\subsubsection}{\sffamily\normalsize\bfseries\color{ai2dark}}{\thesubsubsection}{0.75em}{}  %
\subsubsection{Trained tasks}
\label{sec:data-tasks}

\begin{table}[!htbp]
  \centering
  \footnotesize
  \setlength{\tabcolsep}{3.5pt}
  \renewcommand{\arraystretch}{0.93}
  \begin{adjustbox}{max width=\linewidth}
  \begin{tabular}{@{}l l r r r r r r r r@{}}
    \toprule
    & & \multicolumn{2}{c}{Train} & \multicolumn{3}{c}{Dev} & \multicolumn{3}{c}{Test} \\
    \cmidrule(lr){3-4} \cmidrule(lr){5-7} \cmidrule(l){8-10}
    Task & Source & Inst. & Q. & Inst. & Q. & Neg. & Inst. & Q. & Neg. \\
    \midrule
    \rowcolor{ai2beige}\multicolumn{10}{@{}l}{\textit{Trained tasks}} \\ \midrule
    Quote & Asta logs & 66.5K\rlap{$^{\dagger}$} & 3.5K & 7.9K & 506 & 6.7 & 8.5K & 531 & 6.8 \\
    Paper & Asta logs & 62.3K & 9.1K & 7K & 544 & 7.3 & 7.5K & 532 & 7.1 \\
    Statement$^{s}$ & Asta logs & 100K & 64.7K & 7.9K & 4.4K & 11.2 & 9.8K & 4.7K & 9.5 \\
    Abstractive descriptions & Asta logs, rewritten & 100K & 31.1K & 3.2K & 552 & 10.4 & 3.3K & 549 & 10.5 \\
    Citations$^{s}$ & S2 citation graph & 100K & 89.8K & 3.5K & 249 & 44.2 & 3.5K & 247 & 44.2 \\
    \quad \texttt{\_out} &  &  &  & 3.6K & 249 & 43.2 & 3.7K & 248 & 43.7 \\
    Search & S2 search logs & 99.7K & 66.3K & 477 & 246 & 17.4 & 511 & 249 & 18.2 \\
    \quad \texttt{\_out} &  &  &  & 568 & 250 & 16.9 & 570 & 248 & 16.5 \\
    Patent citations$^{s}$ & S2 patent data & 100K & 83K & 3.9K & 250 & 39.8 & 3.7K & 250 & 40.3 \\
    \quad \texttt{\_out} &  &  &  & 2.1K & 250 & 39.4 & 2.2K & 246 & 39.0 \\
    PatentMatch & \citet{risch2020patentmatch} & 36.3K & 3.2K & 4.2K & 406 & 16.8 & 5.6K & 420 & 23.5 \\
    QASPER & \citet{dasigi2021qasper} & 2.1K & 2.1K & 656 & 500 & 20.2 & 824 & 500 & 20.6 \\
    BELB & \citet{garda2023belb} & 84.8K & 84.8K & 487 & 487 & 26.6 & 486 & 486 & 24.6 \\
    S2AND$^{s,\ell}$ & \citet{subramanian2021s2and} & 76.1K & 76.1K & 8.9K & 8.9K & 18.1 & 9.1K & 9.1K & 17.8 \\
    \noalign{\vskip 2pt}\cdashline{1-10}[1pt/2pt]\noalign{\vskip 3pt}
    Quote, long context & Asta logs + full text & -- & -- & 2.8K & 406 & 4.0 & 2.8K & 394 & 3.8 \\
    Long-query paper & Paper Finder criteria & -- & -- & 1K & 128 & 8.7 & 797 & 124 & 11.0 \\
    Long-query quote & Paper Finder criteria & -- & -- & 2K & 189 & 7.0 & 2.5K & 225 & 7.1 \\
    \midrule
    \textit{Subtotal: 17 dev / 17 test sets} &  & 827.7K & 513.6K & 60.2K & 18.5K & 18.0 & 65.4K & 19.1K & 17.9 \\
    \midrule
    \rowcolor{ai2beige}\multicolumn{10}{@{}l}{\textit{Held-out tasks}} \\ \midrule
    MDCR$^{s}$ & \citet{medic2022mdcr} &  &  & 888 & 496 & 10.1 & 927 & 493 & 11.3 \\
    MeSH$^{s}$ & \citet{lipscomb2000mesh} &  &  & 2.4K & 246 & 8.6 & 2.4K & 247 & 8.5 \\
    \quad \texttt{\_out} &  &  &  & 2.4K & 247 & 8.8 & 2.4K & 248 & 8.8 \\
    GSRM$^{s,\ell}$ & \citet{stelmakh2023gsrm} &  &  & 500 & 500 & 18.9 & -- & -- & -- \\
    MIR & \citet{mir2025} &  &  & 108 & 108 & 15.8 & 221 & 221 & 17.6 \\
    SciFact & \citet{wadden2020scifact} &  &  & 209 & 209 & 35.9 & -- & -- & -- \\
    HealthVer & \citet{sarrouti2021healthver} &  &  & 965 & 160 & 32.2 & 1.1K & 181 & 31.5 \\
    CURE & \citet{cure2025} &  &  & 7.8K & 200 & 38.8 & 6.8K & 200 & 39.2 \\
    BioASQ answers & \citet{krithara2023bioasq} &  &  & 3.3K & 232 & 44.3 & 6.2K & 250 & 44.1 \\
    BioASQ Synergy papers & \citet{krithara2023bioasq} &  &  & 7.8K & 398 & 44.6 & 9.3K & 386 & 46.0 \\
    BioASQ Synergy snippets & \citet{krithara2023bioasq} &  &  & 9.6K & 395 & 46.9 & 11.7K & 385 & 47.9 \\
    \midrule
    \textit{Subtotal: 11 dev / 9 test sets} &  &  &  & 35.9K & 3.2K & 37.5 & 40.9K & 2.6K & 39.4 \\
    \midrule
    \rowcolor{ai2beige}\multicolumn{10}{@{}l}{\textit{Test-only sets}} \\ \midrule
    LitSearch & \citet{ajith2024litsearch} &  &  &  &  &  & 538 & 500 & 18.8 \\
    RELISH & \citet{brown2019relish} &  &  &  &  &  & 7.1K & 500 & 5.6 \\
    SciDocs & \citet{cohan2020specter} &  &  &  &  &  & 2.5K & 500 & 29.0 \\
    NFCorpus & \citet{boteva2016nfcorpus} &  &  &  &  &  & 12.3K & 323 & 47.7 \\
    TREC-COVID & \citet{voorhees2020treccovid} &  &  &  &  &  & 24.7K & 50 & 39.5 \\
    TREC BioGen & \citet{trecbiogen2024} &  &  &  &  &  & 819 & 488 & 18.0 \\
    LR-Bench (2 sets)$^{\ell}$ & \citet{rate2026} &  &  &  &  &  & 644 & 644 & 19.8 \\
    ADHTEB (4 cohorts, pooled) & \citet{adams2025adhteb} &  &  &  &  &  & 215 & 215 & 23.4 \\
    PatenTEB (8 sets) & \citet{patenteb2025} &  &  &  &  &  & 4.9K & 3.9K & 20.7 \\
    PatRepEval (11 sets) & \citet{scitbert2026} &  &  &  &  &  & 70.5K & 5.1K & 8.8 \\
    \midrule
    \textit{Subtotal: 28 test sets} &  &  &  &  &  &  & 124.1K & 12.2K & 19.6 \\
    \midrule
    \textbf{Total: 28 dev / 54 test sets} &  & 827.7K & 513.6K & 96.2K & 21.7K & 25.3 & 230.4K & 33.9K & 22.6 \\
    \bottomrule
  \end{tabular}
  \end{adjustbox}
  \caption{Tasks in \suite, counted on the released data (\S\ref{sec:data-eval}). An instance (\emph{Inst.}) is a query--positive pair with its negatives, filtered for false negatives by the learned filter in training (\S\ref{sec:data-clean}) and by GPT-6.1 relabeling in development and test (\S\ref{sec:data-labels}). \emph{Q.}: distinct queries. \emph{Neg.}: mean negatives per instance. Training uses the 828K released instances, each with 10 negatives, for one epoch (\S\ref{sec:impl}); $^{\dagger}$33.5K quote instances are seen twice, so quote contributes 100K and the epoch 862K. In the whole-corpus setting (\S\ref{sec:data-eval}) a test query ranks the combined candidates of its split plus a pool judged by GPT-6.1; false negatives (documents judged as relevant as the positive) count as relevant and borderline ones are left out. Long-form variants are evaluation sets only; \texttt{\_out} rows are post-cutoff splits; grouped rows pool several sets (negatives weighted by instances). $^{s}$symmetric task (no instruction). $^{\ell}$profile-based (list-mode) evaluation.}
  \label{tab:tasks}
\end{table}

\paragraph{Research-assistant logs.} Four tasks originate from the usage logs of Asta, Ai2's research-assistant platform (Scholar QA and Paper Finder). \emph{Quote} pairs a user query with a paper passage the assistant quoted or cited as most relevant, and \emph{paper} (also called \emph{paper search}) does the same at the level of paper abstracts; it is distinct from \emph{search}, which pairs Semantic Scholar search queries with the papers users clicked. \emph{Statement} pairs two passages that support the same claim. \emph{Abstractive descriptions} rewrites real queries so that a concrete entity is replaced by its group (``a kinase inhibitor'' instead of a drug's name), and asks for a passage about a member of that group. Negatives are passages or papers the assistant retrieved but did not cite.

\paragraph{Semantic Scholar.} \emph{Citations} pairs a paper with a paper it cites, with negatives from the citation graph's neighborhood and from random papers. \emph{Search} pairs a search query with a clicked result, where unclicked results are deemed to be negatives. 

\paragraph{Patents.}
\emph{Patent citations} pairs a patent with the papers and patents it cites or that cite it. \emph{PatentMatch} \citep{risch2020patentmatch} pairs a patent claim with the prior art an examiner cited against it.

\paragraph{External tasks.} \emph{QASPER} \citep{dasigi2021qasper} asks for the paragraph of a paper that answers a question about it. \emph{BELB} \citep{garda2023belb} links a biomedical entity mention to its UMLS knowledge-base entry. \emph{S2AND} \citep{subramanian2021s2and} pairs an author's profile with another paper by the same author.

\paragraph{Variants.} Two variants of the log tasks test longer inputs. \emph{Long context} replaces each quoted passage with its whole paper. \emph{Long query} appends the search criteria that Paper Finder generated based on the user's request, which makes queries about 5x longer.
\subsubsection{Evaluation tasks}
\titleformat{\subsubsection}{\sffamily\normalsize\bfseries\color{ai2teal}}{\thesubsubsection}{0.75em}{}  %
\paragraph{Held-out sets.} Eleven development sets, nine of which also have a test split, come from datasets we never train on. \emph{MDCR} \citep{medic2022mdcr} is citation recommendation across fields of study: given a paper, find a paper it cites, with negatives from the same field. It is close to our citations task with hard negatives chosen from multiple baselines. \emph{MeSH} pairs a PubMed paper with another paper that shares one of its major MeSH descriptors \citep{lipscomb2000mesh}; its \texttt{\_out} splits use anchor papers from after the training cutoff. In \emph{GSRM} \citep{stelmakh2023gsrm}, the query is a reviewer's profile (their own papers), and the positive is the paper the reviewer rated closer to their expertise. \emph{MIR} \citep{mir2025} retrieves the papers that inspired a paper's method, given a description of the paper's research problem. \emph{SciFact} \citep{wadden2020scifact} retrieves abstracts that support or refute a scientific claim, and \emph{HealthVer} \citep{sarrouti2021healthver} retrieves evidence sentences for COVID-19 health claims. \emph{CURE} \citep{cure2025} retrieves passages that answer clinical questions. The three BioASQ sets \citep{krithara2023bioasq} answer biomedical questions under three candidate settings: exact answers, papers and snippets. GSRM and SciFact have no test split. The dev splits of these tasks were used to evaluate and tune our design choices (\S\ref{sec:choices}).

\paragraph{Test-only sets.} The test split adds 28 sets that have no development split. Nine are science sets. \emph{LitSearch} \citep{ajith2024litsearch} asks literature-search questions about machine learning and NLP papers. \emph{RELISH} \citep{brown2019relish} is a paper recommendation task that ranks biomedical papers by their relevance to a seed paper, as judged by the seed paper's authors. \emph{SciDocs} \citep{cohan2020specter} retrieves papers related to a paper's title. \emph{NFCorpus} \citep{boteva2016nfcorpus} retrieves medical papers for short nutrition questions, and \emph{TREC-COVID} \citep{voorhees2020treccovid} retrieves COVID-19 papers for expert-written topics. \emph{TREC BioGen} \citep{trecbiogen2024} retrieves the PubMed papers that support a claim statement. The two \emph{LR-Bench} sets \citep{rate2026} match papers and reviewers treating one as query and the other as candidate and vice-versa (paper-centric and reviewer-centric), and \emph{ADHTEB} \citep{adams2025adhteb} maps the variables of Alzheimer's disease cohort studies, such as questionnaire items, to concepts of a common data model. The other 19 are patent sets. The eight \emph{PatenTEB} sets \citep{patenteb2025} are three prior-art retrieval sets of increasing difficulty in terms of sub-field overlap between anchor and candidates, and five sets that find a patent from its title, problem or effect statement, a solution from its problem, or a substance from its effect. The eleven \emph{PatRepEval} sets \citep{scitbert2026} combine and relate papers and patents through citation and co-citation, a shared inventor or initial assignee, and a company's patent portfolio.

\subsection{Data collection, filtering and labels}
\label{sec:data-clean}

\paragraph{Candidate augmentation.} Native negatives are often too few or too easy. Further, these negatives generally don't overlap lexically with the query. We therefore add negatives retrieved with BM25 \citep{robertson2009bm25}, taken from candidates associated with other queries in the same split, to seven of the eleven training tasks: citations, patent citations and search; quote and paper, for rows with fewer than five negatives; and BELB and QASPER, whose candidate negatives are all BM25-mined. Statement, abstractive descriptions, PatentMatch and S2AND keep the negatives of their sources. The augmentation runs within each split, so the development and test sets of these tasks carry BM25 negatives too, and GPT-6.1 judges the augmented candidates (\S\ref{sec:data-labels}). Held-out and test-only sets keep their sources' candidates where the source provides them; otherwise we retrieve negatives with BM25 from the set's own documents.

\paragraph{False-negative filtering.} Mined negatives are often relevant to the query, or a positive is really weak and as such other negatives may seem more relevant. In our experiments, GPT-6.1 judged that the positive was clearly better for \rev{about half} of the associated negatives in paper, quote and PatentMatch. Training on such negatives pushes relevant documents away from their queries \citep{nvretriever2024}. We filter them with a trained ModernBERT \citep{warner2024modernbert} cross-encoder that reads a query--positive pair and a candidate negative, and predicts whether the positive is the better match. This filter is trained on labels from Gemini~3.1~Pro, with a tuned per-task threshold. The filter removes few citation and entity-linking negatives and many more from search, statement and patent tasks, where mining is noisier \rev{(Table~\ref{tab:app-filter-train})}. Its effect on training is measured in \S\ref{sec:ladder} (L3).

\paragraph{Variants and tags.} The long-context and long-query variants of quote and paper and the post-cutoff splits of citations, search and MeSH tasks are built from the same sources (\S\ref{sec:data-tasks}). The quote test set also carries an \texttt{abstract\_query} tag: 428 of its 531 queries name an umbrella class that the passage may instantiate (``tourism'' for a passage about heritage tourism), and 103 name only the passage's entities directly.

\paragraph{Training labels.} The final training rows are sampled from the ModernBERT filtered rows and rescored with \zerank for all tasks except quote, BELB and S2AND. We discard rows where \zerank ranks a negative higher than the positive. Thus, for distillation and row selection (\S\ref{sec:training}) each row also carries \zerank scores for the positive and its negatives.

\subsection{GPT-6.1 relevance labels}
\label{sec:data-labels}

Proxy labels from citations, clicks or quotes miss relevant documents, so a model that ranks an unlabeled relevant document first is penalized. We therefore relabel every development and test set with GPT-6.1 (\texttt{gpt-6.1-sol}, high reasoning effort), for up to 500 queries from each set (\S\ref{sec:data-eval}).

\paragraph{Ranking labels.} For each query and positive, the model sees up to 50 negatives and keeps a negative only if the positive is clearly the better match. \rev{The judge sees the candidates after BM25 augmentation.} The model labels every negative \emph{retain}, \emph{borderline} or \emph{remove}; a row keeps only the negatives labeled retain against its own positive \rev{(Table~\ref{tab:app-filter-eval} gives the shares per task)}. \unf{When compared against a ranking setup with all of these potential negatives instead of only the ones retained by the judge, the latter leaves the ordering of models nearly unchanged, while inflating the individual model scores due to the absence of false negatives (Appendix~\ref{app:dev-unfiltered}).} The prompt carries no task instruction: its rubric depends only on whether the query is free text or a document and whether the candidates are passages or papers, with separate rubrics for reviewer matching, MeSH and Assignee Patent Match (Appendix~\ref{app:label-prompts} gives the prompt and an example). The long-query sets are judged on the original query, and the whole-paper quote set reuses the labels of its passages.

\paragraph{Retrieval labels.} The pool documents of each test query (\S\ref{sec:data-eval}) that have no ranking label yet are judged with the same prompt against one positive of the query. A document labeled remove, as relevant as the positive, counts as relevant and one labeled retain as non-relevant; borderline documents are left out of the query's judgments. The same mapping applies to the query's ranking labels, so a ranking negative labeled remove is relevant in retrieval.

\paragraph{Label quality.} In total the development sets carry 2.9M judgments and the test sets 7.2M, and the retrieval pools (\S\ref{sec:data-eval}) another 3.3M. Relabeling with the same model and prompt reproduces 92\% of keep-or-drop decisions. We compared these labels against Claude Opus 5.5. In cases where GPT-6.1 disagrees with Opus, we deferred to Claude Fable 5.2. The overall agreement between GPT-6.1 and this cascade is 94.7\% (computed before the cells of Table~\ref{tab:label-agreement} are rounded). Table~\ref{tab:label-agreement} shows the confusion matrix comparing the GPT-6.1 labels against this cascade.

\begin{table}[!htbp]
  \centering
  \small
  \begin{tabular}{@{}lrrr@{}}
    \toprule
    & \multicolumn{2}{c}{Claude-based cascade} & \\
    \cmidrule(lr){2-3}
    GPT-6.1 & retain & drop & Total \\
    \midrule
    retain & 74.3 & 2.7 & 77.0 \\
    drop   & 2.6 & 20.3 & 23.0 \\
    \midrule
    Total  & 77.0 & 23.0 & 100 \\
    \bottomrule
  \end{tabular}
  \caption{Confusion matrix comparing GPT-6.1 labels against the Claude cascade (Claude Opus 5.5, with Claude Fable 5.2 deciding where GPT-6.1 and Opus disagree; percent of labeled pairs). Cells and totals are rounded separately, so they may not add up exactly.}
  \label{tab:label-agreement}
\end{table}

\subsection{Evaluation}
\label{sec:data-eval}

\paragraph{Ranking.} Each query is ranked against its own labeled candidates, the positive and the negatives GPT-6.1 kept, by cosine similarity (Euclidean distance for \spectertwo and SciNCL, below), and we report nDCG@10 and MRR over every row of each set. For \specterthree, asymmetric tasks prepend a task instruction to the query; symmetric tasks and documents use none.

\paragraph{Baselines.} Table~\ref{tab:app-baselines} in the appendix lists every model we score with its settings. The general-purpose embedders are \harrier and harrier-270M \citep{harrier2026}, Octen-Embedding-0.6B and 4B \citep{octen2026}, Qwen3-Embedding-0.6B and 4B \citep{qwen3emb2025}, DenseOn \citep{denseon2026} and mxbai-large \citep{mxbai2024}, the embedder Semantic Scholar uses in production. The science embedders are \spectertwo \citep{singh2023scirepeval}, SciNCL \citep{ostendorff2022scincl}, SciTBERT \citep{scitbert2026} and Qwen3-Embedding-0.6B-academic \citep{liner2026academic}, a fine-tune of Qwen3-Embedding-0.6B for academic retrieval; the patent embedders are PaECTER \citep{ghosh2024paecter} and patembed-large \citep{patenteb2025}. Baselines keep their own documented formats. The instruction-tuned embedders (harrier, Octen, Qwen3 and the academic fine-tune) read our task instruction in their instruction format on every set, symmetric ones included, while mxbai-large and DenseOn use their fixed query prefixes. Decoder embedders read up to 4,096 tokens (32K on whole papers) and the encoder models 512. \spectertwo and SciNCL are scored by Euclidean distance between their [CLS] vectors, the distance they were trained with. \spectertwo is run in its two retrieval setups, the proximity adapter on both sides, and the ad-hoc query adapter on queries with the proximity adapter on documents, each on every set; we do not pick the adapter per task. patembed-large reads its PatenTEB task prompts on the eight PatenTEB sets and, elsewhere, we generate instructions in PatenTEB's prompt style. It also has a  prompt-free variant which scores higher overall (.711 vs .688), suggesting a mismatch in instructions the prompted variant was trained with, and we report both. The late-interaction baselines (\S\ref{sec:late}) and the rerankers (discussed below in Headroom evaluation) are described where they are used.

\paragraph{Retrieval.} To test whether gains hold when a model has to retrieve all the positives from a large corpus, each test query also searches the candidates of all the set's queries plus the documents GPT-6.1 judged in a pool built from the top 50 results per query of nine embedders (\harrier, Octen-Embedding-4B, \spectertwo in both adapter setups, SciNCL, SciTBERT, mxbai-large and two of our earlier multi-task checkpoints at 0.6B and 4B), about 8K documents per split (median; 227 to 30K).  For the five PatRepEval tasks whose relevance comes from metadata (shared inventor, initial assignee, co-citation and the assignee's patent portfolio), the corpus is the task's full 100K documents with complete labels. The candidates are deduplicated for every set and the labels of the ground-truth positives for a query are preserved, while unjudged documents count as non-relevant. Every test set has both a ranking and a retrieval version. Because a retrieval model feeds a reranker, we report deep recall: Recall@100, @500 and @1000 on the 48 sets in which the candidate corpus consists of more than 1,000 documents. The other six (ADHTEB, S2AND, MIR, LitSearch, and the two LR-Bench sets, whose corpora shrink below 1,000 documents) are reported at Recall@50 and @100 in Appendix~\ref{app:sets} (Table~\ref{tab:app-hay-small}). 

\paragraph{Sets of papers.} Set-to-set tasks (reviewer matching, author disambiguation and PatRepEval Assignee Patent Match, where each query is a collection of documents) are scored with the same profile aggregation in both settings (\S\ref{sec:listwise}). We embed each document in the collection separately and combine the three largest document-to-document similarities ($s_1 + s_2/2 + s_3/3$; chosen on development data, \S\ref{sec:choices}).

\paragraph{Variants and released copies.} We report the long-context, long-query, post-cutoff and abstract-query variants separately (\S\ref{sec:results}). The seven sets built from research-assistant logs (quote, paper, statement, abstractive descriptions and the three long-form variants) are released as copies that keep only queries from users who opted in to data contribution, pass a PII screen on the query text, filter documents whose abstracts cannot be shared  and, for whole papers, keep only CC-BY or CC0 papers. The citation, patent-citation and search sets drop the same documents, along with deduplicating candidates with unique ids but the same textual content.

\paragraph{Metrics and aggregation.} We report macro averages over the trained sets, the held-out sets and all sets, each set weighted equally; on test we also report the test-only groups and a split into science and patent sets. Differences between models use a paired bootstrap that resamples queries (1,000 draws), and $^{*}$ marks a 95\% interval that excludes 0. Every choice, including the checkpoint, is made on the development sets (\S\ref{sec:ablations}); the test sets only report the final models (\S\ref{sec:results}). Every training run behind those choices used an internal version of the training data, while the released models retrain the final recipe on the released training data only (\S\ref{sec:impl}). We found these two settings to yield similar performance.

\paragraph{Headroom evaluation.} Every model is scored by one harness on the same candidate list for each row: embedders by vector similarity, rerankers by reading each query--document pair jointly. \rev{The gap between the rerankers and the embedders indicates} the remaining headroom.  The rerankers we experiment with are \zerank \citep{zerank2}, a 4B cross-encoder that reads the raw query and document without the task instruction; pplx-decider (below); and their ensemble, the per-row average of their z-scored scores.

\paragraph{Decider evaluation.} pplx-decider-v1.2 \citep{pplxdecider2026} is a 27B decision model: given a state, an instruction and named criteria, it returns a logit for each criterion. Following its model card, we score each query--candidate pair on its own: the state holds the query and the candidate, the instruction asks ``Should a search for the query return the candidate?'' with the criteria Yes and No, and candidates are ranked by the logit margin of Yes over No (Appendix~\ref{app:label-prompts} gives a prompt with example). Like \zerank, it sees no task instruction. On an earlier, 24-set version of the development data we tried four framings: scoring each pair on its own or listing all candidates of a query in one choice question, with and without the task instruction. Without the instruction, pairwise scoring beats the list (mean .939 against .931); with it, the list beats pairwise scoring (.938 against .933) but is worse on reviewer matching and CURE. We report the pairwise framing without the instruction, which has the highest mean of the four.%
The 4B pplx-decider-flash is scored the same way.

\section{\specterthree}
\label{sec:specter3}
\label{sec:method}

\specterthree is a family of  embedding models for scientific papers and patents, trained with one recipe on \suite (Figure~\ref{fig:pipeline}, bottom). \rev{It has three single-vector models that represent a text via last-token pooling (small, base and large) and a late-interaction model, termed \specterthree-late, that keeps one vector per token (\S\ref{sec:late}).}

\subsection{Why a new model}
\label{sec:specter3-why}

Off-the-shelf embedders built on large language models already outperform \spectertwo on scientific retrieval: \harrier scores .792 averaged over the \ntest test sets against .721 for \spectertwo (\S\ref{sec:main}). What they lack is training on the tasks scientific search depends on. A new model also lets us replace four parts of \spectertwo's design.

\paragraph{Training objective.} \spectertwo is trained on citation triplets and task-format data from SciRepEval. \specterthree trains on eleven tasks with hard and in-batch negatives and distills a cross-encoder reranker.

\paragraph{Prompts.} \spectertwo selects a task format through adapters. \specterthree reads a natural-language task instruction on asymmetric queries and none on symmetric inputs, so each paper is embedded and stored once.

\paragraph{Long context.} \spectertwo reads 512 tokens. \specterthree trains on inputs of up to 4,096 tokens and reads whole papers of up to 32K tokens at evaluation.

\paragraph{Compression.} \rev{The single-vector} \specterthree\ \rev{models are} trained so that truncated and binarized embeddings remain usable, which matters for an index of Semantic Scholar's size.

\subsection{Models}
\label{sec:models}

\begin{table}[!htbp]
  \centering
  \footnotesize
  \setlength{\tabcolsep}{3pt}
  \begin{tabular}{@{}l l r r l@{}}
    \toprule
    Model & Base model & Params & Dims & Matryoshka dims \\
    \midrule
    \specterthree-small & harrier-oss-v1-270m & 270M & 640 & 640, 512, 256 \\
    \specterthree-base & harrier-oss-v1-0.6b & 0.6B & 1,024 & 1,024, 512, 256 \\
    \specterthree-large & Octen-Embedding-4B & 4B & 2,560 & 2,560, 1,024, 512, 256 \\
    \rev{\specterthree-late} & \rev{pplx-embed-v2-late-0.6B} & \rev{0.6B} & \rev{128/token} & \rev{--} \\
    \bottomrule
  \end{tabular}
  \caption{The \specterthree models. \rev{The three single-vector models} are trained the same way: the L6 recipe with Matryoshka training (L7, \S\ref{sec:training}), on the released training data (\S\ref{sec:impl})\rev{; \specterthree-late trains the L6 recipe with late-interaction scoring on the same data}.}
  \label{tab:models}
\end{table}

\paragraph{Base models.} \specterthree fine-tunes existing general-purpose embedders rather than training from scratch (Table~\ref{tab:models}). \specterthree-base starts from \harrier \citep{harrier2026}; \specterthree-small starts from its 270M sibling and \specterthree-large from Octen-Embedding-4B \citep{octen2026}. All three are decoder-based embedders that already accept task instructions and long inputs. These models were chosen as the base because they performed the best on development sets compared to other models of the same size. \rev{\specterthree-late starts from pplx-embed-v2-late-0.6B \citep{pplxv2late}, a late-interaction model that keeps one 128-dimensional vector per token (\S\ref{sec:late}).}

\paragraph{Task instructions.} Asymmetric tasks, where the query and the document have different forms (a question and a passage, a claim and a paper), prepend a short natural-language instruction to the query. Symmetric tasks, where both sides are documents, e.g.\ papers or passages (citations, patent citations, statements, author disambiguation), use no instruction, so the same embedding can be indexed and reused for every symmetric task. Documents never carry an instruction.

\paragraph{Compact embeddings.} The \rev{single-vector} models are trained with Matryoshka representation learning \citep{mrl2022} on nested prefixes of the embedding, so a prefix of the embedding can be used on its own, as floats or as binary codes ranked by Hamming distance. We report full-size embeddings unless noted, and the trade-off between size and quality in \S\ref{sec:compression}.

\subsection{Training}
\label{sec:training}

The training recipe is built as a ladder consisting of steps in Figure~\ref{fig:pipeline} (bottom). The development-set evidence for each step, and for the options we did not keep, is in \S\ref{sec:ablations}.

\paragraph{Multi-task training with hard negatives (L1).} Each training example pairs a query with its positive and hard negatives from \suite, and each batch is drawn from a single task. The model is trained with a contrastive loss to score the positive as more similar than the hard negatives. \rev{For a query $q$ with positive $d^{+}$ and hard negatives $d^{-}_{1}, \dots, d^{-}_{K}$ ($K = 10$), the InfoNCE loss is
\begin{equation}
  \mathcal{L}_{\mathrm{NCE}}(q) = -\log \frac{\exp\big(s(q, d^{+}) / \tau\big)}{\sum_{d \in \mathcal{C}(q)} \exp\big(s(q, d) / \tau\big)} ,
  \label{eq:infonce}
\end{equation}
where $s$ is the cosine similarity of the two embeddings, $\tau = 0.05$, and in L1 the candidate set is the example's own list, $\mathcal{C}(q) = \mathcal{D}(q) = \{d^{+}, d^{-}_{1}, \dots, d^{-}_{K}\}$. The loss is averaged over the examples of the batch.} \rev{In training as at inference, each embedding (the final hidden state of the last token) is L2-normalized, so $s$ is the dot product of unit vectors; with Matryoshka training (L7), each prefix is normalized again before scoring.}

\paragraph{In-batch negatives (L2).} The positives and hard negatives of the other examples in the batch are used as negatives too. Other positives of the same query are masked, since they would otherwise be treated as negatives. \rev{In Equation~\ref{eq:infonce}, $\mathcal{C}(q)$ then holds the positives and hard negatives of every example in the batch, gathered across GPUs, except the other positives of $q$.} We do not mask further in-batch candidates with a guide model as in GISTEmbed \citep{gistembed2024}: at our batch sizes such false negatives are rare and so the added in-train false negative filtering does not yield any benefits (\S\ref{sec:choices}).

\paragraph{Filtered rows (L3).} The model trains on the rows cleaned by the false-negative filter (\S\ref{sec:data-clean}).

\paragraph{Reranker distillation (L4).} Labels in \suite are binary, but documents are not equally relevant. In our early headroom evaluation, \zerank turned out to be the best model on our tasks. So, a distillation term teaches our model (the student) to match how the \zerank cross-encoder \citep{zerank2} distributes relevance over the positive and the hard negatives of each example: a Kullback--Leibler divergence between the teacher's softmax at temperature 2.0 and the student's at 0.05, added to the contrastive loss with weight 1. \rev{With the teacher's scores $t(q, d)$, the two distributions over the example's own candidates $\mathcal{D}(q)$ are
\begin{equation}
  p_{T}(d \mid q) = \frac{\exp\big(t(q, d) / T_{T}\big)}{\sum_{d' \in \mathcal{D}(q)} \exp\big(t(q, d') / T_{T}\big)} , \qquad
  p_{S}(d \mid q) = \frac{\exp\big(s(q, d) / T_{S}\big)}{\sum_{d' \in \mathcal{D}(q)} \exp\big(s(q, d') / T_{S}\big)} ,
\end{equation}
with $T_{T} = 2.0$ and $T_{S} = 0.05$, and the loss for each example is
\begin{equation}
  \mathcal{L}(q) = \mathcal{L}_{\mathrm{NCE}}(q) + \lambda \, \mathrm{KL}\big(p_{T}(\cdot \mid q) \,\big\|\, p_{S}(\cdot \mid q)\big) , \qquad \lambda = 1 .
  \label{eq:kd}
\end{equation}}

\paragraph{Per-task teacher gating (L5).} Distillation hurts three tasks on which the student \rev{trained without a teacher is already better than the teacher:} quote passages, entity linking (\textit{BELB}) and author disambiguation (\textit{S2AND}), so they are trained with the contrastive loss alone \rev{($\lambda = 0$ in Equation~\ref{eq:kd})}.

\paragraph{Teacher-based row selection (L6).} On the tasks that keep the teacher, the model trains only on rows in which \zerank ranks every hard negative below the positive. We found that to be helpful on held-out tasks. L6 is the final loss and data recipe.

\paragraph{Matryoshka training (L7).} The released models train the L6 loss on every nested prefix in Table~\ref{tab:models}\rev{: with $\mathcal{L}^{(m)}$ the loss of Equation~\ref{eq:kd} computed on the first $m$ dimensions of every embedding, the loss is the average over the model's Matryoshka sizes $\mathcal{M}$ (for \specterthree-base, $\{256, 512, 1024\}$),
\begin{equation}
  \mathcal{L}_{\mathrm{MRL}}(q) = \frac{1}{|\mathcal{M}|} \sum_{m \in \mathcal{M}} \mathcal{L}^{(m)}(q) .
\end{equation}}\rev{Adding binary quantization-aware training on top of it did not help (\S\ref{sec:choice-compression}).} Every ladder step and ablation run trains on the full internal training data; the released models retrain L7 on the released training data only (\S\ref{sec:impl}). \rev{\specterthree-late trains the L6 recipe on the same released rows, with the same instructions and teacher scores, scoring with MaxSim instead of cosine similarity and without Matryoshka training (\S\ref{sec:late}).}

\subsection{Implementation details}
\label{sec:impl}

\begin{table}[!htbp]
  \centering
  \footnotesize
  \setlength{\tabcolsep}{3pt}
  \begin{tabular}{@{}l p{0.62\columnwidth}@{}}
    \toprule
    Setting & Value \\
    \midrule
    Contrastive loss & temperature 0.05; same-query positives masked \\
    Distillation & \zerank, KL weight 1.0; teacher / student temperature 2.0 / 0.05 \\
    Negatives & 10 hard negatives per row, plus in-batch candidates \\
    Batch & 128 rows from one task (32 per GPU on 4 GPUs; 16 per GPU on 8 GPUs for 4B); 4 accumulation steps (512 rows per update) \\
    Updates & 1,682 (one epoch) \\
    Learning rate & 4e-5 (270M, 0.6B); 2e-5 (4B) \\
    Optimizer & AdamW, cosine schedule, 10\% warm-up, weight decay 0.01, gradient-norm clip 5.0 \\
    Precision & bf16, gradient checkpointing; DeepSpeed ZeRO-2 for 4B \\
    Input length & 4,096 tokens \\
    Dropout & 0.1 \\
    Checkpoint & best mean nDCG@10 on the development sets \\
    \rev{\specterthree-late} & \leavevmode\rev{mean MaxSim; contrastive and student temperature 0.02 (teacher 2.0); learning rate 2e-5; 4 GPUs; no Matryoshka} \\
    \bottomrule
  \end{tabular}
  \caption{Training hyperparameters, shared by all three sizes unless noted.}
  \label{tab:hparams}
\end{table}

All three models are trained for one epoch on the task mixture in Table~\ref{tab:tasks}, with up to 100K rows per task (862K rows: 1,682 updates of effective batches of 512 rows), on four GPUs (A100 for 270M and 0.6B) or eight H100 GPUs (4B; Table~\ref{tab:hparams}). The four Asta-log tasks use only the rows from users who opted in to data contribution: 66.5K quote and 62.3K paper rows, fewer than the 100K cap, and 100K statement and abstractive-description rows. We upweight quote: 33.5K of its rows, about half, are seen twice per epoch, so it contributes 100K rows as in the recipe. On the development sets this beats training on the 66.5K rows once by +.001$^{*}$ (270M) and +.002$^{*}$ (0.6B) and ties for 4B (+.000). All 828K distinct training rows are released (Table~\ref{tab:tasks}). The recipe was developed on the full internal training data, with 100K rows for each of these tasks; retraining on the released rows keeps the test performance delta within .001.
 Checkpoints are saved every 250 steps; we release the checkpoint with the best mean nDCG@10 over the development sets. The learning rate is the only hyperparameter to which results were sensitive in our pilots; the distillation weight and the teacher temperature made little difference.

\section{Results}
\label{sec:results}
\label{sec:analyses}

All results in this section are on the test sets, for the released models (L7, trained on the released data; \S\ref{sec:impl}) with the options chosen on the development sets; no test number was used for model selection. However, we report GSRM, which has only a development split (\S\ref{sec:listwise}), and the training-task comparison in \S\ref{sec:abstractions}, which scores two L6 runs on test\rev{; both are reported in their own subsections, in addition to the main test results}.

\subsection{Main results}
\label{sec:main}

\begin{table}[!htbp]
  \centering
  \footnotesize
  \setlength{\tabcolsep}{3pt}
  \begin{adjustbox}{max width=\linewidth}
  \begin{tabular}{@{}l l rr rr rr rr rr@{}}
    \toprule
    & & \multicolumn{2}{c}{All (54)} & \multicolumn{2}{c}{Trained (17)} & \multicolumn{2}{c}{Held-out (9)} & \multicolumn{2}{c}{Test-only (28)} & \multicolumn{2}{c}{By domain} \\
    \cmidrule(lr){3-4} \cmidrule(lr){5-6} \cmidrule(lr){7-8} \cmidrule(lr){9-10} \cmidrule(l){11-12}
    Model & Size & nDCG@10 & MRR & nDCG@10 & MRR & nDCG@10 & MRR & nDCG@10 & MRR & Science (32) & Patents (22) \\
    \midrule
    \rowcolor{ai2beige}\multicolumn{12}{@{}l}{\textit{Rerankers (cross-encoders)}} \\
    \zerank & 4B & .850 & .815 & .839 & .800 & .934 & .919 & .831 & .791 & .878 & .811 \\
    pplx-decider & 27B & .871 & .841 & .865 & .834 & .911 & .888 & \textbf{.862} & \textbf{.830} & .894 & \textbf{.838} \\
    \zerank $+$ pplx-decider & 4B+27B & \textbf{.873} & \textbf{.842} & \textbf{.868} & \textbf{.836} & \textbf{.937} & \textbf{.921} & .855 & .821 & \textbf{.901} & .833 \\
    pplx-decider-flash & 4B & .802 & .758 & .818 & .778 & .844 & .800 & .779 & .732 & .817 & .780 \\
    \midrule
    \rowcolor{ai2beige}\multicolumn{12}{@{}l}{\textit{Embedders, 4B}} \\
    \rowcolor{ai2pinklight}\specterthree-large & 4B & \textbf{.845}\rlap{$^{\dagger}$} & \textbf{.809}\rlap{$^{\dagger}$} & \textbf{.843}\rlap{$^{\dagger}$} & \textbf{.806}\rlap{$^{\dagger}$} & \textbf{.901}\rlap{$^{\dagger}$} & \textbf{.877}\rlap{$^{\dagger}$} & \textbf{.829}\rlap{$^{\dagger}$} & \textbf{.789}\rlap{$^{\dagger}$} & \textbf{.867}\rlap{$^{\dagger}$} & \textbf{.813}\rlap{$^{\dagger}$} \\
    Octen-Embedding-4B & 4B & .822 & .781 & .796 & .750 & .884 & .856 & .818 & .776 & .840 & .797 \\
    Qwen3-Embedding-4B & 4B & .805 & .761 & .781 & .732 & .870 & .840 & .799 & .752 & .828 & .772 \\
    \midrule
    \rowcolor{ai2beige}\multicolumn{12}{@{}l}{\textit{Embedders, 0.6B}} \\
    \rowcolor{ai2pinklight}\specterthree-base & 0.6B & \textbf{.828} & \textbf{.789} & \textbf{.828} & \textbf{.789} & \textbf{.894} & \textbf{.869} & \textbf{.807} & \textbf{.763} & \textbf{.856} & \textbf{.788} \\
    \harrier & 0.6B & .792 & .745 & .763 & .711 & .861 & .828 & .787 & .739 & .811 & .764 \\
    Qwen3-Embedding-0.6B & 0.6B & .779 & .731 & .762 & .711 & .844 & .810 & .769 & .717 & .803 & .746 \\
    Octen-Embedding-0.6B & 0.6B & .784 & .736 & .766 & .715 & .851 & .817 & .774 & .723 & .807 & .751 \\
    Qwen3-Embedding-0.6B-academic (LinerAI) & 0.6B & .777 & .728 & .761 & .709 & .844 & .810 & .766 & .714 & .801 & .742 \\
    \midrule
    \rowcolor{ai2beige}\multicolumn{12}{@{}l}{\textit{Embedders, 270--350M}} \\
    \rowcolor{ai2pinklight}\specterthree-small & 270M & \textbf{.802} & \textbf{.758} & \textbf{.797} & \textbf{.752} & \textbf{.870} & \textbf{.840} & \textbf{.784} & \textbf{.736} & \textbf{.830} & .762 \\
    harrier-270M & 270M & .771 & .722 & .739 & .684 & .846 & .811 & .767 & .716 & .791 & .743 \\
    mxbai-large (S2 production) & 335M & .767 & .719 & .728 & .674 & .840 & .808 & .768 & .717 & .785 & .742 \\
    PaECTER & 344M & .716 & .660 & .667 & .601 & .699 & .649 & .751 & .699 & .678 & .770 \\
    patembed-large & 344M & .688 & .628 & .627 & .557 & .664 & .606 & .732 & .679 & .629 & .773 \\
    patembed-large (no prompt) & 344M & .711 & .656 & .650 & .583 & .669 & .612 & .762 & .714 & .654 & \textbf{.795} \\
    \midrule
    \rowcolor{ai2beige}\multicolumn{12}{@{}l}{\textit{Embedders, $\leq$150M}} \\
    \spectertwo (proximity) & 110M & .721 & .663 & .703 & .642 & .755 & .708 & .721 & .661 & .734 & .702 \\
    \spectertwo (ad-hoc query) & 110M & .705 & .645 & .689 & .627 & .747 & .699 & .702 & .639 & .723 & .679 \\
    SciNCL & 110M & .717 & .661 & .687 & .627 & .736 & .690 & .730 & .672 & .719 & .715 \\
    SciTBERT & 149M & .701 & .643 & .647 & .578 & .717 & .666 & .729 & .675 & .682 & .730 \\
    DenseOn & 149M & \textbf{.776} & \textbf{.728} & \textbf{.749} & \textbf{.696} & \textbf{.861} & \textbf{.831} & \textbf{.765} & \textbf{.715} & \textbf{.804} & \textbf{.735} \\
    \bottomrule
  \end{tabular}
  \end{adjustbox}
  \caption{Test results (mean over sets, each set weighted equally; set counts in brackets). \emph{Trained}: test splits of the tasks we train on, including long-context quote, long-query quote and paper, and author disambiguation; \emph{held-out}: test splits of tasks we never train on but whose dev splits we use for model selection; \emph{test-only}: science, PatenTEB and PatRepEval sets with no development split. \emph{By domain}: nDCG@10 over all test sets, split into patent sets (patent citations, PatentMatch, PatenTEB, PatRepEval) and science sets (the rest). Embedders are grouped by size, each \specterthree model with the models of its size. Bold: best in its group; $^{\dagger}$: best embedding model in the column. Rerankers score each query--document pair jointly. Models: \spectertwo \citep{singh2023scirepeval}, SciNCL \citep{ostendorff2022scincl}, SciTBERT \citep{scitbert2026}, harrier \citep{harrier2026}, Qwen3-Embedding \citep{qwen3emb2025}, Octen-Embedding \citep{octen2026}, \zerank \citep{zerank2}, pplx-decider \citep{pplxdecider2026}, PaECTER \citep{ghosh2024paecter}, patembed \citep{patenteb2025}, mxbai-large \citep{mxbai2024}, DenseOn \citep{denseon2026}.}
  \label{tab:main}
\end{table}

Table~\ref{tab:main} compares the three dense \specterthree models with scientific-domain and patent embedders, general-purpose embedders of similar sizes, the embedder Semantic Scholar uses in \rev{its} production API, and rerankers (\zerank, pplx-decider in two sizes and the ensemble of \zerank and pplx-decider), on the \ntest test sets. We report two settings: \emph{ranking}, where each query is scored only against its labeled candidates (Table~\ref{tab:main}), and \emph{retrieval}, where it searches the split's whole document corpus (Table~\ref{tab:haystack}).

\paragraph{Modern embedders are far ahead of \spectertwo.} Every general-purpose embedder outperforms the scientific-domain models overall \rev{(per-set scores in Table~\ref{tab:app-test-sets})}. \harrier scores .792 averaged over the \ntest test sets against .721 for \spectertwo and .717 for SciNCL, and even the 270M model is .051 ahead of \spectertwo. The production embedder, mxbai-large (0.3B), is at .767. The strongest small general embedder we found, DenseOn (149M) \citep{denseon2026}, reaches .776, ahead of mxbai-large and of every scientific-domain model and level with \harrier on the held-out tasks (.861), but .026 behind \specterthree-small overall. An academic-search fine-tune of Qwen3-Embedding-0.6B \citep{liner2026academic} surprisingly scores .777, slightly below the model it starts from (.779). Patent embedders lead on PatenTEB (patembed-large .983, the best of any model since it is trained on the exact tasks; Table~\ref{tab:domain-pat}) and are competitive on the patent sets as a whole (patembed-large without prompts .795, against .788 for \specterthree-base), but are far behind on science (.629--.678). General embedders trained on large, varied data now transfer well to science and patents without domain training (RQ1).

\paragraph{Training on \suite helps beyond the trained tasks.} \specterthree-base improves on its base model by .065 on the trained tasks, by .033 on the held-out tasks and by .020 on the test-only sets; by domain, it gains .045 on science and .024 on patents (RQ2). The largest held-out gains are on clinical question answering (CURE, $+$.091) and on MeSH sets ($+$.073). Scores on MDCR citation recommendation ($-$.007) and on the test-only SciDocs ($+$.002) barely change. PatenTEB, which is close to saturated, moves by .007 (Table~\ref{tab:domain-pat}).

\begin{figure}[!tbp]
  \centering
  \begin{tikzpicture}
  \begin{axis}[width=0.78\linewidth, height=6.4cm, xmode=log, xtick={0.1,0.3,1,3,10,30}, xticklabels={0.1B,0.3B,1B,3B,10B,30B},
      xmin=0.08, xmax=40, xlabel={Parameters}, ylabel={nDCG@10, all \ntest test sets},
      enlarge y limits={upper, value=0.12}, legend style={at={(0.98,0.03)}, anchor=south east, font=\sffamily\small, draw=none, fill=white, fill opacity=0.85, text opacity=1}, grid=major, grid style={black!10}, tick label style={font=\sffamily\scriptsize}, label style={font=\sffamily\small}, title style={font=\sffamily\small\bfseries, align=center}, every axis plot/.append style={thick, mark size=1.7pt}, yticklabel style={/pgf/number format/fixed, /pgf/number format/precision=2, /pgf/number format/fixed zerofill}]
    \addplot[ai2pink, mark=*, mark size=2.4pt] coordinates {(0.27,0.8023) (0.6,0.8281) (4.0,0.8454)}; \addlegendentry{\specterthree}
    \addplot[ai2teal, mark=*, dashed] coordinates {(0.27,0.7714) (0.6,0.7916) (4.0,0.8222)}; \addlegendentry{untrained base models}
    \addplot[only marks, mark=*, black!35, nodes near coords, point meta=explicit symbolic, nodes near coords style={font=\sffamily\tiny, text=black!60, anchor=west, xshift=1pt}] coordinates {(4.0,0.8053) [Qwen3-4B] (0.6,0.7794) [Qwen3-0.6B] (0.11,0.7207) [SPECTER2] (0.149,0.7014) [SciTBERT] (0.335,0.7675) [mxbai] (0.344,0.7157) [PaECTER] (0.149,0.7762) [DenseOn]}; \addlegendentry{other embedders}
    \addplot[only marks, mark=*, black!35, forget plot] coordinates {(0.6,0.7841) (0.11,0.7054) (0.11,0.7174) (0.344,0.6878) (0.344,0.7115) (0.6,0.7773)};
    \addplot[only marks, mark=diamond*, mark size=2.6pt, ai2purple, nodes near coords, point meta=explicit symbolic, nodes near coords style={font=\sffamily\tiny, anchor=south, yshift=1pt}] coordinates {(4.0,0.8504) [zerank-2] (27.0,0.8713) [pplx-decider]}; \addlegendentry{rerankers}
  \end{axis}
  \end{tikzpicture}
  \caption{Test quality against model size (nDCG@10 over the \ntest test sets; rerankers score each query--document pair jointly). Each \specterthree model (pink) is ahead of its untrained base (teal) and of every other embedder of its size; \specterthree-base (0.6B) is ahead of Octen-Embedding-4B.}
  \label{fig:size}
\end{figure}
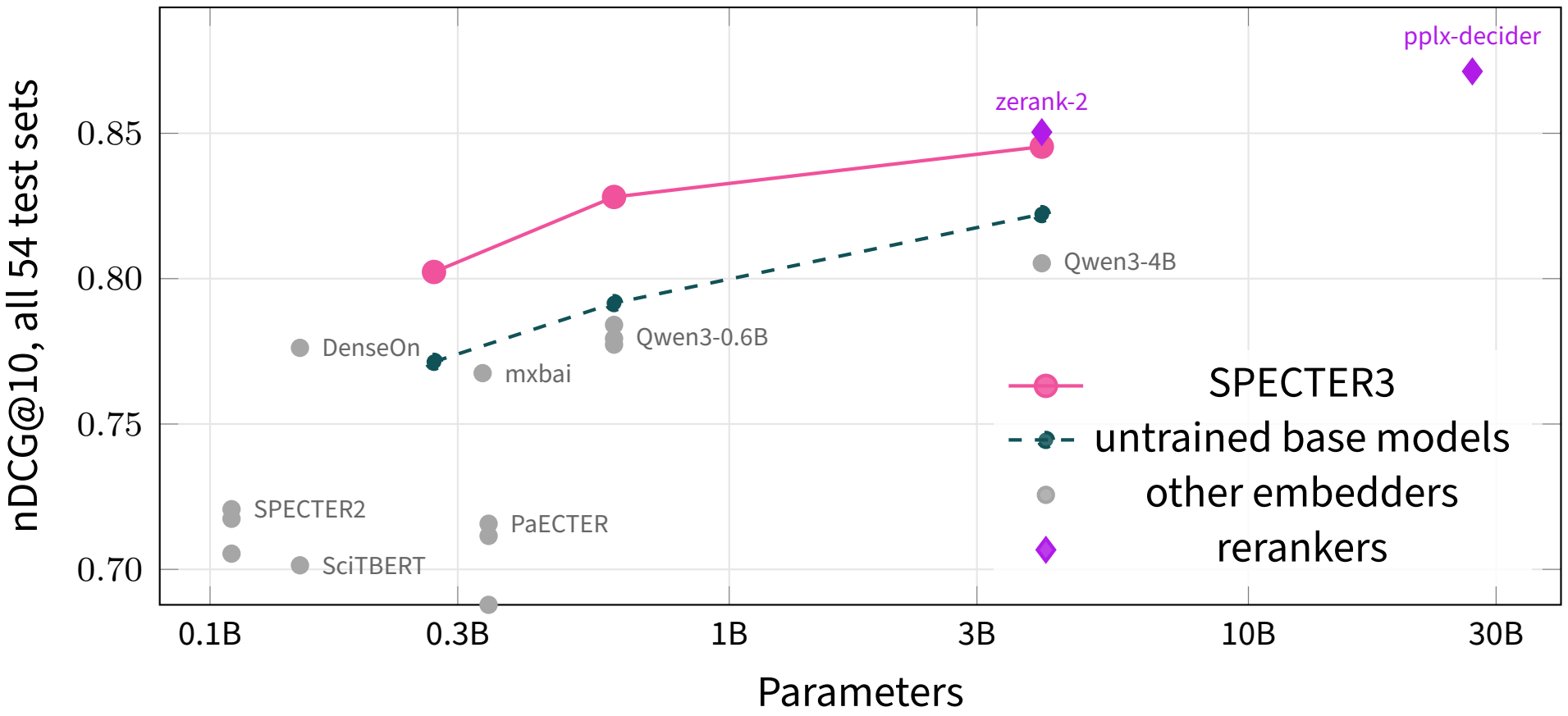

\paragraph{Scale.} Quality rises with size (Figure~\ref{fig:size}), from .802 (270M) to .828 (0.6B) and .845 (4B) overall, and from .758 to .789 and .809 in MRR. Each \specterthree model is on par with or ahead of general embedders several times its size: \specterthree-small is .003 behind Qwen3-Embedding-4B, and \specterthree-base is .006 ahead of Octen-Embedding-4B. Training adds less at 4B than at 0.6B ($+$.023 over Octen-Embedding-4B vs $+$.037 over \harrier); \specterthree-large gains $+$.047 on the trained tasks and $+$.017 on the held-out tasks, but only $+$.011 on the test-only sets.

\paragraph{Distance to rerankers.} On the trained tasks, \specterthree-large reaches its teacher \zerank (.843 vs .839), even though it embeds queries and documents independently, but not pplx-decider (.865). The gap remains on the held-out tasks (.901 vs .934 for \zerank and .911 for pplx-decider). On the test-only sets it is level with \zerank (.829 vs .831) and behind pplx-decider (.862): the student catches up with its teacher everywhere except on the held-out tasks. \rev{The ensemble of \zerank and pplx-decider is the strongest model overall (.873), and on the trained (.868) and held-out tasks (.937), but on the test-only sets it is below pplx-decider alone (.855 vs .862).}

\begin{table}[!htbp]
  \centering
  \footnotesize
  \setlength{\tabcolsep}{3.5pt}
  \begin{adjustbox}{max width=\linewidth}
  \begin{tabular}{@{}l rrr rrr rrr rrr@{}}
    \toprule
    & \multicolumn{3}{c}{All (48)} & \multicolumn{3}{c}{Trained (16)} & \multicolumn{3}{c}{Held-out (8)} & \multicolumn{3}{c}{Test-only (24)} \\
    \cmidrule(lr){2-4} \cmidrule(lr){5-7} \cmidrule(lr){8-10} \cmidrule(lr){11-13}
    Model & R@100 & R@500 & R@1000 & R@100 & R@500 & R@1000 & R@100 & R@500 & R@1000 & R@100 & R@500 & R@1000 \\
    \midrule
    \rowcolor{ai2pinklight}\specterthree-large & \textbf{.838} & \textbf{.919} & \textbf{.941} & \textbf{.908} & \textbf{.968} & \textbf{.981} & \textbf{.913} & \textbf{.985} & \textbf{.994} & \textbf{.767} & \textbf{.864} & \textbf{.897} \\
    \rowcolor{ai2pinklight}\specterthree-base & .824 & .913 & .937 & .891 & .960 & .977 & \textbf{.913} & \textbf{.985} & \textbf{.994} & .750 & .857 & .891 \\
    \rowcolor{ai2pinklight}\specterthree-small & .800 & .905 & .932 & .870 & .955 & .974 & .899 & .983 & \textbf{.994} & .719 & .846 & .884 \\
    \midrule
    Octen-Embedding-4B & .817 & .905 & .930 & .880 & .947 & .964 & .897 & .980 & .992 & .749 & .853 & .887 \\
    Qwen3-Embedding-4B & .805 & .902 & .928 & .866 & .943 & .963 & .890 & .981 & .993 & .736 & .848 & .883 \\
    \harrier & .796 & .898 & .926 & .840 & .929 & .954 & .892 & .980 & .992 & .734 & .849 & .886 \\
    Qwen3-Embedding-0.6B-academic & .778 & .888 & .919 & .837 & .932 & .957 & .871 & .974 & .989 & .708 & .830 & .871 \\
    mxbai-large (S2 production) & .774 & .886 & .918 & .827 & .925 & .951 & .867 & .969 & .987 & .707 & .833 & .873 \\
    harrier-270M & .771 & .886 & .919 & .814 & .919 & .949 & .875 & .975 & .989 & .707 & .835 & .875 \\
    \spectertwo (proximity) & .671 & .826 & .879 & .751 & .891 & .933 & .760 & .924 & .963 & .588 & .751 & .814 \\
    \bottomrule
  \end{tabular}
  \end{adjustbox}
  \caption{Corpus-scale retrieval on the test sets (haystack): each query searches its split's whole corpus instead of its own short list. Recall@100, @500 and @1000 \rev{(bold: best in the column)}, mean over the 48 sets in which every query ranks more than 1,000 documents (set counts in brackets); the other 6 (ADHTEB, LitSearch, LR-Bench PC, LR-Bench RC, MIR, S2AND) are too small for these depths and are reported at Recall@50 and @100 in Table~\ref{tab:app-hay-small}.}
  \label{tab:haystack}
\end{table}

\paragraph{Retrieval.} Ranking a short candidate list does not show whether a model can retrieve the positives \rev{from a} large corpus with many \rev{distractors}. Searching each test query against its split's whole corpus (Table~\ref{tab:haystack}; \S\ref{sec:data-eval}) gives a similar picture of \specterthree gains. On the 48 sets with \rev{a large enough candidate corpus}, \specterthree-base finds .824 of the positives in its top 100 (Recall@100, mean over sets) against .796 for \harrier and .774 for mxbai-large, ahead of Octen-Embedding-4B (.817), and \specterthree-large reaches .838, ahead of every embedder we evaluate; \spectertwo finds .671. \rev{As first-stage retrievers, the smaller \specterthree models compete with general embedders several times their size: \specterthree-base (0.6B) is ahead of both 4B embedders at Recall@100 (.824 against .817 for Octen-Embedding-4B and .805 for Qwen3-Embedding-4B) and at Recall@1000 (.937 against .930 and .928), and \specterthree-small (270M) is ahead of every 0.6B general embedder at Recall@100 (.800 against .777--.796), close to Qwen3-Embedding-4B, and ahead of both 4B embedders at Recall@1000 (.932).} The academic-search fine-tune of Qwen3-Embedding-0.6B retrieves as its base model does (.778 against .777). The margins shrink with depth (at Recall@1000: .937 and .941 against .926 for \harrier and .918 for mxbai-large). The gains are largest on the trained tasks ($+$.051 Recall@100 for \specterthree-base over \harrier) and smaller on the held-out ($+$.021) and test-only sets ($+$.015). On the six smaller sets (Table~\ref{tab:app-hay-small}) \specterthree-base is ahead of \harrier at Recall@50 on all six. On Assignee Patent Match, where the query is a company's whole patent portfolio, the models are close (Recall@500: \specterthree-base .743, \harrier\ .734, \specterthree-large .767; Table~\ref{tab:app-hay-sets}).

\subsection{Domain-specific results}
\label{sec:domain}

\begin{table}[!htbp]
  \centering
  \footnotesize
  \setlength{\tabcolsep}{3.5pt}
  \begin{adjustbox}{max width=\linewidth}
  \begin{tabular}{@{}l rr@{}}
    \toprule
    Model & \suite science (32) & SciRepEval \rev{(10)} \\
    \midrule
    \rowcolor{ai2pinklight}\specterthree-large & \textbf{.867} & .837 \\
    \rowcolor{ai2pinklight}\specterthree-base & .856 & \textbf{.840} \\
    \rowcolor{ai2pinklight}\specterthree-small & .830 & .831 \\
    \midrule
    Octen-Embedding-4B & .840 & .837 \\
    \harrier & .811 & .835 \\
    harrier-270M & .791 & .826 \\
    \midrule
    Qwen3-Embedding-0.6B-academic & .801 & .827 \\
    SciTBERT & .682 & .787 \\
    \spectertwo (proximity) & .734 & .816 \\
    \spectertwo (ad-hoc query) & .723 & .822 \\
    SciNCL & .719 & .812 \\
    \bottomrule
  \end{tabular}
  \end{adjustbox}
  \caption{Science: the \suite science test sets (nDCG@10) and SciRepEval (its own metrics, scaled to 0--1), for \specterthree, untrained bases and domain-specific embedders\rev{; set and task counts in brackets, bold: best in the column}.}
  \label{tab:domain-sci}
\end{table}

\begin{table}[!htbp]
  \centering
  \footnotesize
  \setlength{\tabcolsep}{3.5pt}
  \begin{adjustbox}{max width=\linewidth}
  \begin{tabular}{@{}l rrr@{}}
    \toprule
    Model & \suite patents (3) & PatenTEB (8) & PatRepEval (11) \\
    \midrule
    \rowcolor{ai2pinklight}\specterthree-large & \textbf{.651} & .969 & \textbf{.744} \\
    \rowcolor{ai2pinklight}\specterthree-base & .613 & .960 & .710 \\
    \rowcolor{ai2pinklight}\specterthree-small & .584 & .955 & .671 \\
    \midrule
    Octen-Embedding-4B & .608 & .960 & .730 \\
    \harrier & .559 & .953 & .682 \\
    harrier-270M & .547 & .944 & .651 \\
    \midrule
    Qwen3-Embedding-0.6B-academic & .574 & .943 & .642 \\
    PaECTER & .580 & .944 & .696 \\
    patembed-large & .543 & \textbf{.983} & .684 \\
    patembed-large (no prompt) & .574 & .980 & .722 \\
    SciTBERT & .506 & .906 & .662 \\
    \bottomrule
  \end{tabular}
  \end{adjustbox}
  \caption{Patents: the \suite patent test sets, PatenTEB and PatRepEval (nDCG@10)\rev{; bold: best in the column}.}
  \label{tab:domain-pat}
\end{table}

Tables~\ref{tab:domain-sci} and~\ref{tab:domain-pat} compare \specterthree with its untrained bases and with embedders built specifically for one domain. On science, \specterthree-base scores .856 on the \suite science sets and .840 on SciRepEval \citep{singh2023scirepeval}, against .734 and .816 for \spectertwo, and .801 and .827 for the academic-search fine-tune of Qwen3-Embedding-0.6B; on SciRepEval, which we do not train for, the gain over the untrained base is small ($+$.005 for \specterthree-base, $+$.006 for small, $\pm$.000 for large). \rev{SciRepEval also separates the models far less than \suite: the eleven models in Table~\ref{tab:domain-sci} span .787--.840 on SciRepEval against .682--.867 on the \suite science sets, the gap that motivated the new benchmark (\S\ref{sec:bench-why}).} On patents, the patent-specific embedders lead on PatenTEB (patembed-large .983). On the \suite patent subsets \specterthree-base (.613) is ahead of them (PaECTER .580), while on PatRepEval only \specterthree-large (.744) and its base, Octen-Embedding-4B (.730), are ahead of the best patent embedder (patembed-large without prompts, .722). Over all 22 patent test sets (Table~\ref{tab:main}), \specterthree-large has the best embedder mean (.813, against .797 for its base and .773--.795 for patembed-large).

\paragraph{Patents.} PatenTEB is close to saturated: every modern embedder scores above .94, and \specterthree adds .007--.011 to its base. PatRepEval, which mixes patent and paper retrieval, is much harder, and even \specterthree-large stays behind pplx-decider there (.744 vs .792).

\subsection{Compression}
\label{sec:compression}

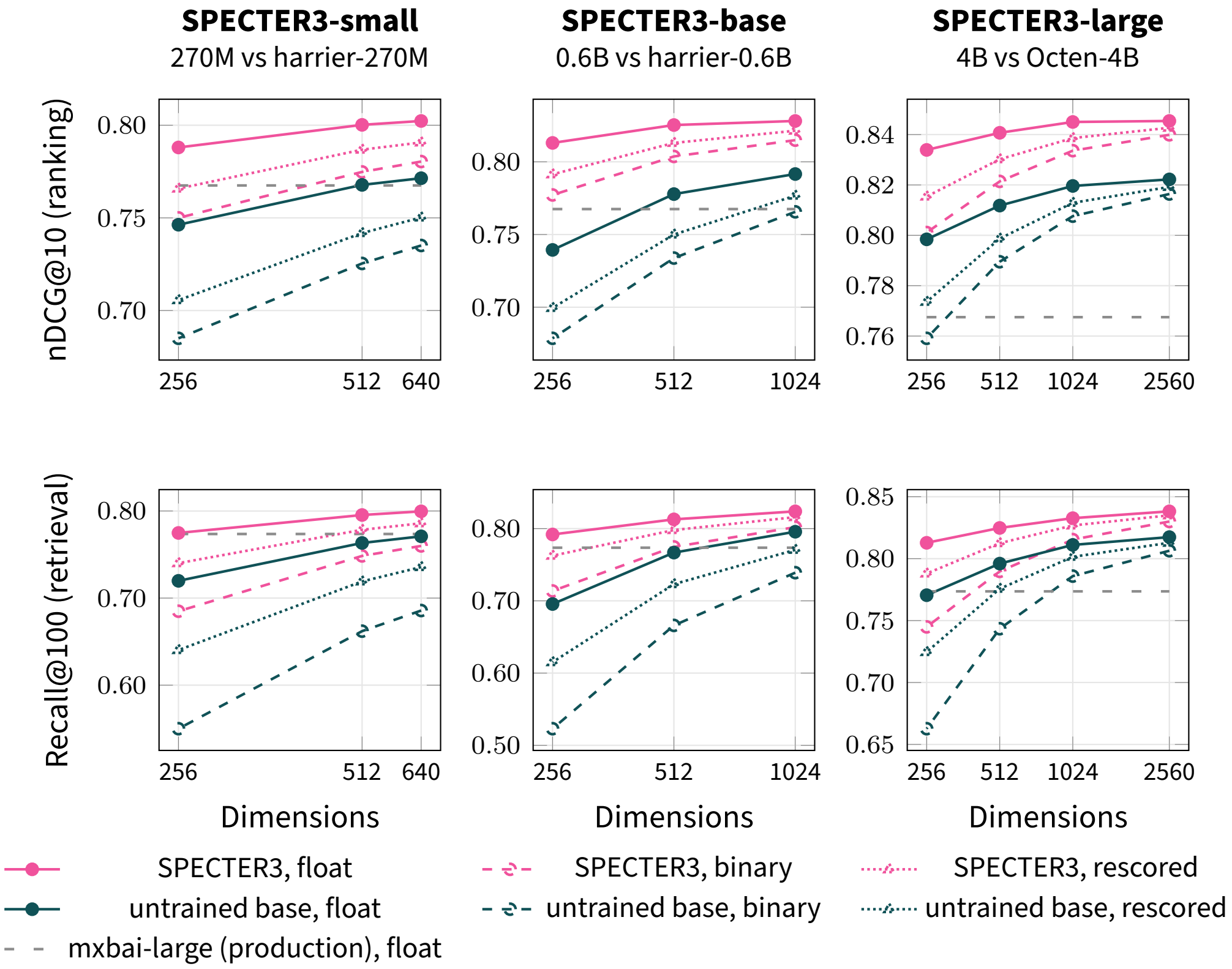
\begin{figure}[!tbp]
  \centering
  \begin{tikzpicture}
  \begin{groupplot}[group style={group size=3 by 2, horizontal sep=1.0cm, vertical sep=1.4cm}, width=0.28\linewidth, height=4.4cm,
      xmode=log, log basis x=2, enlarge x limits=0.08, grid=major, grid style={black!10}, tick label style={font=\sffamily\scriptsize}, label style={font=\sffamily\small}, title style={font=\sffamily\small\bfseries, align=center}, every axis plot/.append style={thick, mark size=1.7pt}, yticklabel style={/pgf/number format/fixed, /pgf/number format/precision=2, /pgf/number format/fixed zerofill}]
  \nextgroupplot[xtick={256,512,640}, xticklabels={256,512,640}, title={\specterthree-small\\[-1pt]{\footnotesize\mdseries 270M vs harrier-270M}}, ylabel={nDCG@10 (ranking)}, legend to name=compresslegend, legend columns=3, legend style={draw=none, font=\sffamily\footnotesize, /tikz/every even column/.append style={column sep=10pt}}]
    \addplot[ai2pink, mark=*] coordinates {(640,0.8023) (512,0.8002) (256,0.7880)}; \addlegendentry{\specterthree, float}
    \addplot[ai2pink, mark=o, dashed] coordinates {(640,0.7804) (512,0.7748) (256,0.7500)}; \addlegendentry{\specterthree, binary}
    \addplot[ai2pink, mark=triangle, densely dotted] coordinates {(640,0.7907) (512,0.7868) (256,0.7658)}; \addlegendentry{\specterthree, rescored}
    \addplot[ai2teal, mark=*] coordinates {(640,0.7714) (512,0.7678) (256,0.7463)}; \addlegendentry{untrained base, float}
    \addplot[ai2teal, mark=o, dashed] coordinates {(640,0.7351) (512,0.7254) (256,0.6850)}; \addlegendentry{untrained base, binary}
    \addplot[ai2teal, mark=triangle, densely dotted] coordinates {(640,0.7502) (512,0.7418) (256,0.7056)}; \addlegendentry{untrained base, rescored}
    \addplot[black!45, loosely dashed, no marks] coordinates {(256,0.7675) (640,0.7675)}; \addlegendentry{mxbai-large (production), float}
  \nextgroupplot[xtick={256,512,1024}, xticklabels={256,512,1024}, title={\specterthree-base\\[-1pt]{\footnotesize\mdseries 0.6B vs \harrier}}]
    \addplot[ai2pink, mark=*] coordinates {(1024,0.8281) (512,0.8253) (256,0.8130)};
    \addplot[ai2pink, mark=o, dashed] coordinates {(1024,0.8149) (512,0.8037) (256,0.7772)};
    \addplot[ai2pink, mark=triangle, densely dotted] coordinates {(1024,0.8214) (512,0.8130) (256,0.7914)};
    \addplot[ai2teal, mark=*] coordinates {(1024,0.7916) (512,0.7778) (256,0.7394)};
    \addplot[ai2teal, mark=o, dashed] coordinates {(1024,0.7656) (512,0.7338) (256,0.6786)};
    \addplot[ai2teal, mark=triangle, densely dotted] coordinates {(1024,0.7767) (512,0.7500) (256,0.6995)};
    \addplot[black!45, loosely dashed, no marks] coordinates {(256,0.7675) (1024,0.7675)};
  \nextgroupplot[xtick={256,512,1024,2560}, xticklabels={256,512,1024,2560}, title={\specterthree-large\\[-1pt]{\footnotesize\mdseries 4B vs Octen-4B}}]
    \addplot[ai2pink, mark=*] coordinates {(2560,0.8454) (1024,0.8450) (512,0.8407) (256,0.8339)};
    \addplot[ai2pink, mark=o, dashed] coordinates {(2560,0.8399) (1024,0.8336) (512,0.8214) (256,0.8011)};
    \addplot[ai2pink, mark=triangle, densely dotted] coordinates {(2560,0.8427) (1024,0.8386) (512,0.8302) (256,0.8154)};
    \addplot[ai2teal, mark=*] coordinates {(2560,0.8222) (1024,0.8196) (512,0.8118) (256,0.7984)};
    \addplot[ai2teal, mark=o, dashed] coordinates {(2560,0.8164) (1024,0.8076) (512,0.7895) (256,0.7591)};
    \addplot[ai2teal, mark=triangle, densely dotted] coordinates {(2560,0.8192) (1024,0.8129) (512,0.7987) (256,0.7736)};
    \addplot[black!45, loosely dashed, no marks] coordinates {(256,0.7675) (2560,0.7675)};
  \nextgroupplot[xtick={256,512,640}, xticklabels={256,512,640}, xlabel={Dimensions}, ylabel={Recall@100 (retrieval)}]
    \addplot[ai2pink, mark=*] coordinates {(640,0.7996) (512,0.7954) (256,0.7748)};
    \addplot[ai2pink, mark=o, dashed] coordinates {(640,0.7599) (512,0.7484) (256,0.6849)};
    \addplot[ai2pink, mark=triangle, densely dotted] coordinates {(640,0.7859) (512,0.7784) (256,0.7401)};
    \addplot[ai2teal, mark=*] coordinates {(640,0.7709) (512,0.7633) (256,0.7198)};
    \addplot[ai2teal, mark=o, dashed] coordinates {(640,0.6857) (512,0.6620) (256,0.5500)};
    \addplot[ai2teal, mark=triangle, densely dotted] coordinates {(640,0.7356) (512,0.7191) (256,0.6403)};
    \addplot[black!45, loosely dashed, no marks] coordinates {(256,0.7736) (640,0.7736)};
  \nextgroupplot[xtick={256,512,1024}, xticklabels={256,512,1024}, xlabel={Dimensions}]
    \addplot[ai2pink, mark=*] coordinates {(1024,0.8239) (512,0.8128) (256,0.7919)};
    \addplot[ai2pink, mark=o, dashed] coordinates {(1024,0.8020) (512,0.7747) (256,0.7137)};
    \addplot[ai2pink, mark=triangle, densely dotted] coordinates {(1024,0.8159) (512,0.7980) (256,0.7625)};
    \addplot[ai2teal, mark=*] coordinates {(1024,0.7957) (512,0.7668) (256,0.6956)};
    \addplot[ai2teal, mark=o, dashed] coordinates {(1024,0.7390) (512,0.6660) (256,0.5230)};
    \addplot[ai2teal, mark=triangle, densely dotted] coordinates {(1024,0.7706) (512,0.7231) (256,0.6151)};
    \addplot[black!45, loosely dashed, no marks] coordinates {(256,0.7736) (1024,0.7736)};
  \nextgroupplot[xtick={256,512,1024,2560}, xticklabels={256,512,1024,2560}, xlabel={Dimensions}]
    \addplot[ai2pink, mark=*] coordinates {(2560,0.8382) (1024,0.8327) (512,0.8248) (256,0.8128)};
    \addplot[ai2pink, mark=o, dashed] coordinates {(2560,0.8300) (1024,0.8154) (512,0.7897) (256,0.7449)};
    \addplot[ai2pink, mark=triangle, densely dotted] coordinates {(2560,0.8350) (1024,0.8268) (512,0.8125) (256,0.7880)};
    \addplot[ai2teal, mark=*] coordinates {(2560,0.8174) (1024,0.8111) (512,0.7960) (256,0.7705)};
    \addplot[ai2teal, mark=o, dashed] coordinates {(2560,0.8064) (1024,0.7859) (512,0.7434) (256,0.6627)};
    \addplot[ai2teal, mark=triangle, densely dotted] coordinates {(2560,0.8128) (1024,0.8015) (512,0.7757) (256,0.7246)};
    \addplot[black!45, loosely dashed, no marks] coordinates {(256,0.7736) (2560,0.7736)};
  \end{groupplot}
  \end{tikzpicture}

  \pgfplotslegendfromname{compresslegend}
  \caption{Compressed embeddings on the test sets: each \specterthree model (pink) against its untrained base (teal) at every Matryoshka size, as floats (solid), binary codes ranked by Hamming distance (dashed) and binary candidates rescored with the float query (dotted). Top: ranking, nDCG@10 over the \ntest test sets. Bottom: retrieval against the whole corpus, Recall@100 over the deep-recall sets of Table~\ref{tab:haystack}. Grey: the production model mxbai-large at full size (1,024 floats). Full scores: Tables~\ref{tab:compress-test} and~\ref{tab:compress-hay}.}
  \label{fig:compress}
\end{figure}

Matryoshka training lets each model be truncated, and binarized (one bit per dimension, ranked by Hamming distance), with small losses (Figure~\ref{fig:compress}). \specterthree-base at 256 dimensions (.813) is ahead of its untrained base at full size (.792), and its 1,024-bit binary codes (128 bytes per paper, .815) are well ahead of the float embeddings of mxbai-large, our current production model (.767, 4 KB per paper). Rescoring the binary candidates with the float query recovers almost half of the binary loss (.821). The untrained bases lose more under truncation (\harrier: .792 at 1,024 to .739 at 256) than the trained models (.828 to .813). \specterthree-large at 256 dimensions (.834) is ahead of every untrained model at any size.

The same holds when each query is searched against its whole corpus (Figure~\ref{fig:compress}, bottom; Table~\ref{tab:compress-hay}; the 48 deep-recall sets): \specterthree-base's 1,024-bit binary codes find .802 of the positives in the top 100, ahead of the production model's float embeddings (.774) and of its own untrained base at full size (.796), and at 256 dimensions it keeps .792 against .696 for \harrier. Binarization costs more in retrieval than on the short candidate lists, especially at 256 dimensions (.792 float, .714 binary), where rescoring with the float query recovers more than half of the loss (.763). At Recall@1000 the differences are smaller (\specterthree-base binary .928, mxbai-large float .918).

\subsection{Before and after the training cutoff}
\label{sec:temporal}

\begin{table}[!htbp]
  \centering
  \footnotesize
  \setlength{\tabcolsep}{3.5pt}
  \begin{tabular}{@{}l rr rr rr rr@{}}
    \toprule
    & \multicolumn{2}{c}{Citations} & \multicolumn{2}{c}{Patent cit.} & \multicolumn{2}{c}{Search} & \multicolumn{2}{c}{MeSH} \\
    \cmidrule(lr){2-3} \cmidrule(lr){4-5} \cmidrule(lr){6-7} \cmidrule(lr){8-9}
    Model & in & out & in & out & in & out & in & out \\
    \midrule
    \rowcolor{ai2pinklight}\specterthree-large & .774 & .760 & .743 & .720 & .974 & .956 & .897 & .918 \\
    \rowcolor{ai2pinklight}\specterthree-base & .760 & .743 & .709 & .663 & .980 & .959 & .900 & .917 \\
    \rowcolor{ai2pinklight}\specterthree-small & .736 & .719 & .683 & .627 & .971 & .953 & .890 & .899 \\
    \midrule
    Octen-Embedding-4B & .737 & .717 & .696 & .655 & .950 & .937 & .868 & .890 \\
    Qwen3-Embedding-4B & .731 & .715 & .665 & .626 & .952 & .926 & .869 & .901 \\
    \harrier & .736 & .716 & .675 & .596 & .957 & .929 & .835 & .844 \\
    mxbai-large (S2 production) & .715 & .696 & .647 & .582 & .944 & .935 & .881 & .880 \\
    harrier-270M & .720 & .695 & .660 & .580 & .955 & .934 & .852 & .861 \\
    \spectertwo (proximity) & .675 & .660 & .571 & .476 & .883 & .845 & .820 & .840 \\
    \midrule
    \zerank (reranker) & .795 & .767 & .753 & .704 & .979 & .964 & .921 & .937 \\
    \bottomrule
  \end{tabular}
  \caption{Temporal generalization on the test sets (nDCG@10): \emph{in} = queries/anchor papers from before the training cutoff, \emph{out} = after it.}
  \label{tab:temporal}
\end{table}

Four tasks have test queries/anchors from before and after the training cutoff of October 2025 (Table~\ref{tab:temporal}): citations, patent citations, search (newer queries) and MeSH (newer anchor papers with the same descriptors). Every model, rerankers included, scores lower on the newer citation, patent-citation and search queries: on patent citations \specterthree-base loses .046 from before to after the cutoff, against .079 for \harrier and .049 for \zerank, and on search .021 against .028. MeSH scores rise after the cutoff for every model except mxbai-large ($-$.001). In our  train--test overlap audit we find that none of the test labels overlap with train, so the test gains are not memorized pairs. However, individual papers can overlap more often: in the median test set, 14\% of the positive papers also occur in some training row, as a query or a candidate. Therefore, familiarity with the papers or query topics during training helps on the \textit{in} set, but the benefit is reduced on the same task outside the cutoff.

\subsection{Sets of papers}
\label{sec:listwise}

\begin{table}[!htbp]
  \centering
  \footnotesize
  \setlength{\tabcolsep}{3.5pt}
  \begin{adjustbox}{max width=\linewidth}
  \begin{tabular}{@{}l rrrrr@{}}
    \toprule
    Model & S2AND & LR-Bench PC & LR-Bench RC & GSRM (dev) & Assignee \\
    \midrule
    \rowcolor{ai2pinklight}\specterthree-large & .951 & .907 & .919 & .849 & .645 \\
    \rowcolor{ai2pinklight}\specterthree-base & .943 & .912 & .916 & .817 & .622 \\
    \rowcolor{ai2pinklight}\specterthree-small & .935 & .903 & .901 & .794 & .608 \\
    \midrule
    Octen-Embedding-4B & .929 & .889 & .907 & .828 & .638 \\
    Qwen3-Embedding-4B & .919 & .884 & .868 & .807 & .608 \\
    \harrier & .932 & .887 & .874 & .803 & .620 \\
    mxbai-large (S2 production) & .929 & .884 & .881 & .770 & .605 \\
    harrier-270M & .926 & .876 & .864 & .762 & .598 \\
    \spectertwo (proximity) & .928 & .793 & .878 & .774 & .597 \\
    \bottomrule
  \end{tabular}
  \end{adjustbox}
  \caption{Set-to-set tasks on the test sets (nDCG@10): author disambiguation (S2AND), reviewer assignment (LR-Bench paper-centric and reviewer-centric), reviewer matching (GSRM, labeled development set) and PatRepEval Assignee Patent Match (a company's patent portfolio ranked against its candidate patents, as in the main test sets), each scored with the aggregation chosen on the development sets (top three paper-pair similarities, $s_1 + s_2/2 + s_3/3$).}
  \label{tab:listwise}
\end{table}

Author disambiguation, reviewer matching and assignee matching compare one item with a set of items. With the aggregation chosen on development data (\S\ref{sec:choices}), \specterthree-base improves on \harrier on the three set-to-set test sets from science, S2AND (.943 vs .932) and LR-Bench paper-centric (.912 vs .887) and reviewer-centric (.916 vs .874), and on GSRM, which has only a development split (.817 vs .803; Table~\ref{tab:listwise}). \specterthree-large is the best model on author disambiguation (.951) and reviewer matching (GSRM .849), while on LR-Bench it is behind \specterthree-base on the paper-centric set (.907 vs .912) and ahead on the reviewer-centric set (.919 vs .916), and ahead of its own base on both (Octen-Embedding-4B .889 and .907). On PatRepEval Assignee Patent Match, \specterthree-large is the best model (.645, against .638 for Octen-Embedding-4B), and \specterthree-base is level with \harrier (.622 vs .620).

\subsection{Long context and long queries}
\label{sec:longctx}

\begin{table}[!htbp]
  \centering
  \footnotesize
  \setlength{\tabcolsep}{3.5pt}
  \begin{adjustbox}{max width=\linewidth}
  \begin{tabular}{@{}l rrr rr@{}}
    \toprule
    & \multicolumn{3}{c}{Quote} & \multicolumn{2}{c}{Paper search} \\
    \cmidrule(lr){2-4} \cmidrule(lr){5-6}
    Model & Passage & Whole paper & Long query & Query & Long query \\
    \midrule
    \rowcolor{ai2pinklight}\specterthree-large & .846 & .885 & .816 & .841 & .762 \\
    \rowcolor{ai2pinklight}\specterthree-base & .841 & .877 & .840 & .829 & .741 \\
    \rowcolor{ai2pinklight}\specterthree-small & .805 & .867 & .739 & .804 & .712 \\
    \midrule
    Octen-Embedding-4B & .823 & .878 & .760 & .815 & .734 \\
    Qwen3-Embedding-4B & .800 & .870 & .745 & .800 & .724 \\
    \harrier & .758 & .865 & .659 & .794 & .681 \\
    mxbai-large (S2 production) & .735 & .849 & .606 & .788 & .651 \\
    harrier-270M & .722 & .861 & .612 & .780 & .683 \\
    \spectertwo (proximity) & .733 & .827 & .694 & .747 & .605 \\
    \midrule
    \zerank (reranker) & .824 & .919 & .731 & .874 & .812 \\
    \bottomrule
  \end{tabular}
  \end{adjustbox}
  \caption{Long inputs on the test sets (nDCG@10): quoted passages against whole papers (long context) and queries with the appended search criteria (long query).}
  \label{tab:longform}
\end{table}

Quote retrieval can be posed with passages or with whole papers as candidates, and paper search with short queries or with the criteria a search agent extracted from the user's request appended (Table~\ref{tab:longform}). On the released copies the whole-paper set keeps only CC-BY or CC0 papers, has 394 queries against 531 for passages, and about half the negatives per row (3.8 against 6.8; Table~\ref{tab:tasks})\rev{, and the long-query sets have their own, smaller query sets (225 quote and 124 paper-search queries, against 531 and 532 for the short-query passage sets). Each variant is therefore a separate test set, and its} scores compare models with each other rather than the same model under different settings. With whole papers up to 32K tokens, \specterthree-large reaches .885, the best embedder score, although our models train on passages only (\S\ref{sec:choices}). \rev{On the long-query sets, which} none of our models trains on (the long-form variants are evaluation sets only; \S\ref{sec:choices}), \rev{\specterthree-base is the best embedder on quote (.840, against .760 for Octen-Embedding-4B and .659 for \harrier) and \specterthree-large on paper search (.762, against .734 and .681).}

\subsection{Abstraction queries}
\label{sec:abstractions}

\begin{table}[!htbp]
  \centering
  \footnotesize
  \setlength{\tabcolsep}{3pt}
  \begin{adjustbox}{max width=\linewidth}
  \begin{tabular}{@{}l rrrr r@{}}
    \toprule
    & \multicolumn{4}{c}{Quote passages, Recall@100} & Abstr.\ desc. \\
    \cmidrule(lr){2-5} \cmidrule(l){6-6}
    Model & All & Abstract & Specific & $\Delta$ & R@100 \\
    & (531) & (428) & (103) & & \\
    \midrule
    \rowcolor{ai2pinklight}\specterthree-large & .926 & .922 & .940 & $-$.017 & .965 \\
    \rowcolor{ai2pinklight}\specterthree-base & .913 & .912 & .919 & $-$.007 & .966 \\
    \rowcolor{ai2pinklight}\specterthree-small & .890 & .882 & .920 & $-$.038 & .948 \\
    \midrule
    Octen-Embedding-4B & .915 & .909 & .939 & $-$.030 & .951 \\
    Qwen3-Embedding-4B & .900 & .894 & .925 & $-$.030 & .941 \\
    \harrier & .847 & .843 & .865 & $-$.022 & .921 \\
    mxbai-large (S2 production) & .798 & .798 & .799 & $-$.001 & .927 \\
    harrier-270M & .781 & .779 & .792 & $-$.013 & .907 \\
    \spectertwo (proximity) & .770 & .769 & .772 & $-$.003 & .831 \\
    \bottomrule
  \end{tabular}
  \end{adjustbox}
  \caption{Abstraction queries in the retrieval setting: each test query searches its split's whole corpus. Recall@100, mean over queries; query counts in brackets. Against the whole corpus, abstract quote queries score below specific ones for 14 of the 18 embedders.}
  \label{tab:abs-retrieval}
\end{table}

Abstract queries name an umbrella class that the passage may instantiate (``tourism'' for heritage tourism); thus resulting in a harder passage retrieval setting (\S\ref{sec:data-clean}).

\paragraph{Retrieval.} Against the whole corpus, abstract queries are the harder ones for 14 of the 18 embedders we score, including every general-purpose embedder and ours (Table~\ref{tab:abs-retrieval}). \specterthree-base finds .912 of the positives of abstract queries in its top 100 and .919 of those of specific queries, \specterthree-large .922 and .940, and \harrier\ .843 and .865. On the abstractive-descriptions task, whose queries are abstract by construction, \specterthree-base reaches .966 Recall@100 against .921 for \harrier, and \specterthree-large .965.

\paragraph{Effect of the training task.} Training L6 without the abstractive-descriptions task lowers that task's test score by .015$^{*}$ (interval [$+$.010, $+$.021] for with $-$ without) and does not change the quote passages ($-$.001 overall, $-$.001 on abstract and $-$.002 on specific queries, none significant), \rev{suggesting that the abstract queries of the quote task are distributed differently from the queries of the abstractive-descriptions task}. It is the only training signal for abstractive descriptions (.978 \rev{nDCG@10} for \specterthree-base against .940 for \harrier).

\subsection{Late interaction}
\label{sec:late}

\begin{table}[!htbp]
  \centering
  \footnotesize
  \setlength{\tabcolsep}{3.5pt}
  \begin{adjustbox}{max width=\linewidth}
  \begin{tabular}{@{}l rrrr@{}}
    \toprule
    Model & All (54) & Trained (17) & Held-out (9) & Test-only (28) \\
    \midrule
    \rowcolor{ai2pinklight}\specterthree-large & .845 & .843 & .901 & .829 \\
    \rowcolor{ai2pinklight}\specterthree-base & .828 & .828 & .894 & .807 \\
    \rowcolor{ai2pinklight}\rev{\specterthree-late} & .824 & .824 & .899 & .800 \\
    \rowcolor{ai2pinklight}\specterthree-small & .802 & .797 & .870 & .784 \\
    \midrule
    pplx-embed-v2-late-0.6B & .771 & .769 & .836 & .751 \\
    LateOn \rev{(149M)} & .724 & .682 & .833 & .715 \\
    \midrule
    Octen-Embedding-4B & .822 & .796 & .884 & .818 \\
    \harrier & .792 & .763 & .861 & .787 \\
    \bottomrule
  \end{tabular}
  \end{adjustbox}
  \caption{Multi-vector (late-interaction) models against single-vector embedders on the test sets (nDCG@10). \rev{\specterthree-late}: pplx-embed-v2-late-0.6B trained with \zerank distillation on the release data. \latenew{The late-interaction models read up to 8,192 tokens of a document for long context tasks (Table~\ref{tab:app-baselines}) and the single-vector models up to 32K; about half of the whole papers in long-context quote are longer than 8,192 tokens.}}
  \label{tab:late}
\end{table}

Late-interaction models \rev{such as ColBERT \citep{khattab2020colbert}} store one vector per token and score with MaxSim\rev{: each query token vector $\mathbf{q}_i$ is matched with its most similar document token vector $\mathbf{d}_j$, and the matches are summed over the $|q|$ query tokens,
\begin{equation}
  s(q, d) = \sum_{i=1}^{|q|} \max_{1 \le j \le |d|} \mathbf{q}_i^{\top} \mathbf{d}_j ,
  \label{eq:maxsim}
\end{equation}
which} is more expressive but costs far more for storage. On the \latenew{54} test sets, Perplexity's \texttt{pplx-embed-v2-late-0.6B} \citep{pplxv2late} scores \latenew{.771} and LateOn \citep{denseon2026} \latenew{.724}, below the single-vector \harrier (\latenew{.792}) and well below \specterthree-base (\latenew{.828}; Table~\ref{tab:late}). A single vector trained on in-domain data beats general multi-vector models of the same \latenew{nominal} size. Training on \suite helps the multi-vector base model \latenew{more than} a single-vector one. We train the Perplexity model by averaging MaxSim over query tokens \rev{($s(q, d)/|q|$ in Equation~\ref{eq:maxsim})} (temperature 0.02): in a pilot on the L6 training data, summing it instead (temperature 0.5) lost ground on author disambiguation and reviewer matching on the development sets. Trained on the release data for the same 1,682 updates as the dense \specterthree models, the averaged variant (\specterthree-late) rises from \latenew{.771} to \latenew{.824}, level with \specterthree-base at the same \latenew{nominal} size (\latenew{.828}): \rev{level on the} trained tasks (\latenew{.824 against .828}), ahead on held-out tasks (.899 against .894) and behind on the test-only sets (\latenew{.800 against .807}). The largest gains are on entity linking (+.387) and patent citations (up to +.189). Quote is the surprising exception: the fine-tuned model falls below the untrained one (.828 against \latenew{.849}), on the development sets as well\latenew{, and further on long-query quote (.717 against .828)}, while \specterthree-base gains \latenew{on both}.

\paragraph{\latenew{Training gains and backbone size.}} \latenew{The multi-vector model starts lower but, trained the same way, gains more than the single vector (Table~\ref{tab:app-late-train}): pplx-embed-v2-late-0.6B rises by .054 from .771 and \harrier by .037 from .792, so the two end level (.824 and .828). The late model also has fewer parameters outside its token embeddings. Comparing weights shows that its 12 text layers are 12 of the 24 text layers of Qwen3.5-0.8B-Base \citep{qwen35}, with 239M parameters against 440M in the 28 layers of \harrier. We train two larger late backbones with the \specterthree-late recipe and data. Putting back the 12 missing layers (linear-attention layers with their feed-forward blocks, 259M parameters, initialized so that the model starts exactly as pplx-embed-v2-late-0.6B) gives .829, ahead of \specterthree-late by .005 (higher on 40 of the 54 sets) and level with \specterthree-base (.828; higher on 33 sets). It also removes the drop on quote (.850 against .828 for \specterthree-late) and shrinks it on long-query quote (.792 against .717). pplx-embed-v1-late-0.6B, a late-interaction fine-tune of pplx-embed-v1-0.6B \citep{pplxv1} with the Qwen3-0.6B architecture of \harrier (late-v1), gains the most ($+$.072) but starts lowest of the three late models we train (.727) and ends at .800. However, we find that training on \suite helps every late-interaction model more than the single vector, overall and on held-out and test-only sets; on the trained tasks only \specterthree-late gains less ($+$.055 against $+$.065), because of long-query quote, without which it gains more ($+$.065 against $+$.058). Even the larger backbone only brings the late model level with \specterthree-base. We do not release these two checkpoints: the 24-layer model gains little over \specterthree-late, and late-v1 ends below it.}

\paragraph{\latenew{Where late interaction helps.}} \latenew{The two late models trained from pplx-embed-v2-late-0.6B are furthest ahead of \specterthree-base on question answering and paper finding, mostly biomedical, and on long inputs: TREC BioGen ($+$.059, averaged over the two), TREC-COVID ($+$.039), long-query paper search ($+$.038), CURE ($+$.038), long-context quote ($+$.034), BioASQ Synergy papers ($+$.026) and paper search ($+$.018; Table~\ref{tab:app-late-sets}). On CURE, \zerank (.936) is far ahead of every embedder, including \specterthree-base (.776) and \specterthree-large (.781), and the late models narrow that gap (.804 and .823). On whole papers they are ahead of every single-vector model (.909 and .911 against .885 for \specterthree-large), although they read only the first 8,192 tokens of a paper, and on paper search with the criteria of a search request appended to the query they are ahead of \specterthree-large as well (.775 and .782 against .762); on both, untrained pplx-embed-v2-late-0.6B is already ahead of \harrier\ (.889 against .865 and .721 against .681). Long queries do not always help: the late models are furthest behind on long-query quote ($-$.086), where the untrained late model is ahead of every untrained embedder (.828; Octen-Embedding-4B .760) but training takes it down to .717 (.792 with 24 layers), while \specterthree-base rises from .659 (\harrier) to .840; this is the quote drop again, larger. Next come the PatRepEval sets that link patents and papers (patent $\rightarrow$ inventor's paper $-$.073, patent $\rightarrow$ cited paper $-$.048, paper co-citation $-$.030, paper $\rightarrow$ citing patent $-$.029, paper $\rightarrow$ author's patent $-$.028), SciDocs ($-$.064) and Assignee Patent Match ($-$.024), but not citation links within one domain, where they are level or slightly ahead (citations $+$.011, PatRepEval patent citations $+$.015, patent citations (\texttt{\_out}) $+$.016, PatenTEB retrieval (out) $+$.017). On these five PatRepEval sets the single vector is far ahead before any training (\harrier leads pplx-embed-v2-late-0.6B by .109 on average), and training narrows the gap to .041; on SciDocs it does not ($-$.061 before, $-$.064 after). Across the 54 sets the trained gap follows the untrained one, so most of the per-set pattern comes from the base models rather than from our training.}

\section{Ablations}
\label{sec:ablations}

This section measures, on the \emph{development} splits, what each part of our training recipe contributes and why we dropped some of the options considered. Each comparison starts from the same base model and differs in one choice, which for some comparisons is the training rows themselves (the filter, teacher-based row selection and the long-form rows), and each run is scored at its best development checkpoint; differences come from a paired bootstrap that resamples queries (1,000 draws), and $^{*}$ marks a 95\% interval that excludes 0. We report the trained and held-out averages separately, because a choice often helps one and hurts the other.

\subsection{The recipe ladder}
\label{sec:ladder}

\begin{figure}[!tbp]
  \centering
  \begin{tikzpicture}
  \begin{axis}[width=0.8\linewidth, height=6.2cm, symbolic x coords={L0,L1,L2,L3,L4,L5,L6,L7}, xtick=data,
      ylabel={nDCG@10 (development)}, enlarge x limits=0.06, legend style={at={(0.98,0.03)}, anchor=south east, font=\sffamily\small, draw=none, fill=white, fill opacity=0.85, text opacity=1},
      grid=major, grid style={black!10}, tick label style={font=\sffamily\scriptsize}, label style={font=\sffamily\small}, title style={font=\sffamily\small\bfseries, align=center}, every axis plot/.append style={thick, mark size=1.7pt}, yticklabel style={/pgf/number format/fixed, /pgf/number format/precision=2, /pgf/number format/fixed zerofill}]
    \addplot[ai2teal, mark=*] coordinates {(L0,0.8701) (L1,0.8592) (L2,0.8801) (L3,0.8854) (L4,0.8939) (L5,0.8913) (L6,0.8930) (L7,0.8914)};
    \addlegendentry{Held-out (11 sets)}
    \addplot[ai2dark, mark=triangle*, dashed] coordinates {(L0,0.8096) (L1,0.8280) (L2,0.8520) (L3,0.8575) (L4,0.8595) (L5,0.8618) (L6,0.8616) (L7,0.8587)};
    \addlegendentry{All (28 sets)}
    \addplot[ai2pink, mark=square*] coordinates {(L0,0.7704) (L1,0.8079) (L2,0.8337) (L3,0.8394) (L4,0.8373) (L5,0.8427) (L6,0.8413) (L7,0.8375)};
    \addlegendentry{Trained (17 sets)}
  \end{axis}
  \end{tikzpicture}
  \caption{The recipe ladder on the development sets (nDCG@10 at each step's best checkpoint). Each step adds one component and trains from the base model (L0, \harrier); L6 is the final loss and data recipe and L7 adds Matryoshka training, the released configuration (shown at 0.6B). Full results in Table~\ref{tab:ladder}.}
  \label{fig:ladder}
\end{figure}
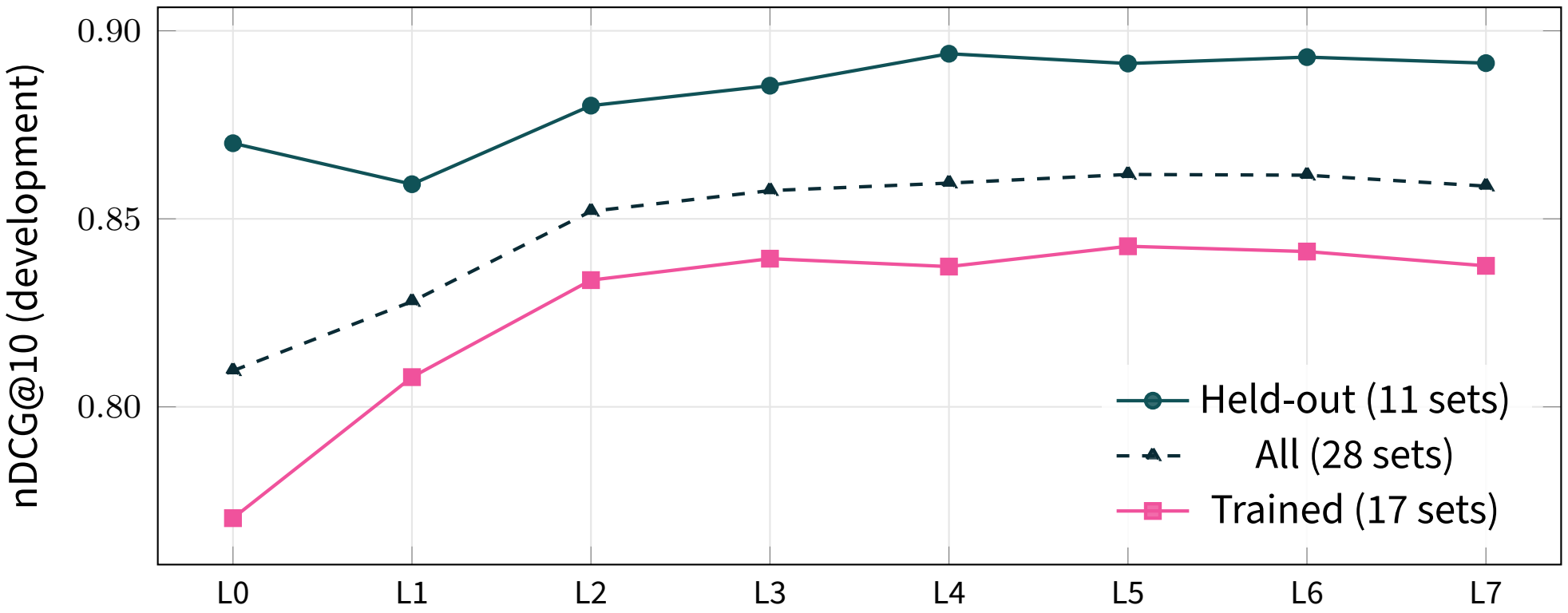

To see which parts of the recipe matter, we train a sequence of models in which each step adds one component to the previous step and every model starts again from \harrier (Figure~\ref{fig:ladder}; numbers and intervals in Table~\ref{tab:ladder}).  The per-task gating in L5 was also chosen on the development sets it is scored on, so its gain is an optimistic estimate.

\paragraph{Multi-task training (L1).} Fine-tuning on the \suite tasks with their hard negatives alone improves the trained tasks by .038 but makes the held-out tasks worse by .011. Hard negatives on their own specialize the model on ranking but with a loss of generalizing capability.

\paragraph{In-batch negatives (L2).} Adding the other documents in the batch as negatives gives the largest single gain and reverses the held-out loss: $+$.026 on trained and $+$.021 on held-out tasks. A likely reason is that the many easy negatives in a batch keep the embedding space spread out while the hard negatives sharpen it.

\paragraph{Filtered data (L3).} Training on rows cleaned by the false-negative filter (\S\ref{sec:data-clean}) improves the trained tasks by .006 and the held-out tasks by .005. The trained-task gain comes from the quote tasks (quote passages $+$.014, long-query quote $+$.038), statements ($+$.012) and QASPER ($+$.008). On held-out tasks, MeSH ($+$.008 and $+$.013), HealthVer ($+$.012) and CURE ($+$.009) improve.

\paragraph{Reranker distillation (L4).} Distilling from \zerank on every task, with ten hard negatives per example, improves the held-out tasks by .008 over L3, the largest held-out gain after in-batch negatives (CURE $+$.034, BioASQ papers $+$.013, MeSH $+$.012, reviewer matching $+$.010). It also improves PatentMatch by .044. It costs .002 on the trained tasks, because it hurts quote passages ($-$.019), long-query quote ($-$.065), entity linking ($-$.020) and author disambiguation ($-$.004) (RQ5).

\paragraph{Per-task teacher gating (L5).} Switching distillation off for quote, entity linking and author disambiguation recovers the trained-task loss ($+$.005; quote $+$.019, long-query quote $+$.053, entity linking $+$.019) and keeps most of the held-out gain ($-$.003, mainly CURE $-$.013).

\paragraph{Teacher-based row selection (L6).} On the tasks that keep the teacher, we train only on rows in which \zerank ranks every hard negative below the positive. The overall mean does not change ($-$.000, 95\% interval [$-$.001, $+$.001]; trained $-$.001), but its two largest effects are gains on the two hardest development sets: PatentMatch, the lowest-scoring trained set, improves by .020$^{*}$ and CURE, the lowest-scoring held-out set, by .015$^{*}$. Selection costs .003--.015 on paper search, search, statements and long-query quote. We keep it for these gains, which come at no cost to the overall mean. L6 is our final loss and data recipe, .052 above the base model overall ($+$.071 trained, $+$.023 held-out).

\paragraph{Matryoshka training (L7).} Training the L6 recipe with Matryoshka losses costs .002--.003 at full dimension in every format (float $-$.003, interval [$-$.004, $-$.002]) but improves the truncated embeddings, most at 256 dimensions (float $+$.017$^{*}$, binary $+$.008$^{*}$, rescored $+$.010$^{*}$; \S\ref{sec:choices}, Compression), so the released models are L7.

\subsection{Design choices}
\label{sec:choices}
\label{sec:negative}

Each option below is compared with the recipe it modifies: L6 for training choices and L7 (L6 with Matryoshka training, the \specterthree-base configuration) for compression. As in the ladder, every run here trains on the full internal training data. \rev{Appendix~\ref{app:choices} gives every comparison with its interval, overall and per development set.}

\subsubsection{Guide masking and filtering}

\paragraph{Filtering.} Training on the rows cleaned by the false-negative filter is a ladder step (L3, $+$.006$^{*}$; \S\ref{sec:ladder}). On the same filtered rows, ten hard negatives per row instead of five change nothing ($-$.000, interval [$-$.001, $+$.000]); we keep ten.

\paragraph{Guide masking.} GIST-style masking \citep{gistembed2024} removes in-batch candidates during training that a guide model (\harrier) scores within a set margin of the anchor's positive, to avoid false negatives. In our experiments it changes the overall mean by $-$.001 on unfiltered rows (held-out $-$.003$^{*}$) and by $+$.000 on filtered rows \rev{(Tables~\ref{tab:app-choices} and~\ref{tab:app-choices-sets})}. The reason is the dose. At the final batch (128 rows, so each anchor sees 1,397 in-batch candidates: the other rows' positives and their ten hard negatives) the guide masks 0.95 candidates per anchor (0.07\%), most of them in entity linking (6.5 per anchor), author disambiguation (1.9) and PatentMatch (0.95); on every other task it masks at most 0.3 per anchor, and on citations and search almost none (0.02 and 0.006). With fewer than one false negative among 1,397 candidates, removing them does not affect the loss much.

\subsubsection{Teacher}

Distilling \zerank (L4), switching it off where the student is stronger (L5) and selecting rows with it (L6) are ladder steps (\S\ref{sec:ladder}).

\paragraph{Teacher choice.} L6 distills \zerank on every task except quote, entity linking and author disambiguation, where it trains without a teacher (L5). We also trained L6's exact rows and negatives with the teacher chosen per task by the teachers' own development scores: the ensemble of \zerank and pplx-decider \citep{pplxdecider2026} (the sum of their z-scored scores) on six tasks, pplx-decider alone on paper and quote (where it beats \zerank by .037 and .086 on the development sets), \zerank on PatentMatch and no teacher on entity linking and author disambiguation. Among the options that keep one vector per paper, this is the largest gain in this section: $+$.002$^{*}$ overall (interval [$+$.001, $+$.003]\rev{; Tables~\ref{tab:app-choices} and~\ref{tab:app-choices-sets}}), all of it on the trained tasks ($+$.003$^{*}$; held-out $-$.000). The gains are largest where pplx-decider replaces \zerank or no teacher: long-query quote $+$.011$^{*}$, long-query paper $+$.009$^{*}$, quote $+$.008$^{*}$ and paper $+$.006$^{*}$; the run loses on the post-cutoff patent citations ($-$.007$^{*}$) and pre-cutoff MeSH ($-$.004$^{*}$) sets. Its development mean is above L6's at every saved checkpoint from step 250 on (by .001 to .002), all of it on the trained sets. Since the gains are significant, but pretty small, we train with only \zerank as the teacher. Fine-tuning the teacher itself does not help: in an earlier 10-task study, fine-tuning \zerank on our training data before distillation cost the teacher .016--.041 on held-out tasks.

\subsubsection{Prompts}

L6 puts a task prompt in front of every asymmetric query (e.g.\ a search query or a quoted sentence) and nothing in front of documents or symmetric inputs, so each document is stored as a single vector. Removing the prompts costs .006$^{*}$ (trained $-$.007$^{*}$, held-out $-$.003$^{*}$\rev{; Tables~\ref{tab:app-choices} and~\ref{tab:app-choices-prompts}}). Coarser prompts are worse than task prompts: one prompt for all asymmetric tasks loses .003$^{*}$ and intent tokens instead of natural-language prompts .003$^{*}$, both on the trained tasks (held-out $-$.001 and $+$.000), and three group prompts lose .002$^{*}$ on both the trained and the held-out tasks. Prompting the symmetric tasks too gains .003$^{*}$, but only when a paper is embedded twice, once as a query and once as a document; with one stored vector per paper the same model loses .001$^{*}$. Five variants that try to keep a single vector, a document prompt on every input, a self-alignment loss that pulls the prompted and unprompted embeddings of a paper together, or prompts on half of the symmetric inputs, range from $-$.002 to $+$.001. Only the last is ahead of L6 ($+$.001$^{*}$, interval [$+$.000, $+$.002]), a margin within what another training run could change.
We therefore keep one unprompted vector per paper.

\subsubsection{Training efficiency}

\paragraph{LoRA.} Training L6 with rank-16 LoRA adapters \citep{hu2022lora} on every attention and MLP projection instead of updating all weights costs .002$^{*}$ overall (interval [$-$.003, $-$.001]; trained $-$.001$^{*}$, held-out $-$.003$^{*}$\rev{; Tables~\ref{tab:app-choices} and~\ref{tab:app-choices-eff}}), most on long-query quote ($-$.012$^{*}$), HealthVer and CURE ($-$.011$^{*}$ each). Full fine-tuning is cheap at these sizes, so we keep it.

\paragraph{Distillation from the 4B model.} We trained the 0.6B model on the L6 data with the 4B L7 model (the \specterthree-large configuration) as an embedding teacher, in three ways. Matching the teacher's embeddings alone, with a mean squared error between the student's embeddings and the teacher's first 1,024 dimensions for every query and document \citep{pplxv2ctx}, loses .066$^{*}$ overall (trained $-$.059$^{*}$, held-out $-$.076$^{*}$\rev{; Tables~\ref{tab:app-choices} and~\ref{tab:app-choices-eff}}) and is significantly worse than L6 on every development set except abstractive descriptions; it ends below the untrained \harrier (.796 vs .810). This is not a matter of training longer: across the saved checkpoints the student's development mean falls from .810 (the untrained \harrier) to .745 at step 250 and levels off at .795--.796 from step 1,000. The student starts in coordinates unrelated to the teacher's and has to rebuild its geometry from embedding targets alone. Adding the distillation term to L6's own loss through a trained projection from 1,024 to 2,560 dimensions, as in \citet{jina5}, costs .001$^{*}$ (trained $-$.001$^{*}$, held-out $-$.002$^{*}$), most on the patent tasks (PatentMatch $-$.010$^{*}$, patent citations $-$.005$^{*}$ and $-$.006$^{*}$) and CURE ($-$.006$^{*}$). The third arm trains the 0.6B model to be compatible with the 4B model, so that an index built with the large model can be searched with 0.6B queries. A linear layer on top of the student is initialized to the orthogonal (Procrustes) rotation onto the teacher's first 1,024 dimensions, and L6's loss gains a mean squared error to the teacher's embeddings and a cross-model contrastive term between student queries and teacher documents. Its own ranking drops by .005$^{*}$ (trained $-$.006$^{*}$, held-out $-$.004$^{*}$; best checkpoint step 500). Searching the 4B model's 1,024-dimensional embeddings with its queries scores .844, against .866 for the large model's own queries, and the reverse direction (large-model queries over documents embedded by the 0.6B model) scores .855. A rotation with no training does as well: the 0.6B L7 model mapped onto the same space by an orthogonal Procrustes rotation, fitted on the embeddings of the other development sets, scores .845 with its queries over the large model's documents (trained arm $-$.001, interval [$-$.002, $+$.001]) and .853 in reverse (trained arm $+$.002$^{*}$). Compatibility comes almost entirely from the fitted rotation, and training for it costs ranking quality.

\subsubsection{Compression}
\label{sec:choice-compression}

\begin{figure}[!tbp]
  \centering
  \begin{tikzpicture}
  \begin{axis}[width=0.55\linewidth, height=5.6cm, xmode=log, log basis x=2, xtick={256,512,1024}, xticklabels={256,512,1024},
      enlarge x limits=0.08, xlabel={Dimensions}, ylabel={nDCG@10 (development)},
      legend style={at={(1.04,0.5)}, anchor=west, font=\sffamily\small, draw=none}, grid=major, grid style={black!10}, tick label style={font=\sffamily\scriptsize}, label style={font=\sffamily\small}, title style={font=\sffamily\small\bfseries, align=center}, every axis plot/.append style={thick, mark size=1.7pt}, yticklabel style={/pgf/number format/fixed, /pgf/number format/precision=2, /pgf/number format/fixed zerofill}]
    \addplot[ai2pink, mark=*] coordinates {(256,0.8430) (512,0.8540) (1024,0.8587)}; \addlegendentry{Matryoshka (L7), float}
    \addplot[ai2pink, mark=o, dashed] coordinates {(256,0.7968) (512,0.8270) (1024,0.8426)}; \addlegendentry{Matryoshka, binary}
    \addplot[ai2pink, mark=triangle, densely dotted] coordinates {(256,0.8157) (512,0.8384) (1024,0.8497)}; \addlegendentry{Matryoshka, rescored}
    \addplot[ai2teal, mark=*] coordinates {(256,0.8264) (512,0.8519) (1024,0.8616)}; \addlegendentry{no Matryoshka (L6), float}
    \addplot[ai2teal, mark=o, dashed] coordinates {(256,0.7884) (512,0.8250) (1024,0.8447)}; \addlegendentry{no Matryoshka, binary}
    \addplot[ai2teal, mark=triangle, densely dotted] coordinates {(256,0.8060) (512,0.8379) (1024,0.8520)}; \addlegendentry{no Matryoshka, rescored}
  \end{axis}
  \end{tikzpicture}
  \caption{Matryoshka training on the development sets (\ndev sets, 0.6B): it costs .003 at full size but gains at every shorter float and binary embedding. Rescored: binary candidates rescored with the float query. GOR, QUARTO and binary quantization-aware training on top of it: Table~\ref{tab:compress-dev}.}
  \label{fig:compress-dev}
\end{figure}
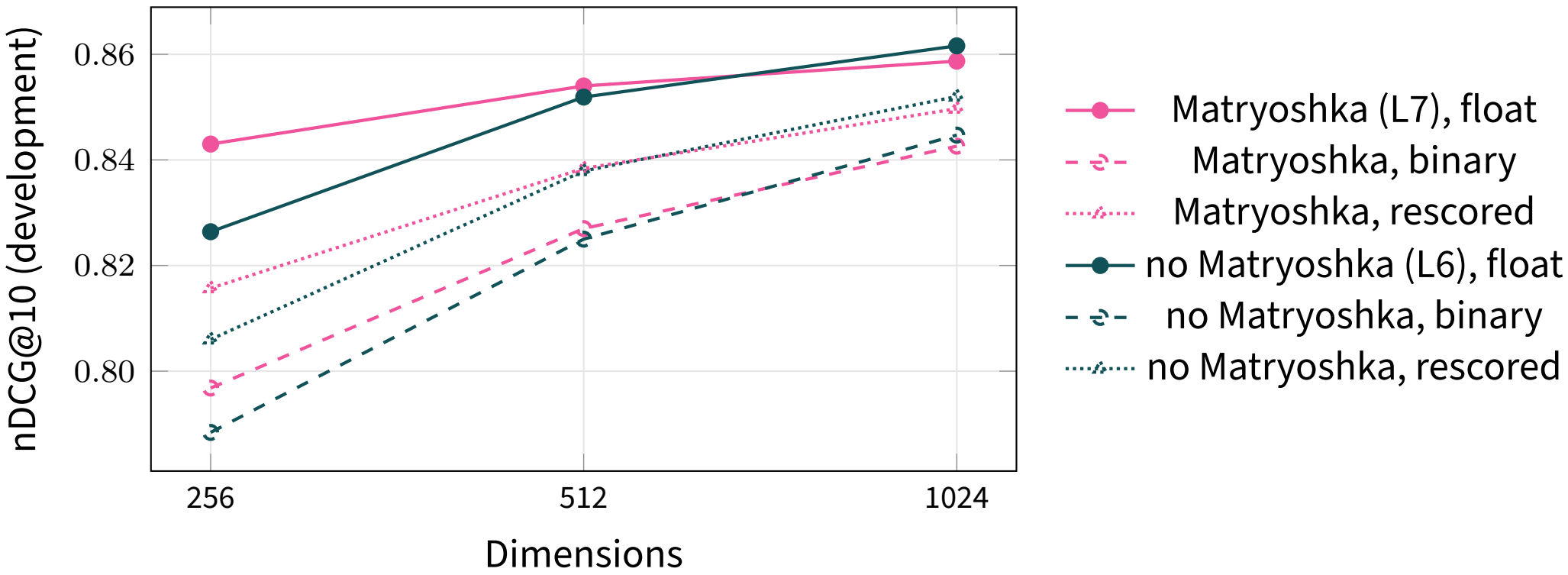

Matryoshka training is the only compression method we keep. On top of it we tried the spread-out regularizer GOR \citep{zhang2017gor}, as used by \citet{jina5}, QUARTO \citep{quarto2026} and binary quantization-aware training. None is better than L7 at any dimension or format (Figure~\ref{fig:compress-dev} and Table~\ref{tab:compress-dev}\rev{; per set at full dimension, Table~\ref{tab:app-choices-eff}}): the differences range from $-$.002 to $+$.000, mostly within their intervals, and binary quantization-aware training loses .002$^{*}$ on 1,024-bit binary codes, the setting it targets. In-batch negatives already spread the embeddings out, which leaves little for a regularizer to add.

\subsubsection{List-wise training and evaluation}

\paragraph{Training format.} In author disambiguation (S2AND) each training anchor is an author's profile, a set of papers. Using the whole profile as the anchor, instead of one of its papers, improves S2AND by .001 (interval [$-$.000, $+$.002]) and reviewer matching (GSRM, held out) by .011 ([$-$.000, $+$.021]) in a single-task comparison \rev{(Table~\ref{tab:app-choices})}. Neither difference is significant, but both point the same way, and we train on whole profiles.

\paragraph{Aggregation.} Reviewer matching and author disambiguation compare a paper with a set of papers. We embed each paper once and aggregate the paper-pair similarities, and choose the aggregation with L7 (0.6B) on the development sets of both tasks: the weighted sum of the three largest similarities ($s_1 + s_2/2 + s_3/3$) averages .886 over GSRM and S2AND, ahead of the mean of the similarities above their 75th percentile (.879), the maximum (.877), embedding the whole set as one text (.870) and the mean (.863\rev{; Table~\ref{tab:app-aggregation}}). Every set-to-set result on test uses this aggregation (\S\ref{sec:listwise}).

\subsubsection{Long-context training}

Adding the long-form rows (10K whole-paper quote examples, 20K long-query quote rows sampled twice as often, and 21K long-query paper rows) lowers the overall mean by .001$^{*}$ at matched steps (interval [$-$.002, $-$.000]\rev{; Tables~\ref{tab:app-choices} and~\ref{tab:app-choices-sets}}) and the held-out mean by .002$^{*}$. Long-context quote improves by .007$^{*}$ (interval [$+$.001, $+$.014]), while long-query quote loses .018$^{*}$ and CURE .011$^{*}$. We therefore leave the long-form variants out of the final recipe; they remain evaluation sets.

\subsubsection{Staged finish}

We continued L6 for a few steps on the GPT-6.1-labeled development rows of the trained tasks, in three variants: without a teacher, with \zerank distillation, and with distillation and at most five rows per query. Because the trained sets' development rows are training data here, we score each variant at its best in-training checkpoint on the 11 held-out sets only. With the cap, the held-out mean changes by $+$.000 (interval [$-$.000, $+$.001]\rev{; Tables~\ref{tab:app-choices} and~\ref{tab:app-choices-sets}}); without it, the in-training held-out mean falls steadily (no teacher: from .894 at the start to .885 by step 250 and .883 by step 500; with distillation: .891 by step 150; the in-training evaluation differs slightly from our evaluation harness, which scores L6 at .893). At their best checkpoints (step 50) the uncapped variants do no better: the variant without a teacher changes the held-out mean by $-$.001 (interval [$-$.002, $+$.000]) and the distilled one by $+$.000 ([$-$.001, $+$.001]). Both lose on CURE ($-$.005$^{*}$ and $-$.004$^{*}$) and MeSH ($-$.004$^{*}$ each on the pre-cutoff set), and gain only on MDCR (no teacher, $+$.003$^{*}$) or the BioASQ Synergy sets (distilled, $+$.002$^{*}$). None of the three variants improves on L6.

\section{Release and Conclusion}
\label{sec:conclusion}

We introduced \suite, a benchmark of \ntraintasks training tasks with \ndev development and \ntest test sets over scientific papers and patents, and \specterthree, a family of embedding models trained on it. The recipe combines hard and in-batch negatives, training rows cleaned by a false-negative filter, distillation from \zerank where the student does not already outperform it, and teacher-based row selection. \specterthree-base gains .037 nDCG@10 over its base model on the \ntest test sets and .107 over \spectertwo.

\paragraph{Release.} We release:
\begin{itemize}
  \item \textbf{Models:} \specterthree-small (270M), \specterthree-base (0.6B) and \specterthree-large (4B), single-vector models whose embeddings can be truncated (Matryoshka) and binarized, and \specterthree-late (0.6B), a multi-vector model trained on the same data.
  \item \textbf{Data:} \suite: the 828K distinct training rows of the final recipe with their \zerank scores, and the development and test sets with their GPT-6.1 labels, in ranking and retrieval versions. The sets built from research-assistant logs contain only queries from users who opted in to data contribution; sets whose licenses do not allow redistribution come as scripts that rebuild them from their sources.
  \item \textbf{Code:} training and evaluation code.
\end{itemize}

\paragraph{Answers to the research questions.}
\begin{itemize}
  \item \textbf{RQ1.} Yes. Every general-purpose embedder we evaluate is ahead of \spectertwo overall (\harrier\ .792 against .721). Rerankers remain ahead of every embedder: \zerank scores .850 and pplx-decider .871, against .845 for \specterthree-large, and the gap is largest on the held-out tasks (.901 against .934 for \zerank).
  \item \textbf{RQ2.} Yes. \specterthree-base improves on its base model by .065 on the trained tasks, .033 on the held-out tasks and .020 on the test-only sets. The gain is smaller at 4B ($+$.023 overall, against $+$.037 at 0.6B).
  \item \textbf{RQ3.} Hard negatives alone specialize the model (L1: $+$.038 on trained, $-$.011 on held-out tasks). In-batch negatives give the largest gain and reverse the held-out loss (L2: $+$.026 and $+$.021), and training on filter-cleaned rows adds .006$^{*}$ (L3).
  \item \textbf{RQ4.} No. On filtered rows the guide masks fewer than one of the 1,397 in-batch candidates per anchor, and masking changes the overall development mean by at most .001.
  \item \textbf{RQ5.} Distillation helps most on the held-out tasks (L4: $+$.008; PatentMatch $+$.044) but hurts the tasks where the student is stronger than the teacher (quote $-$.019, long-query quote $-$.065). Switching it off there recovers the trained tasks (L5: $+$.005), and selecting rows with the teacher leaves the mean unchanged but improves the two hardest development sets (L6: PatentMatch $+$.020$^{*}$, CURE $+$.015$^{*}$). Choosing the teacher per task, with pplx-decider or its ensemble with \zerank on eight tasks, adds a further .002$^{*}$ that the released models do not use.
  \item \textbf{RQ6.} Long-context rows do not; abstraction queries help only their own task. Whole-paper and long-query training rows lower the development mean by .001$^{*}$ (long-context quote $+$.007$^{*}$, long-query quote $-$.018$^{*}$), so these variants remain evaluation sets. The abstractive-descriptions task teaches its own format (its score falls by .015$^{*}$ without it) but does not transfer to abstract quote queries.
  \item \textbf{RQ7.} Yes. Removing task prompts costs .006$^{*}$, and coarser prompts are worse than per-task prompts. Prompting symmetric tasks helps only when each paper is stored twice ($+$.003$^{*}$); with one vector per paper it costs .001$^{*}$, so symmetric inputs stay unprompted.
  \item \textbf{RQ8.} Quality rises from .802 (270M) to .828 (0.6B) and .845 (4B), and each model is on par with or ahead of general embedders several times its size. Compression is cheap: \specterthree-base at 256 dimensions (.813) is ahead of its untrained base at full size (.792), and its 1,024-bit binary codes (128 bytes per paper, .815) are ahead of the 4 KB float embeddings of the production model (.767), in retrieval as well (Recall@100 .802 against .774).
  \item \textbf{RQ9.} Every model, rerankers included, scores lower on the post-cutoff citation, patent-citation and search queries. \specterthree-base loses less than its base model on patent citations (.046 against .079) and about as much as \zerank (.049). \rev{None of the test sets' query--positive pairs appear among the training rows}, but a median of 14\% of each test set's positive papers do, so the post-cutoff splits are the cleaner check.
  \item \textbf{RQ10.} Passages suffice for training. Models trained only on passages embed whole papers of up to 32K tokens at test time (\specterthree-large .885, the best embedder on the whole-paper set), and adding whole-paper training rows improves that set by .007$^{*}$ but costs elsewhere (RQ6). The released passage and whole-paper sets differ in queries and negatives, so they compare models rather than candidate lengths.
  \item \rev{\textbf{RQ11.} Training on \suite helps a late-interaction model \latenew{more than} a single-vector one, but the trained model does not beat the single vector. The untrained multi-vector models are below the single-vector \harrier (pplx-embed-v2-late-0.6B \latenew{.771}, LateOn \latenew{.724}, against \latenew{.792} on the \latenew{54} test sets); trained on the release data, \specterthree-late rises to \latenew{.824}, level with \specterthree-base (\latenew{.828}), while storing one vector per token.}
\end{itemize}

\rev{One gap remains: rerankers are still well ahead on the held-out tasks.} Late interaction does not close \rev{it} at this size: \specterthree-late matches \specterthree-base (\latenew{.824 against .828} overall, .899 against .894 on the held-out tasks), at the cost of one stored vector per token.

\addcontentsline{toc}{section}{References}
\bibliography{custom}

\clearpage
\appendix

\section{Development results for every model}
\label{app:dev}

\begin{table}[!htbp]
  \centering
  \footnotesize
  \setlength{\tabcolsep}{4pt}
  \begin{adjustbox}{max width=\linewidth}
  \begin{tabular}{@{}l l rr rr rr@{}}
    \toprule
    & & \multicolumn{2}{c}{All (28)} & \multicolumn{2}{c}{Trained (17)} & \multicolumn{2}{c}{Held-out (11)} \\
    \cmidrule(lr){3-4} \cmidrule(lr){5-6} \cmidrule(l){7-8}
    Model & Size & nDCG@10 & MRR & nDCG@10 & MRR & nDCG@10 & MRR \\
    \midrule
    \rowcolor{ai2beige}\multicolumn{8}{@{}l}{\textit{\specterthree}} \\
    \rowcolor{ai2pinklight}\specterthree-large & 4B & .870 & .836 & .847 & .807 & .906 & .881 \\
    \rowcolor{ai2pinklight}\specterthree-base & 0.6B & .857 & .820 & .835 & .793 & .891 & .863 \\
    \rowcolor{ai2pinklight}\specterthree-small & 270M & .827 & .784 & .800 & .750 & .869 & .836 \\
    \rowcolor{ai2beige}\multicolumn{8}{@{}l}{\textit{Embedding models}} \\
    Octen-Embedding-4B & 4B & .835 & .794 & .802 & .753 & .886 & .857 \\
    Qwen3-Embedding-4B & 4B & .822 & .778 & .786 & .733 & .878 & .848 \\
    \harrier & 0.6B & .810 & .763 & .770 & .715 & .870 & .837 \\
    Octen-Embedding-0.6B & 0.6B & .803 & .756 & .770 & .716 & .854 & .817 \\
    Qwen3-Embedding-0.6B & 0.6B & .800 & .752 & .768 & .713 & .850 & .814 \\
    harrier-270M & 270M & .786 & .736 & .746 & .688 & .848 & .812 \\
    mxbai-large (S2 production) & 335M & .779 & .730 & .736 & .677 & .846 & .811 \\
    \spectertwo (proximity) & 110M & .731 & .673 & .705 & .641 & .772 & .722 \\
    \spectertwo (ad-hoc query) & 110M & .723 & .662 & .697 & .630 & .763 & .711 \\
    SciNCL & 110M & .713 & .654 & .689 & .623 & .751 & .702 \\
    SciTBERT & 149M & .686 & .622 & .659 & .588 & .727 & .674 \\
    \rowcolor{ai2beige}\multicolumn{8}{@{}l}{\textit{Rerankers}} \\
    \zerank $+$ pplx-decider & 4B+27B & .898 & .870 & .871 & .836 & .939 & .922 \\
    pplx-decider & 27B & .885 & .855 & .867 & .833 & .913 & .889 \\
    \zerank & 4B & .878 & .845 & .841 & .799 & .934 & .916 \\
    pplx-decider-flash & 4B & .826 & .783 & .815 & .771 & .844 & .802 \\
    \bottomrule
  \end{tabular}
  \end{adjustbox}
  \caption{Development results for every model except the test-only baselines DenseOn, PaECTER, patembed-large and the academic-search fine-tune of Qwen3-Embedding-0.6B (macro nDCG@10 and MRR over the \ndev development sets). The development sets choose every option and checkpoint; the test results are in Table~\ref{tab:main}.}
  \label{tab:app-dev}
\end{table}

Table~\ref{tab:app-dev} gives development results on the \ndev development sets, on which every option and checkpoint was chosen (\S\ref{sec:ablations}). \specterthree-large leads the embedders on both groups (.847 trained, .906 held-out), followed by \specterthree-base. The ensemble of \zerank and pplx-decider stays ahead of every embedder on both groups (.871 and .939); test results are in Table~\ref{tab:main}.

\subsection{Ranking against all augmented candidates}
\label{app:dev-unfiltered}

\begin{table}[!htbp]
  \centering
  \footnotesize
  \setlength{\tabcolsep}{4pt}
  \begin{adjustbox}{max width=\linewidth}
  \begin{tabular}{@{}l l rr rr rr@{}}
    \toprule
    & & \multicolumn{2}{c}{All (27)} & \multicolumn{2}{c}{Trained (16)} & \multicolumn{2}{c}{Held-out (11)} \\
    \cmidrule(lr){3-4} \cmidrule(lr){5-6} \cmidrule(l){7-8}
    Model & Size & Kept & All cand. & Kept & All cand. & Kept & All cand. \\
    \midrule
    \rowcolor{ai2beige}\multicolumn{8}{@{}l}{\textit{\specterthree}} \\
    \rowcolor{ai2pinklight}\specterthree-large & 4B & .867 & .617 & .841 & .593 & .906 & .651 \\
    \rowcolor{ai2pinklight}\specterthree-base & 0.6B & .854 & .607 & .829 & .583 & .891 & .642 \\
    \rowcolor{ai2pinklight}\specterthree-small & 270M & .824 & .582 & .792 & .548 & .869 & .631 \\
    \rowcolor{ai2beige}\multicolumn{8}{@{}l}{\textit{Late interaction}} \\
    \rowcolor{ai2pinklight}\specterthree-late & 0.6B & .852 & .604 & .823 & .572 & .894 & .650 \\
    \rowcolor{ai2beige}\multicolumn{8}{@{}l}{\textit{Embedding models}} \\
    Octen-Embedding-4B & 4B & .832 & .584 & .794 & .544 & .886 & .643 \\
    Qwen3-Embedding-4B & 4B & .819 & .576 & .777 & .532 & .878 & .640 \\
    \harrier & 0.6B & .805 & .563 & .761 & .514 & .870 & .634 \\
    Octen-Embedding-0.6B & 0.6B & .799 & .560 & .761 & .517 & .854 & .623 \\
    Qwen3-Embedding-0.6B & 0.6B & .796 & .560 & .758 & .518 & .850 & .622 \\
    harrier-270M & 270M & .781 & .542 & .735 & .491 & .848 & .618 \\
    \bottomrule
  \end{tabular}
  \end{adjustbox}
  \caption{Development results against the candidates GPT-6.1 kept (\emph{Kept}) and against every candidate of the augmented source, before any filter (\emph{All cand.}), on the 27 development sets with GPT-6.1 labels, that is, all but S2AND (macro nDCG@10; same queries and positives in both columns). \emph{Kept} is the set-by-set result behind Table~\ref{tab:app-dev}; the averages differ from that table only because S2AND is left out.}
  \label{tab:app-dev-unfiltered}
\end{table}

All prior results, including the dev-only ablations in \ref{sec:ablations} rank a query against the negatives kept after filtering by GPT-6.1 (\S\ref{sec:data-labels}). To confirm that the comparison between models does not depend solely on that labeling, we score ten models again on copies of 27 development sets that keep the same queries and positives but retain every candidate after BM25 augmentation. These are all the development sets except S2AND, which has no version that is not GPT-labeled. The unfiltered copies hold 18.2M negatives against 2.3M, and the median set grows from 18 to 25 negatives per row.

Scores fall by .24--.25 nDCG@10 for every model (Table~\ref{tab:app-dev-unfiltered}), as expected when candidates that GPT-6.1 did not judge clearly worse than the positive are counted as negatives. However, the ordering of the models is nearly unchanged: Kendall's $\tau$ between the two columns is .96 over all 27 sets (95\% interval [.91, 1.00], from a paired bootstrap that resamples queries, 1,000 draws, shared by all models and both columns). Of the 45 model pairs comparisons, 40 differences are statistically significant and in the same direction with and without the filter, and no pair is significantly ordered one way with the filter and the other way without it. \specterthree-large stays first, and each \specterthree model stays significantly ahead of its untrained base model. The trained and held-out groups also agree ($\tau$ .87 [.82, .96] and .96 [.78, 1.00]).

Two limits apply. GPT-6.1 saw at most 50 negatives per query and positive, so on the 17 sets where some rows have more candidates than that, the unfiltered copies also contain candidates it never judged. \unf{We measured how much this matters for \specterthree-base. On the rows where a positive is ranked first against the kept candidates but not against all the mined candidates, we check how often the candidate ranked first is one GPT-6.1 never judged. For 6 sets, it is under 1\% of these rows and on the remaining 11 it ranges from 9--89\% (CURE and BioASQ are the most heavily affected due to a large number of potential negative candidates) with an average of 64\% when pooling across the 11 sets.} Second, single sets are less stable than the averages: the best model is the same with and without the filter on 18 of the 27 sets (median per-set $\tau$ .78). \unf{For most of the remaining 9 sets, the margins between the models on both sets are small, around .01 nDCG@10 or less. The largest observed difference is on GSRM, which is a set where we have generally observed wide confidence intervals.}

\section{Results per set}
\label{app:sets}

Tables~\ref{tab:app-test-sets}, \ref{tab:app-dev-sets} and~\ref{tab:app-hay-sets} give the per-set scores behind the averages in \S\ref{sec:results} and Table~\ref{tab:app-dev}, for the three \specterthree models, their base models, \spectertwo, the production model and the two rerankers. Table~\ref{tab:app-ladder-sets} gives the recipe ladder per development set, and Table~\ref{tab:app-hay-small} retrieval on the six test sets too small for the deep-recall columns of Table~\ref{tab:haystack}.

\begin{table}[p]
  \centering
  \scriptsize
  \setlength{\tabcolsep}{4pt}
  \renewcommand{\arraystretch}{0.95}
  \begin{adjustbox}{max width=\linewidth}
  \begin{tabular}{@{}l rrrrrrrrrr@{}}
    \toprule
    Set & \rotatebox{70}{S3-S} & \rotatebox{70}{S3-B} & \rotatebox{70}{S3-L} & \rotatebox{70}{h-270M} & \rotatebox{70}{harrier} & \rotatebox{70}{Octen-4B} & \rotatebox{70}{SPECTER2} & \rotatebox{70}{mxbai} & \rotatebox{70}{zerank-2} & \rotatebox{70}{decider} \\
    \midrule
    \rowcolor{ai2beige}\multicolumn{11}{@{}l}{\textit{Trained tasks}} \\
    Abstractive descriptions & .967 & .978 & \textbf{.982} & .938 & .940 & .959 & .924 & .935 & .986 & .992 \\
    Citations & .736 & .760 & \textbf{.774} & .720 & .736 & .737 & .675 & .715 & .795 & .794 \\
    Citations (\texttt{\_out}) & .719 & .743 & \textbf{.760} & .695 & .716 & .717 & .660 & .696 & .767 & .779 \\
    Patent citations & .683 & .709 & \textbf{.743} & .660 & .675 & .696 & .571 & .647 & .753 & .741 \\
    Patent citations (\texttt{\_out}) & .627 & .663 & \textbf{.720} & .580 & .596 & .655 & .476 & .582 & .704 & .678 \\
    Paper & .804 & .829 & \textbf{.841} & .780 & .794 & .815 & .747 & .788 & .874 & .908 \\
    Quote & .805 & .841 & \textbf{.846} & .722 & .758 & .823 & .733 & .735 & .824 & .917 \\
    Statement & .855 & .870 & \textbf{.890} & .838 & .856 & .860 & .808 & .831 & .890 & .871 \\
    Search & .971 & \textbf{.980} & .974 & .955 & .957 & .950 & .883 & .944 & .979 & .987 \\
    Search (\texttt{\_out}) & .953 & \textbf{.959} & .956 & .934 & .929 & .937 & .845 & .935 & .964 & .967 \\
    PatentMatch & .442 & .468 & \textbf{.490} & .402 & .405 & .473 & .379 & .406 & .510 & .483 \\
    QASPER & .802 & .905 & \textbf{.956} & .709 & .847 & .887 & .624 & .631 & .959 & .994 \\
    BELB & .933 & .974 & \textbf{.983} & .551 & .624 & .721 & .566 & .502 & .860 & .962 \\
    Quote, long context & .867 & .877 & \textbf{.885} & .861 & .865 & .878 & .827 & .849 & .919 & .927 \\
    S2AND & .935 & .943 & \textbf{.951} & .926 & .932 & .929 & .928 & .929 & .931 & .932 \\
    Long-query quote & .739 & \textbf{.840} & .816 & .612 & .659 & .760 & .694 & .606 & .731 & .913 \\
    Long-query paper & .712 & .741 & \textbf{.762} & .683 & .681 & .734 & .605 & .651 & .812 & .862 \\
    \rowcolor{ai2beige}\multicolumn{11}{@{}l}{\textit{Held-out tasks}} \\
    MDCR & .815 & .843 & \textbf{.871} & .816 & .850 & .843 & .769 & .819 & .885 & .904 \\
    CURE & .704 & .776 & \textbf{.781} & .642 & .685 & .752 & .462 & .668 & .936 & .863 \\
    HealthVer & .817 & \textbf{.862} & .854 & .778 & .828 & .831 & .565 & .654 & .897 & .844 \\
    BioASQ Synergy papers & .956 & .964 & \textbf{.973} & .954 & .959 & .965 & .832 & .949 & .995 & .996 \\
    MeSH & .890 & \textbf{.900} & .897 & .852 & .835 & .868 & .820 & .881 & .921 & .854 \\
    MeSH (\texttt{\_out}) & .899 & .917 & \textbf{.918} & .861 & .844 & .890 & .840 & .880 & .937 & .863 \\
    MIR & .784 & .809 & \textbf{.833} & .771 & .794 & .823 & .702 & .764 & .844 & .886 \\
    BioASQ answers & .994 & .995 & .997 & .993 & .993 & \textbf{.997} & .945 & .993 & 1.000 & .999 \\
    BioASQ Synergy snippets & .969 & .976 & .984 & .943 & .959 & \textbf{.985} & .862 & .956 & .994 & .992 \\
    \rowcolor{ai2beige}\multicolumn{11}{@{}l}{\textit{Test-only: science}} \\
    SciDocs & .442 & .486 & .496 & .427 & .484 & \textbf{.539} & .342 & .457 & .503 & .610 \\
    TREC BioGen & .884 & .906 & \textbf{.918} & .883 & .903 & .914 & .799 & .870 & .976 & .988 \\
    NFCorpus & .409 & .423 & \textbf{.441} & .390 & .401 & .420 & .281 & .404 & .469 & .467 \\
    TREC-COVID & .688 & .694 & \textbf{.747} & .670 & .661 & .721 & .474 & .573 & .770 & .824 \\
    RELISH & .872 & .882 & \textbf{.897} & .860 & .875 & .882 & .833 & .861 & .904 & .918 \\
    LR-Bench PC & .903 & \textbf{.912} & .907 & .876 & .887 & .889 & .793 & .884 & .916 & .918 \\
    LR-Bench RC & .901 & .916 & \textbf{.919} & .864 & .874 & .907 & .878 & .881 & .907 & .907 \\
    LitSearch & .963 & .973 & \textbf{.987} & .954 & .958 & .981 & .901 & .945 & .988 & .995 \\
    ADHTEB (4 cohorts) & .870 & .918 & \textbf{.960} & .847 & .862 & .957 & .866 & .921 & .953 & .977 \\
    \rowcolor{ai2beige}\multicolumn{11}{@{}l}{\textit{Test-only: PatenTEB}} \\
    Retrieval (mixed) & .961 & .974 & \textbf{.982} & .949 & .967 & .968 & .859 & .943 & .984 & .987 \\
    Retrieval (out) & .883 & .906 & \textbf{.935} & .864 & .890 & .906 & .696 & .835 & .923 & .944 \\
    Effect $\rightarrow$ full & .925 & \textbf{.929} & .928 & .907 & .921 & .925 & .841 & .912 & .943 & .958 \\
    Effect $\rightarrow$ substance & .917 & .915 & \textbf{.934} & .886 & .892 & .910 & .814 & .913 & .930 & .945 \\
    Retrieval (in) & .975 & .981 & \textbf{.989} & .965 & .977 & .984 & .904 & .961 & .990 & .995 \\
    Problem $\rightarrow$ full & .995 & .993 & .994 & .995 & .996 & \textbf{.997} & .963 & .991 & .998 & 1.000 \\
    Problem $\rightarrow$ solution & .988 & .988 & .993 & .989 & .986 & \textbf{.994} & .947 & .982 & .992 & .998 \\
    Title $\rightarrow$ full & .997 & .995 & .996 & .994 & \textbf{.998} & .997 & .941 & .995 & .998 & .998 \\
    \rowcolor{ai2beige}\multicolumn{11}{@{}l}{\textit{Test-only: PatRepEval}} \\
    Patent $\rightarrow$ cited patent & .626 & .664 & \textbf{.725} & .603 & .629 & .721 & .570 & .599 & .717 & .811 \\
    Patent $\rightarrow$ cited paper & .613 & .675 & \textbf{.729} & .588 & .644 & .712 & .543 & .587 & .716 & .782 \\
    Paper $\rightarrow$ citing patent & .682 & .727 & \textbf{.762} & .651 & .681 & .730 & .661 & .643 & .779 & .843 \\
    Paper $\rightarrow$ disclosing patent & .980 & \textbf{.987} & .985 & .978 & .982 & .972 & .953 & .984 & .986 & .991 \\
    Patent $\rightarrow$ inventor's paper & .619 & .681 & \textbf{.719} & .580 & .600 & .680 & .548 & .561 & .686 & .693 \\
    Paper $\rightarrow$ author's patent & .658 & .704 & \textbf{.758} & .636 & .682 & .726 & .655 & .637 & .726 & .779 \\
    Same inventor & .680 & .720 & \textbf{.751} & .664 & .698 & .741 & .658 & .675 & .741 & .820 \\
    Same initial assignee & .695 & .731 & .759 & .671 & .718 & \textbf{.760} & .685 & .691 & .765 & .859 \\
    Patent co-citation & .598 & .635 & \textbf{.671} & .589 & .605 & .670 & .577 & .587 & .685 & .767 \\
    Paper co-citation & .618 & .659 & \textbf{.683} & .598 & .639 & .674 & .597 & .599 & .671 & .726 \\
    Assignee patent match & .608 & .622 & \textbf{.645} & .598 & .620 & .638 & .597 & .605 & .638 & .644 \\
    \bottomrule
  \end{tabular}
  \end{adjustbox}
  \caption{Test results per set (nDCG@10, every row; \ntest sets). S3-S / S3-B / S3-L: \specterthree-small / base / large; h-270M: harrier-270M; harrier: \harrier; Octen-4B: Octen-Embedding-4B; SPECTER2: \spectertwo (proximity); mxbai: mxbai-large (S2 production); zerank-2 and decider (pplx-decider, 27B) are rerankers. Bold: best embedder in the row.}
  \label{tab:app-test-sets}
\end{table}

\begin{table}[p]
  \centering
  \scriptsize
  \setlength{\tabcolsep}{4pt}
  \renewcommand{\arraystretch}{0.95}
  \begin{adjustbox}{max width=\linewidth}
  \begin{tabular}{@{}l rrrrrrrrrr@{}}
    \toprule
    Set & \rotatebox{70}{S3-S} & \rotatebox{70}{S3-B} & \rotatebox{70}{S3-L} & \rotatebox{70}{h-270M} & \rotatebox{70}{harrier} & \rotatebox{70}{Octen-4B} & \rotatebox{70}{SPECTER2} & \rotatebox{70}{mxbai} & \rotatebox{70}{zerank-2} & \rotatebox{70}{decider} \\
    \midrule
    \rowcolor{ai2beige}\multicolumn{11}{@{}l}{\textit{Trained tasks}} \\
    Abstractive descriptions & .964 & .977 & \textbf{.982} & .940 & .947 & .962 & .930 & .949 & .987 & .996 \\
    BELB & .927 & .975 & \textbf{.984} & .523 & .570 & .685 & .552 & .462 & .837 & .953 \\
    Citations & .731 & .751 & \textbf{.767} & .714 & .744 & .733 & .656 & .711 & .780 & .787 \\
    Citations (\texttt{\_out}) & .720 & .737 & \textbf{.763} & .698 & .726 & .733 & .658 & .707 & .768 & .786 \\
    Paper & .773 & .801 & \textbf{.813} & .755 & .768 & .788 & .712 & .757 & .841 & .877 \\
    Patent citations & .664 & .696 & \textbf{.731} & .643 & .659 & .696 & .574 & .645 & .738 & .744 \\
    Patent citations (\texttt{\_out}) & .665 & .707 & \textbf{.744} & .611 & .634 & .682 & .507 & .594 & .742 & .697 \\
    PatentMatch & .572 & .596 & .623 & .548 & .553 & \textbf{.626} & .437 & .542 & .642 & .554 \\
    QASPER & .844 & .924 & \textbf{.965} & .794 & .880 & .914 & .683 & .701 & .965 & .989 \\
    Quote & .786 & \textbf{.836} & .824 & .708 & .746 & .805 & .703 & .722 & .831 & .917 \\
    Search & .939 & \textbf{.964} & .952 & .922 & .936 & .925 & .844 & .925 & .957 & .961 \\
    Search (\texttt{\_out}) & .954 & \textbf{.969} & .965 & .936 & .936 & .942 & .871 & .937 & .984 & .980 \\
    Statement & .804 & .822 & \textbf{.848} & .773 & .796 & .810 & .749 & .770 & .839 & .839 \\
    Long-query quote & .747 & \textbf{.859} & .825 & .631 & .673 & .794 & .706 & .636 & .729 & .941 \\
    Long-query paper & .742 & .791 & \textbf{.800} & .730 & .760 & .773 & .693 & .709 & .821 & .873 \\
    S2AND & .937 & .947 & \textbf{.956} & .927 & .933 & .932 & .931 & .932 & .933 & .933 \\
    Quote, long context & .838 & .849 & \textbf{.857} & .830 & .833 & .838 & .781 & .812 & .902 & .917 \\
    \rowcolor{ai2beige}\multicolumn{11}{@{}l}{\textit{Held-out tasks}} \\
    BioASQ Synergy papers & .937 & .949 & \textbf{.957} & .930 & .945 & .949 & .794 & .936 & .982 & .984 \\
    BioASQ Synergy snippets & .936 & .943 & \textbf{.966} & .914 & .931 & .964 & .817 & .914 & .983 & .980 \\
    BioASQ answers & .978 & .979 & \textbf{.987} & .974 & .976 & .986 & .928 & .975 & .996 & .995 \\
    CURE & .708 & .786 & \textbf{.815} & .660 & .730 & .782 & .498 & .686 & .945 & .877 \\
    GSRM & .794 & .817 & \textbf{.849} & .762 & .803 & .828 & .774 & .770 & .826 & .803 \\
    HealthVer & .819 & \textbf{.862} & .856 & .774 & .827 & .830 & .572 & .676 & .896 & .865 \\
    MDCR & .818 & .840 & \textbf{.863} & .810 & .838 & .841 & .775 & .817 & .892 & .912 \\
    MeSH & .891 & .896 & \textbf{.900} & .852 & .834 & .870 & .819 & .886 & .927 & .855 \\
    MeSH (\texttt{\_out}) & .896 & .908 & \textbf{.910} & .863 & .839 & .867 & .846 & .890 & .932 & .869 \\
    MIR & .807 & .833 & \textbf{.870} & .811 & .858 & .852 & .737 & .783 & .898 & .905 \\
    SciFact & .976 & .993 & \textbf{.993} & .982 & .991 & .982 & .930 & .977 & 1.000 & .998 \\
    \bottomrule
  \end{tabular}
  \end{adjustbox}
  \caption{Development results per set (nDCG@10, every row; \ndev sets). S3-S / S3-B / S3-L: \specterthree-small / base / large; h-270M: harrier-270M; harrier: \harrier; Octen-4B: Octen-Embedding-4B; SPECTER2: \spectertwo (proximity); mxbai: mxbai-large (S2 production); zerank-2 and decider (pplx-decider, 27B) are rerankers. Bold: best embedder in the row.}
  \label{tab:app-dev-sets}
\end{table}

\begin{table}[p]
  \centering
  \scriptsize
  \setlength{\tabcolsep}{4pt}
  \renewcommand{\arraystretch}{0.95}
  \begin{adjustbox}{max width=\linewidth}
  \begin{tabular}{@{}l rrrrrrrr@{}}
    \toprule
    Set & \rotatebox{70}{S3-S} & \rotatebox{70}{S3-B} & \rotatebox{70}{S3-L} & \rotatebox{70}{h-270M} & \rotatebox{70}{harrier} & \rotatebox{70}{Octen-4B} & \rotatebox{70}{SPECTER2} & \rotatebox{70}{mxbai} \\
    \midrule
    \rowcolor{ai2beige}\multicolumn{9}{@{}l}{\textit{Trained tasks}} \\
    Abstractive descriptions & .994 & \textbf{.997} & .996 & .979 & .982 & .990 & .950 & .983 \\
    Citations & .971 & .974 & \textbf{.977} & .965 & .968 & .962 & .939 & .963 \\
    Citations (\texttt{\_out}) & .973 & .979 & \textbf{.981} & .968 & .973 & .967 & .948 & .968 \\
    Patent citations & .863 & .876 & \textbf{.883} & .846 & .860 & .864 & .715 & .840 \\
    Patent citations (\texttt{\_out}) & .891 & .903 & \textbf{.914} & .867 & .889 & .902 & .712 & .865 \\
    Paper & .980 & .986 & \textbf{.990} & .976 & .985 & .988 & .943 & .971 \\
    Quote & .970 & \textbf{.984} & .980 & .893 & .938 & .972 & .920 & .900 \\
    Statement & .996 & .998 & \textbf{.999} & .985 & .992 & .998 & .977 & .992 \\
    Search & .998 & .998 & \textbf{.998} & .996 & .997 & .996 & .974 & .996 \\
    Search (\texttt{\_out}) & .996 & .998 & \textbf{.998} & .996 & .994 & .996 & .971 & .991 \\
    PatentMatch & .919 & .945 & \textbf{.965} & .874 & .890 & .941 & .671 & .892 \\
    QASPER & .993 & .998 & \textbf{1.000} & .975 & .996 & .995 & .973 & .937 \\
    BELB & .769 & .766 & \textbf{.828} & .498 & .480 & .613 & .663 & .613 \\
    Quote, long context & .995 & .998 & \textbf{.999} & .996 & .997 & .996 & .983 & .993 \\
    S2AND$^{\dagger}$ & .949 & .952 & \textbf{.957} & .944 & .946 & .944 & .946 & .945 \\
    Long-query quote & .975 & .967 & \textbf{.985} & .899 & .931 & .977 & .922 & .903 \\
    Long-query paper & .997 & \textbf{.998} & .998 & .997 & .997 & .997 & .991 & .994 \\
    \rowcolor{ai2beige}\multicolumn{9}{@{}l}{\textit{Held-out tasks}} \\
    MDCR & .998 & \textbf{.999} & .999 & .997 & .999 & .997 & .992 & .998 \\
    CURE & .990 & .992 & .992 & .990 & \textbf{.993} & .992 & .940 & .989 \\
    HealthVer & .973 & .972 & \textbf{.982} & .968 & .979 & .977 & .824 & .926 \\
    BioASQ Synergy papers & .994 & .996 & \textbf{.996} & .992 & .994 & .992 & .934 & .986 \\
    MeSH & .955 & \textbf{.961} & .955 & .933 & .942 & .939 & .881 & .930 \\
    MeSH (\texttt{\_out}) & .963 & \textbf{.969} & .965 & .945 & .951 & .951 & .914 & .942 \\
    MIR$^{\dagger}$ & .916 & .935 & \textbf{.941} & .917 & .934 & .937 & .901 & .910 \\
    BioASQ answers & .998 & .999 & \textbf{.999} & .997 & .996 & .999 & .981 & .998 \\
    BioASQ Synergy snippets & .992 & .995 & \textbf{.996} & .983 & .988 & .995 & .930 & .986 \\
    \rowcolor{ai2beige}\multicolumn{9}{@{}l}{\textit{Test-only: science}} \\
    SciDocs & .885 & .923 & .911 & .887 & .927 & \textbf{.931} & .888 & .903 \\
    TREC BioGen & .991 & .995 & .995 & .990 & .993 & \textbf{.995} & .963 & .982 \\
    NFCorpus & .659 & .671 & \textbf{.694} & .638 & .657 & .662 & .506 & .658 \\
    TREC-COVID & .567 & .579 & \textbf{.587} & .560 & .579 & .565 & .394 & .472 \\
    RELISH & .997 & .997 & .997 & .996 & \textbf{.997} & .996 & .986 & .996 \\
    LR-Bench PC$^{\dagger}$ & .960 & .970 & \textbf{.975} & .955 & .964 & .963 & .959 & .956 \\
    LR-Bench RC$^{\dagger}$ & .932 & .951 & \textbf{.959} & .907 & .921 & .952 & .919 & .920 \\
    LitSearch$^{\dagger}$ & .968 & .986 & \textbf{.995} & .963 & .980 & .990 & .918 & .957 \\
    ADHTEB (4 cohorts)$^{\dagger}$ & .955 & \textbf{.988} & .986 & .922 & .946 & .986 & .949 & .969 \\
    \rowcolor{ai2beige}\multicolumn{9}{@{}l}{\textit{Test-only: PatenTEB}} \\
    Retrieval (mixed) & .986 & .994 & \textbf{.997} & .980 & .991 & .993 & .835 & .969 \\
    Retrieval (out) & .948 & .964 & \textbf{.971} & .927 & .953 & .961 & .714 & .911 \\
    Effect $\rightarrow$ full & .980 & \textbf{.985} & .985 & .976 & .976 & .983 & .935 & .976 \\
    Effect $\rightarrow$ substance & .978 & .977 & \textbf{.982} & .955 & .964 & .967 & .903 & .977 \\
    Retrieval (in) & .992 & .996 & \textbf{.998} & .985 & .991 & .997 & .893 & .981 \\
    Problem $\rightarrow$ full & .996 & .995 & .995 & .997 & \textbf{.997} & .995 & .940 & .990 \\
    Problem $\rightarrow$ solution & .990 & .991 & \textbf{.998} & .984 & .988 & .995 & .923 & .981 \\
    Title $\rightarrow$ full & .991 & \textbf{.993} & .993 & .979 & .986 & .992 & .872 & .986 \\
    \rowcolor{ai2beige}\multicolumn{9}{@{}l}{\textit{Test-only: PatRepEval}} \\
    Patent $\rightarrow$ cited patent & .950 & .962 & \textbf{.969} & .934 & .951 & .962 & .796 & .930 \\
    Patent $\rightarrow$ cited paper & .912 & .923 & \textbf{.925} & .903 & .914 & .910 & .804 & .896 \\
    Paper $\rightarrow$ citing patent & .966 & .970 & \textbf{.974} & .953 & .963 & .955 & .893 & .944 \\
    Paper $\rightarrow$ disclosing patent & \textbf{1.000} & \textbf{1.000} & \textbf{1.000} & \textbf{1.000} & \textbf{1.000} & \textbf{1.000} & .999 & \textbf{1.000} \\
    Patent $\rightarrow$ inventor's paper & .778 & .796 & \textbf{.805} & .727 & .760 & .773 & .610 & .750 \\
    Paper $\rightarrow$ author's patent & .958 & .965 & \textbf{.968} & .932 & .946 & .938 & .861 & .937 \\
    Same inventor & .409 & .423 & \textbf{.451} & .394 & .413 & .432 & .336 & .404 \\
    Same initial assignee & .602 & .613 & \textbf{.627} & .594 & .616 & .625 & .518 & .591 \\
    Patent co-citation & .597 & .624 & \textbf{.656} & .578 & .616 & .639 & .450 & .580 \\
    Paper co-citation & .455 & .477 & \textbf{.484} & .448 & .472 & .454 & .384 & .444 \\
    Assignee patent match & .726 & .743 & \textbf{.767} & .721 & .734 & .739 & .616 & .726 \\
    \bottomrule
  \end{tabular}
  \end{adjustbox}
  \caption{Retrieval results per set: each test query against its split's whole corpus, Recall@500; $^{\dagger}$sets too small for deep recall (some query ranks at most 1,000 documents), Recall@50. S3-S / S3-B / S3-L: \specterthree-small / base / large; h-270M: harrier-270M; harrier: \harrier; Octen-4B: Octen-Embedding-4B; SPECTER2: \spectertwo (proximity); mxbai: mxbai-large (S2 production); Bold: best embedder in the row.}
  \label{tab:app-hay-sets}
\end{table}

\begin{table}[!htbp]
  \centering
  \footnotesize
  \setlength{\tabcolsep}{3.5pt}
  \begin{adjustbox}{max width=\linewidth}
  \begin{tabular}{@{}l rr rr rr rr rr rr@{}}
    \toprule
    & \multicolumn{2}{c}{ADHTEB} & \multicolumn{2}{c}{LitSearch} & \multicolumn{2}{c}{LR-Bench PC} & \multicolumn{2}{c}{LR-Bench RC} & \multicolumn{2}{c}{MIR} & \multicolumn{2}{c}{S2AND} \\
    \cmidrule(lr){2-3} \cmidrule(lr){4-5} \cmidrule(lr){6-7} \cmidrule(lr){8-9} \cmidrule(lr){10-11} \cmidrule(lr){12-13}
    Model & R@50 & R@100 & R@50 & R@100 & R@50 & R@100 & R@50 & R@100 & R@50 & R@100 & R@50 & R@100 \\
    \midrule
    \rowcolor{ai2pinklight}\specterthree-large & .986 & .993 & .995 & .998 & .975 & .994 & .959 & .979 & .941 & .964 & .957 & .984 \\
    \rowcolor{ai2pinklight}\specterthree-base & .988 & .999 & .986 & .993 & .970 & .993 & .951 & .977 & .935 & .957 & .952 & .981 \\
    \rowcolor{ai2pinklight}\specterthree-small & .955 & .983 & .968 & .986 & .960 & .984 & .932 & .968 & .916 & .944 & .949 & .979 \\
    \midrule
    Octen-Embedding-4B & .986 & .992 & .990 & .994 & .963 & .980 & .952 & .973 & .937 & .958 & .944 & .975 \\
    Qwen3-Embedding-4B & .978 & .991 & .987 & .996 & .955 & .980 & .937 & .965 & .943 & .961 & .941 & .975 \\
    \harrier & .946 & .991 & .980 & .996 & .964 & .982 & .921 & .964 & .934 & .959 & .946 & .979 \\
    mxbai-large (S2 production) & .969 & .993 & .957 & .980 & .956 & .975 & .920 & .954 & .910 & .949 & .945 & .977 \\
    harrier-270M & .922 & .964 & .963 & .984 & .955 & .976 & .907 & .959 & .917 & .940 & .944 & .976 \\
    \spectertwo (proximity) & .949 & .976 & .918 & .966 & .959 & .985 & .919 & .961 & .901 & .937 & .946 & .977 \\
    \bottomrule
  \end{tabular}
  \end{adjustbox}
  \caption{Retrieval on the 6 test sets too small for the deep-recall columns of Table~\ref{tab:haystack} (some query ranks at most 1,000 documents): Recall@50 and Recall@100, mean over queries.}
  \label{tab:app-hay-small}
\end{table}

\begin{table}[p]
  \centering
  \scriptsize
  \setlength{\tabcolsep}{4pt}
  \renewcommand{\arraystretch}{0.95}
  \begin{adjustbox}{max width=\linewidth}
  \begin{tabular}{@{}l rrrrrrrr@{}}
    \toprule
    Set & {L0} & {L1} & {L2} & {L3} & {L4} & {L5} & {L6} & {L7} \\
    \midrule
    \rowcolor{ai2beige}\multicolumn{9}{@{}l}{\textit{Trained tasks}} \\
    Abstractive descriptions & .947 & .976 & \textbf{.978} & .975 & .978 & .977 & .977 & .975 \\
    BELB & .570 & .956 & .973 & .977 & .957 & .976 & \textbf{.977} & .973 \\
    Citations & .744 & .741 & .747 & .754 & \textbf{.761} & .758 & .757 & .753 \\
    Citations (\texttt{\_out}) & .726 & .737 & \textbf{.747} & .744 & .744 & .743 & .743 & .738 \\
    Paper & .768 & .781 & .797 & .801 & \textbf{.806} & .805 & .800 & .799 \\
    Patent citations & .659 & .665 & .698 & .695 & \textbf{.702} & .701 & .700 & .693 \\
    Patent citations (\texttt{\_out}) & .634 & .582 & .695 & .699 & .703 & .704 & \textbf{.709} & .705 \\
    PatentMatch & .553 & .479 & .532 & .544 & .588 & .585 & \textbf{.606} & .600 \\
    QASPER & .880 & .900 & .935 & \textbf{.943} & .942 & .943 & .939 & .932 \\
    Quote & .746 & .815 & .840 & .854 & .835 & \textbf{.855} & .852 & .843 \\
    Search & .936 & .963 & \textbf{.972} & .968 & .967 & .970 & .966 & .966 \\
    Search (\texttt{\_out}) & .936 & .968 & .975 & .977 & \textbf{.977} & .977 & .969 & .972 \\
    Statement & .796 & .810 & .816 & .828 & .831 & \textbf{.832} & .829 & .824 \\
    Long-query quote & .673 & .808 & .879 & \textbf{.918} & .853 & .906 & .892 & .877 \\
    Long-query paper & .760 & .768 & .789 & .792 & \textbf{.794} & .793 & .788 & .790 \\
    S2AND & .933 & .940 & .950 & \textbf{.950} & .946 & .949 & .947 & .946 \\
    Quote, long context & .833 & .844 & .848 & .849 & .850 & .851 & .851 & \textbf{.852} \\
    \rowcolor{ai2beige}\multicolumn{9}{@{}l}{\textit{Held-out tasks}} \\
    BioASQ Synergy papers & .945 & .906 & .936 & .940 & \textbf{.953} & .952 & .950 & .949 \\
    BioASQ Synergy snippets & .931 & .935 & .937 & .943 & \textbf{.946} & .943 & .943 & .944 \\
    BioASQ answers & .976 & .978 & .979 & .980 & .980 & \textbf{.980} & .980 & .979 \\
    CURE & .730 & .738 & .752 & .761 & .795 & .782 & \textbf{.797} & .783 \\
    GSRM & .803 & .804 & .811 & .817 & .827 & .823 & \textbf{.831} & .825 \\
    HealthVer & .827 & .816 & .835 & .847 & .857 & .858 & .857 & \textbf{.861} \\
    MDCR & .838 & .825 & .829 & .830 & \textbf{.840} & .837 & .837 & .838 \\
    MeSH & .834 & .818 & .874 & .882 & .894 & .890 & .890 & \textbf{.894} \\
    MeSH (\texttt{\_out}) & .839 & .843 & .885 & .898 & .907 & .905 & \textbf{.910} & .907 \\
    MIR & \textbf{.858} & .826 & .857 & .852 & .843 & .841 & .835 & .835 \\
    SciFact & .991 & .963 & .986 & .990 & .993 & .991 & \textbf{.994} & .992 \\
    \bottomrule
  \end{tabular}
  \end{adjustbox}
  \caption{The recipe ladder per development set (nDCG@10 at each step's best checkpoint; Table~\ref{tab:ladder}). L7 is the \specterthree-base recipe trained on the full internal training data. Bold: best step in the row.}
  \label{tab:app-ladder-sets}
\end{table}

\section{Numbers behind the figures}
\label{app:fig-tables}

Tables~\ref{tab:ladder}, \ref{tab:compress-dev}, \ref{tab:compress-test} and~\ref{tab:compress-hay} give the numbers plotted in Figures~\ref{fig:ladder}, \ref{fig:compress-dev} and~\ref{fig:compress}, with the confidence intervals of the ladder steps, the compression options we did not keep, and rescoring (a float query against binary document codes).

\begin{table}[!htbp]
  \centering
  \footnotesize
  \setlength{\tabcolsep}{3pt}
  \begin{adjustbox}{max width=\linewidth}
  \begin{tabular}{@{}l l r r r r@{}}
    \toprule
    & Step & Trained & Held-out & All & $\Delta$ All \\
    \midrule
    L0 & \harrier, no training & .770 & .870 & .810 &  \\
    L1 & multi-task, hard negatives only & .808 & .859 & .828 & $+$.018$^{*}$ \\
    L2 & $+$ in-batch negatives & .834 & .880 & .852 & $+$.024$^{*}$ \\
    L3 & $+$ filtered rows & .839 & .885 & .857 & $+$.006$^{*}$ \\
    L4 & $+$ reranker distillation & .837 & .894 & .860 & $+$.002$^{*}$ \\
    L5 & $+$ per-task teacher gating & .843 & .891 & .862 & $+$.002$^{*}$ \\
    \rowcolor{ai2pinklight}L6 & $+$ teacher-based row selection & .841 & .893 & .862 & $-$.000 \\
    \cdashline{1-6}[1pt/2pt]\noalign{\vskip 2pt}
    \rowcolor{ai2pinklight}L7 & $+$ Matryoshka training & .838 & .891 & .859 & $-$.003$^{*}$ \\
    \bottomrule
  \end{tabular}
  \end{adjustbox}
  \caption{The recipe ladder on the \emph{development} sets (nDCG@10 at each run's best checkpoint; trained = 17 sets, held-out = 11, all = 28). Each step adds one component to the previous one (L4 also raises the hard negatives per row from five to ten, which on its own changes nothing) and is trained from the base model. $\Delta$ is the change in the overall mean from the previous step, from a paired bootstrap over queries; $^{*}$ marks a 95\% interval that excludes 0. L6 is the final loss and data recipe; L7 trains it with Matryoshka losses and is the released configuration (shown at 0.6B). Every ladder run trains on the full internal training data; the released models retrain L7 on the released data (\S\ref{sec:impl}).}
  \label{tab:ladder}
\end{table}

\begin{table}[!htbp]
  \centering
  \footnotesize
  \setlength{\tabcolsep}{3.5pt}
  \begin{tabular}{@{}l rrr rrr rrr@{}}
    \toprule
    & \multicolumn{3}{c}{Float} & \multicolumn{3}{c}{Binary} & \multicolumn{3}{c}{Rescoring} \\
    \cmidrule(lr){2-4} \cmidrule(lr){5-7} \cmidrule(lr){8-10}
    Dimensions & 1024 & 512 & 256 & 1024 & 512 & 256 & 1024 & 512 & 256 \\
    \midrule
    L6 (no Matryoshka) & .862 & .852 & .826 & .845 & .825 & .788 & .852 & .838 & .806 \\
    L7 (L6 $+$ Matryoshka) & .859 & .854 & .843 & .843 & .827 & .797 & .850 & .838 & .816 \\
    $+$ GOR & .859 & .854 & .843 & .841 & .825 & .796 & .849 & .838 & .815 \\
    $+$ QUARTO & .858 & .854 & .843 & .842 & .826 & .797 & .849 & .838 & .815 \\
    $+$ binary QAT & .858 & .853 & .842 & .841 & .826 & .796 & .849 & .838 & .816 \\
    \midrule
    $\Delta$ Matryoshka (L7 $-$ L6) & $-$.003$^{*}$ & $+$.002$^{*}$ & $+$.017$^{*}$ & $-$.002$^{*}$ & $+$.002 & $+$.008$^{*}$ & $-$.002$^{*}$ & $+$.000 & $+$.010$^{*}$ \\
    $\Delta$ GOR & $-$.000 & $-$.000 & $-$.000 & $-$.001 & $-$.002$^{*}$ & $-$.001 & $-$.001 & $-$.000 & $-$.000 \\
    $\Delta$ QUARTO & $-$.001 & $-$.000 & $-$.000 & $-$.001 & $-$.001 & $+$.000 & $-$.001 & $-$.000 & $-$.001 \\
    $\Delta$ binary QAT & $-$.001$^{*}$ & $-$.001 & $-$.001 & $-$.002$^{*}$ & $-$.001 & $-$.001 & $-$.001 & $-$.001 & $+$.000 \\
    \bottomrule
  \end{tabular}
  \caption{Matryoshka training and the compression options on the development sets (mean nDCG@10 over 28 sets). Float: the first $d$ dimensions, renormalized; binary: the sign of each dimension, ranked by Hamming distance; rescoring: a float query against binary documents. $\Delta$ rows compare at the same size and format, Matryoshka against L6 and the three options against L7 (0.6B); $^{*}$: the 95\% paired-bootstrap interval excludes 0.}
  \label{tab:compress-dev}
\end{table}

\begin{table}[!htbp]
  \centering
  \footnotesize
  \setlength{\tabcolsep}{3.5pt}
  \begin{adjustbox}{max width=\linewidth}
  \begin{tabular}{@{}r rrr rrr@{}}
    \toprule
    & \multicolumn{3}{c}{Untrained base} & \multicolumn{3}{c}{\specterthree} \\
    \cmidrule(lr){2-4} \cmidrule(lr){5-7}
    Dims & Float & Binary & Rescore & Float & Binary & Rescore \\
    \midrule
    \rowcolor{ai2beige}\multicolumn{7}{@{}l}{\textit{\specterthree-small (270M) vs harrier-oss-v1-270m}} \\
    640 & .771 & .735 & .750 & .802 & .780 & .791 \\
    512 & .768 & .725 & .742 & .800 & .775 & .787 \\
    256 & .746 & .685 & .706 & .788 & .750 & .766 \\
    \rowcolor{ai2beige}\multicolumn{7}{@{}l}{\textit{\specterthree-base (0.6B) vs harrier-oss-v1-0.6b}} \\
    1024 & .792 & .766 & .777 & .828 & .815 & .821 \\
    512 & .778 & .734 & .750 & .825 & .804 & .813 \\
    256 & .739 & .679 & .699 & .813 & .777 & .791 \\
    \rowcolor{ai2beige}\multicolumn{7}{@{}l}{\textit{\specterthree-large (4B) vs Octen-Embedding-4B}} \\
    2560 & .822 & .816 & .819 & .845 & .840 & .843 \\
    1024 & .820 & .808 & .813 & .845 & .834 & .839 \\
    512 & .812 & .789 & .799 & .841 & .821 & .830 \\
    256 & .798 & .759 & .774 & .834 & .801 & .815 \\
    \rowcolor{ai2beige}\multicolumn{7}{@{}l}{\textit{mxbai-large (S2 production), 1,024 dims}} \\
    1024 & .767 & .753 & .759 & -- & -- & -- \\
    \bottomrule
  \end{tabular}
  \end{adjustbox}
  \caption{Compressed embeddings on the 54 test sets (mean nDCG@10): truncated float, binary (sign, Hamming) and rescoring (float query against binary documents), each \specterthree model against its untrained base.}
  \label{tab:compress-test}
\end{table}

\begin{table}[!htbp]
  \centering
  \footnotesize
  \setlength{\tabcolsep}{3.5pt}
  \begin{adjustbox}{max width=\linewidth}
  \begin{tabular}{@{}r rrr rrr@{}}
    \toprule
    & \multicolumn{3}{c}{Untrained base} & \multicolumn{3}{c}{\specterthree} \\
    \cmidrule(lr){2-4} \cmidrule(lr){5-7}
    Dims & Float & Binary & Rescore & Float & Binary & Rescore \\
    \midrule
    \rowcolor{ai2beige}\multicolumn{7}{@{}l}{\textit{\specterthree-small (270M) vs harrier-oss-v1-270m}} \\
    640 & .771/.919 & .686/.877 & .736/.903 & .800/.932 & .760/.916 & .786/.926 \\
    512 & .763/.915 & .662/.865 & .719/.896 & .795/.931 & .748/.911 & .778/.924 \\
    256 & .720/.895 & .550/.798 & .640/.855 & .775/.922 & .685/.882 & .740/.909 \\
    \rowcolor{ai2beige}\multicolumn{7}{@{}l}{\textit{\specterthree-base (0.6B) vs harrier-oss-v1-0.6b}} \\
    1024 & .796/.926 & .739/.899 & .771/.916 & .824/.937 & .802/.928 & .816/.933 \\
    512 & .767/.916 & .666/.864 & .723/.896 & .813/.934 & .775/.918 & .798/.928 \\
    256 & .696/.885 & .523/.780 & .615/.842 & .792/.928 & .714/.892 & .763/.917 \\
    \rowcolor{ai2beige}\multicolumn{7}{@{}l}{\textit{\specterthree-large (4B) vs Octen-Embedding-4B}} \\
    2560 & .817/.930 & .806/.925 & .813/.928 & .838/.941 & .830/.938 & .835/.940 \\
    1024 & .811/.928 & .786/.918 & .801/.924 & .833/.940 & .815/.933 & .827/.937 \\
    512 & .796/.924 & .743/.900 & .776/.915 & .825/.937 & .790/.924 & .813/.933 \\
    256 & .771/.914 & .663/.862 & .725/.895 & .813/.933 & .745/.906 & .788/.924 \\
    \rowcolor{ai2beige}\multicolumn{7}{@{}l}{\textit{mxbai-large (S2 production), 1,024 dims}} \\
    1024 & .774/.918 & .735/.904 & .757/.912 & -- & -- & -- \\
    \bottomrule
  \end{tabular}
  \end{adjustbox}
  \caption{Compressed embeddings in corpus-scale retrieval: each test query ranked against its split's whole corpus, Recall@100 / Recall@1000 over the 48 sets of Table~\ref{tab:haystack}, with the same truncation, binarization and rescoring as Table~\ref{tab:compress-test}.}
  \label{tab:compress-hay}
\end{table}

\section[Design choices]{\rev{Design choices}}
\label{app:choices}

\rev{Table~\ref{tab:app-choices} gives the comparisons of \S\ref{sec:choices} with its 95\% interval on the overall, trained and held-out means, and Tables~\ref{tab:app-choices-sets}, \ref{tab:app-choices-eff} and~\ref{tab:app-choices-prompts} the differences per development set. Table~\ref{tab:app-aggregation} compares the set-to-set aggregations; Matryoshka training and the compression options at every size and format are in Table~\ref{tab:compress-dev}.}

\begin{table}[!htbp]
  \centering
  \footnotesize
  \setlength{\tabcolsep}{3pt}
  \begin{adjustbox}{max width=\linewidth}
  \begin{tabular}{@{}l l l l l@{}}
    \toprule
    Option & Against & $\Delta$ All (28) & $\Delta$ Trained (17) & $\Delta$ Held-out (11) \\
    \midrule
    \rowcolor{ai2beige}\multicolumn{5}{@{}l}{\textit{Guide masking and filtering}} \\
    Guide masking, unfiltered rows & L2 & $-$.001 {\scriptsize[$-$.001, $+$.000]} & $+$.001 {\scriptsize[$-$.000, $+$.002]} & $-$.003$^{*}$ {\scriptsize[$-$.004, $-$.001]} \\
    Guide masking, filtered rows & L3 & $+$.000 {\scriptsize[$-$.001, $+$.001]} & $+$.000 {\scriptsize[$-$.001, $+$.001]} & $+$.000 {\scriptsize[$-$.001, $+$.001]} \\
    \rowcolor{ai2beige}\multicolumn{5}{@{}l}{\textit{Teacher}} \\
    Teacher chosen per task & L6 & $+$.002$^{*}$ {\scriptsize[$+$.001, $+$.003]} & $+$.003$^{*}$ {\scriptsize[$+$.002, $+$.004]} & $-$.000 {\scriptsize[$-$.002, $+$.001]} \\
    \rowcolor{ai2beige}\multicolumn{5}{@{}l}{\textit{Prompts}} \\
    No task prompts & L6 & $-$.006$^{*}$ {\scriptsize[$-$.007, $-$.004]} & $-$.007$^{*}$ {\scriptsize[$-$.009, $-$.006]} & $-$.003$^{*}$ {\scriptsize[$-$.005, $-$.001]} \\
    One prompt for every asymmetric task & L6 & $-$.003$^{*}$ {\scriptsize[$-$.004, $-$.002]} & $-$.004$^{*}$ {\scriptsize[$-$.006, $-$.003]} & $-$.001 {\scriptsize[$-$.002, $+$.001]} \\
    Three group prompts & L6 & $-$.002$^{*}$ {\scriptsize[$-$.003, $-$.001]} & $-$.002$^{*}$ {\scriptsize[$-$.003, $-$.001]} & $-$.002$^{*}$ {\scriptsize[$-$.004, $-$.000]} \\
    Intent tokens instead of prompts & L6 & $-$.003$^{*}$ {\scriptsize[$-$.004, $-$.002]} & $-$.005$^{*}$ {\scriptsize[$-$.006, $-$.004]} & $+$.000 {\scriptsize[$-$.001, $+$.002]} \\
    Symmetric prompts, two vectors per paper & L6 & $+$.003$^{*}$ {\scriptsize[$+$.002, $+$.004]} & $+$.005$^{*}$ {\scriptsize[$+$.004, $+$.006]} & $+$.001 {\scriptsize[$-$.001, $+$.003]} \\
    Symmetric prompts, one vector per paper & L6 & $-$.001$^{*}$ {\scriptsize[$-$.002, $-$.000]} & $-$.000 {\scriptsize[$-$.002, $+$.001]} & $-$.002$^{*}$ {\scriptsize[$-$.004, $-$.000]} \\
    Document prompt on every input & L6 & $-$.001 {\scriptsize[$-$.001, $+$.000]} & $-$.001$^{*}$ {\scriptsize[$-$.002, $-$.000]} & $-$.000 {\scriptsize[$-$.002, $+$.002]} \\
    Symmetric prompts $+$ self-alignment (cosine) & L6 & $-$.000 {\scriptsize[$-$.001, $+$.001]} & $-$.000 {\scriptsize[$-$.001, $+$.001]} & $-$.000 {\scriptsize[$-$.002, $+$.001]} \\
    Symmetric prompts $+$ self-alignment (InfoNCE) & L6 & $-$.002$^{*}$ {\scriptsize[$-$.003, $-$.001]} & $-$.001$^{*}$ {\scriptsize[$-$.003, $-$.000]} & $-$.002 {\scriptsize[$-$.004, $+$.000]} \\
    Document prompt $+$ self-alignment (cosine) & L6 & $-$.001 {\scriptsize[$-$.002, $+$.000]} & $-$.000 {\scriptsize[$-$.001, $+$.001]} & $-$.001 {\scriptsize[$-$.003, $+$.001]} \\
    Half of the symmetric inputs prompted & L6 & $+$.001$^{*}$ {\scriptsize[$+$.000, $+$.002]} & $+$.001$^{*}$ {\scriptsize[$+$.000, $+$.002]} & $+$.001 {\scriptsize[$-$.001, $+$.003]} \\
    \rowcolor{ai2beige}\multicolumn{5}{@{}l}{\textit{Training efficiency}} \\
    LoRA (rank 16) instead of full fine-tuning & L6 & $-$.002$^{*}$ {\scriptsize[$-$.003, $-$.001]} & $-$.001$^{*}$ {\scriptsize[$-$.002, $-$.000]} & $-$.003$^{*}$ {\scriptsize[$-$.005, $-$.001]} \\
    Distillation from 4B: embedding MSE only & L6 & $-$.066$^{*}$ {\scriptsize[$-$.069, $-$.062]} & $-$.059$^{*}$ {\scriptsize[$-$.063, $-$.056]} & $-$.076$^{*}$ {\scriptsize[$-$.082, $-$.069]} \\
    Distillation from 4B: added term, with projection & L6 & $-$.001$^{*}$ {\scriptsize[$-$.002, $-$.001]} & $-$.001$^{*}$ {\scriptsize[$-$.002, $-$.000]} & $-$.002$^{*}$ {\scriptsize[$-$.003, $-$.000]} \\
    Trained to be compatible with 4B & L6 & $-$.005$^{*}$ {\scriptsize[$-$.007, $-$.004]} & $-$.006$^{*}$ {\scriptsize[$-$.008, $-$.005]} & $-$.004$^{*}$ {\scriptsize[$-$.007, $-$.002]} \\
    \rowcolor{ai2beige}\multicolumn{5}{@{}l}{\textit{Compression}} \\
    GOR spread-out regularizer & L7 & $-$.000 {\scriptsize[$-$.001, $+$.001]} & $-$.000 {\scriptsize[$-$.001, $+$.000]} & $+$.000 {\scriptsize[$-$.001, $+$.002]} \\
    QUARTO & L7 & $-$.001 {\scriptsize[$-$.001, $+$.000]} & $-$.001 {\scriptsize[$-$.002, $+$.000]} & $-$.000 {\scriptsize[$-$.002, $+$.001]} \\
    Binary quantization-aware training & L7 & $-$.001$^{*}$ {\scriptsize[$-$.001, $-$.000]} & $-$.001$^{*}$ {\scriptsize[$-$.002, $-$.000]} & $+$.000 {\scriptsize[$-$.001, $+$.001]} \\
    \rowcolor{ai2beige}\multicolumn{5}{@{}l}{\textit{List-wise training and evaluation}} \\
    Whole profile as the S2AND anchor & one paper & \multicolumn{3}{l}{S2AND $+$.001 {\scriptsize[$-$.000, $+$.002]}; GSRM $+$.011 {\scriptsize[$-$.000, $+$.021]} (single-task runs)} \\
    \rowcolor{ai2beige}\multicolumn{5}{@{}l}{\textit{Long-context training}} \\
    Long-form training rows & L6 & $-$.001$^{*}$ {\scriptsize[$-$.002, $-$.000]} & $-$.001 {\scriptsize[$-$.002, $+$.001]} & $-$.002$^{*}$ {\scriptsize[$-$.004, $-$.000]} \\
    \rowcolor{ai2beige}\multicolumn{5}{@{}l}{\textit{Staged finish}} \\
    Development rows, no teacher & L6 & -- & -- & $-$.001 {\scriptsize[$-$.002, $+$.000]} \\
    Development rows, \zerank distillation & L6 & -- & -- & $+$.000 {\scriptsize[$-$.001, $+$.001]} \\
    Development rows, distillation, at most five per query & L6 & -- & -- & $+$.000 {\scriptsize[$-$.000, $+$.001]} \\
    \bottomrule
  \end{tabular}
  \end{adjustbox}
  \caption{\rev{The design choices of \S\ref{sec:choices} on the development sets. $\Delta$: the option minus the run it modifies (\emph{Against}) in mean nDCG@10 at each run's best checkpoint, with a 95\% interval from a paired bootstrap over queries (1,000 draws); $^{*}$: the interval excludes 0. The staged-finish variants train on the trained tasks' development rows and are scored on the held-out sets only; the training format is a single-task comparison on S2AND and GSRM. Per-set differences are in Tables~\ref{tab:app-choices-sets}--\ref{tab:app-choices-prompts}, the compression options at every size and format in Table~\ref{tab:compress-dev}, and the set-to-set aggregations in Table~\ref{tab:app-aggregation}.}}
  \label{tab:app-choices}
\end{table}

\begin{table}[!htbp]
  \centering
  \scriptsize
  \setlength{\tabcolsep}{4.5pt}
  \renewcommand{\arraystretch}{0.95}
  \begin{adjustbox}{max width=\linewidth}
  \begin{tabular}{@{}l rrrrrrr@{}}
    \toprule
    Set & \rotatebox{90}{Guide, unfiltered} & \rotatebox{90}{Guide, filtered} & \rotatebox{90}{Per-task teacher} & \rotatebox{90}{Long-form rows} & \rotatebox{90}{Staged, no teacher} & \rotatebox{90}{Staged, \zerank} & \rotatebox{90}{Staged, \zerank, cap 5} \\
    \midrule
    \rowcolor{ai2beige}\multicolumn{8}{@{}l}{\textit{Trained tasks}} \\
    Abstractive descriptions & $+$.001 & $-$.001 & $+$.000 & $+$.001 & -- & -- & -- \\
    BELB & $+$.002 & $+$.001 & $-$.001 & $-$.003 & -- & -- & -- \\
    Citations & $-$.001 & $+$.000 & $-$.000 & $-$.002 & -- & -- & -- \\
    Citations (\texttt{\_out}) & $-$.002 & $-$.001 & $-$.000 & $-$.002 & -- & -- & -- \\
    Paper & $+$.002 & $+$.001 & $+$.006\rlap{$^{*}$} & $+$.003 & -- & -- & -- \\
    Patent citations & $+$.002 & $-$.002 & $+$.004\rlap{$^{*}$} & $+$.001 & -- & -- & -- \\
    Patent citations (\texttt{\_out}) & $-$.002 & $-$.003 & $-$.007\rlap{$^{*}$} & $-$.002 & -- & -- & -- \\
    PatentMatch & $+$.004 & $+$.008\rlap{$^{*}$} & $+$.005\rlap{$^{*}$} & $-$.004 & -- & -- & -- \\
    QASPER & $-$.000 & $-$.001 & $+$.005\rlap{$^{*}$} & $+$.002 & -- & -- & -- \\
    Quote & $+$.002 & $+$.002\rlap{$^{*}$} & $+$.008\rlap{$^{*}$} & $+$.001 & -- & -- & -- \\
    Search & $-$.003\rlap{$^{*}$} & $-$.001 & $+$.004\rlap{$^{*}$} & $+$.001 & -- & -- & -- \\
    Search (\texttt{\_out}) & $-$.000 & $+$.002 & $+$.004\rlap{$^{*}$} & $+$.003 & -- & -- & -- \\
    Statement & $-$.001 & $+$.001 & $-$.000 & $-$.001 & -- & -- & -- \\
    Long-query quote & $+$.010\rlap{$^{*}$} & $-$.004 & $+$.011\rlap{$^{*}$} & $-$.018\rlap{$^{*}$} & -- & -- & -- \\
    Long-query paper & $+$.000 & $-$.000 & $+$.009\rlap{$^{*}$} & $+$.002 & -- & -- & -- \\
    S2AND & $+$.000 & $+$.000 & $+$.000 & $-$.000 & -- & -- & -- \\
    Quote, long context & $+$.002 & $+$.001 & $+$.002 & $+$.007\rlap{$^{*}$} & -- & -- & -- \\
    \rowcolor{ai2beige}\multicolumn{8}{@{}l}{\textit{Held-out tasks}} \\
    BioASQ Synergy papers & $-$.007\rlap{$^{*}$} & $+$.001 & $-$.000 & $+$.001 & $+$.000 & $+$.002\rlap{$^{*}$} & $+$.001\rlap{$^{*}$} \\
    BioASQ Synergy snippets & $-$.004\rlap{$^{*}$} & $+$.002\rlap{$^{*}$} & $+$.001 & $+$.001 & $+$.001 & $+$.002\rlap{$^{*}$} & $+$.000 \\
    BioASQ answers & $-$.001 & $-$.000 & $+$.000 & $-$.000 & $+$.000 & $+$.000 & $-$.000 \\
    CURE & $+$.001 & $+$.004 & $-$.000 & $-$.011\rlap{$^{*}$} & $-$.005\rlap{$^{*}$} & $-$.004\rlap{$^{*}$} & $-$.002\rlap{$^{*}$} \\
    GSRM & $+$.001 & $-$.005\rlap{$^{*}$} & $-$.003 & $-$.007\rlap{$^{*}$} & $-$.000 & $-$.002 & $-$.000 \\
    HealthVer & $-$.010\rlap{$^{*}$} & $+$.000 & $-$.001 & $-$.000 & $+$.000 & $-$.002 & $-$.000 \\
    MDCR & $-$.002 & $+$.001 & $+$.005\rlap{$^{*}$} & $+$.000 & $+$.003\rlap{$^{*}$} & $+$.003 & $+$.001 \\
    MeSH & $-$.005\rlap{$^{*}$} & $+$.002 & $-$.004\rlap{$^{*}$} & $-$.001 & $-$.004\rlap{$^{*}$} & $-$.004\rlap{$^{*}$} & $-$.001 \\
    MeSH (\texttt{\_out}) & $+$.002 & $-$.001 & $-$.003 & $+$.000 & $-$.003\rlap{$^{*}$} & $-$.002\rlap{$^{*}$} & $-$.000 \\
    MIR & $-$.005 & $-$.001 & $-$.002 & $-$.007 & $-$.004 & $+$.006 & $+$.004 \\
    SciFact & $-$.000 & $-$.000 & $+$.004 & $+$.000 & $+$.000 & $+$.000 & $+$.000 \\
    \midrule
    Mean, all (28) & $-$.001 & $+$.000 & $+$.002\rlap{$^{*}$} & $-$.001\rlap{$^{*}$} & -- & -- & -- \\
    Mean, trained (17) & $+$.001 & $+$.000 & $+$.003\rlap{$^{*}$} & $-$.001 & -- & -- & -- \\
    Mean, held-out (11) & $-$.003\rlap{$^{*}$} & $+$.000 & $-$.000 & $-$.002\rlap{$^{*}$} & $-$.001 & $+$.000 & $+$.000 \\
    \bottomrule
  \end{tabular}
  \end{adjustbox}
  \caption{\rev{Guide masking, the teacher, long-context training and the staged finish per development set ($\Delta$ nDCG@10 against the run each option modifies, as in Table~\ref{tab:app-choices}; $^{*}$: the 95\% paired-bootstrap interval excludes 0). The last rows repeat the means of Table~\ref{tab:app-choices}. The staged-finish variants are scored on the held-out sets only.}}
  \label{tab:app-choices-sets}
\end{table}

\begin{table}[!htbp]
  \centering
  \scriptsize
  \setlength{\tabcolsep}{4.5pt}
  \renewcommand{\arraystretch}{0.95}
  \begin{adjustbox}{max width=\linewidth}
  \begin{tabular}{@{}l rrrrrrr@{}}
    \toprule
    Set & \rotatebox{90}{LoRA} & \rotatebox{90}{Distillation: MSE} & \rotatebox{90}{Distillation: projection} & \rotatebox{90}{Compatible with 4B} & \rotatebox{90}{GOR} & \rotatebox{90}{QUARTO} & \rotatebox{90}{Binary QAT} \\
    \midrule
    \rowcolor{ai2beige}\multicolumn{8}{@{}l}{\textit{Trained tasks}} \\
    Abstractive descriptions & $+$.000 & $-$.002 & $-$.000 & $-$.003\rlap{$^{*}$} & $-$.002\rlap{$^{*}$} & $-$.002\rlap{$^{*}$} & $-$.003\rlap{$^{*}$} \\
    BELB & $+$.000 & $-$.030\rlap{$^{*}$} & $-$.001 & $-$.006\rlap{$^{*}$} & $-$.004 & $-$.003 & $-$.004\rlap{$^{*}$} \\
    Citations & $+$.000 & $-$.085\rlap{$^{*}$} & $-$.001 & $-$.012\rlap{$^{*}$} & $-$.001 & $-$.000 & $-$.002 \\
    Citations (\texttt{\_out}) & $-$.002 & $-$.056\rlap{$^{*}$} & $-$.003\rlap{$^{*}$} & $-$.010\rlap{$^{*}$} & $+$.000 & $-$.000 & $+$.000 \\
    Paper & $+$.001 & $-$.049\rlap{$^{*}$} & $-$.000 & $-$.001 & $-$.001 & $-$.001 & $-$.001 \\
    Patent citations & $+$.001 & $-$.050\rlap{$^{*}$} & $-$.005\rlap{$^{*}$} & $-$.009\rlap{$^{*}$} & $+$.001 & $+$.001 & $-$.001 \\
    Patent citations (\texttt{\_out}) & $-$.000 & $-$.068\rlap{$^{*}$} & $-$.006\rlap{$^{*}$} & $-$.009\rlap{$^{*}$} & $-$.002 & $-$.002 & $-$.002 \\
    PatentMatch & $-$.005 & $-$.054\rlap{$^{*}$} & $-$.010\rlap{$^{*}$} & $-$.007 & $+$.008\rlap{$^{*}$} & $+$.007\rlap{$^{*}$} & $+$.006\rlap{$^{*}$} \\
    QASPER & $-$.001 & $-$.116\rlap{$^{*}$} & $+$.005\rlap{$^{*}$} & $-$.013\rlap{$^{*}$} & $-$.000 & $-$.002 & $-$.001 \\
    Quote & $-$.005\rlap{$^{*}$} & $-$.058\rlap{$^{*}$} & $-$.002 & $-$.010\rlap{$^{*}$} & $-$.004\rlap{$^{*}$} & $-$.005\rlap{$^{*}$} & $-$.004\rlap{$^{*}$} \\
    Search & $-$.002 & $-$.072\rlap{$^{*}$} & $+$.001 & $-$.006\rlap{$^{*}$} & $-$.000 & $-$.001 & $+$.001 \\
    Search (\texttt{\_out}) & $+$.003 & $-$.075\rlap{$^{*}$} & $+$.000 & $-$.006\rlap{$^{*}$} & $-$.001 & $-$.000 & $-$.002 \\
    Statement & $-$.000 & $-$.059\rlap{$^{*}$} & $-$.000 & $-$.008\rlap{$^{*}$} & $-$.000 & $+$.000 & $-$.001 \\
    Long-query quote & $-$.012\rlap{$^{*}$} & $-$.122\rlap{$^{*}$} & $+$.003 & $-$.001 & $+$.004\rlap{$^{*}$} & $+$.002 & $+$.000 \\
    Long-query paper & $+$.002 & $-$.040\rlap{$^{*}$} & $-$.002 & $+$.003 & $-$.004 & $-$.004 & $-$.005 \\
    S2AND & $-$.000 & $-$.026\rlap{$^{*}$} & $-$.002\rlap{$^{*}$} & $-$.004\rlap{$^{*}$} & $-$.000 & $+$.000 & $-$.000 \\
    Quote, long context & $-$.000 & $-$.048\rlap{$^{*}$} & $+$.000 & $-$.001 & $-$.001 & $+$.000 & $-$.002 \\
    \rowcolor{ai2beige}\multicolumn{8}{@{}l}{\textit{Held-out tasks}} \\
    BioASQ Synergy papers & $+$.000 & $-$.126\rlap{$^{*}$} & $-$.001\rlap{$^{*}$} & $-$.007\rlap{$^{*}$} & $+$.001 & $+$.001 & $+$.001 \\
    BioASQ Synergy snippets & $-$.002 & $-$.109\rlap{$^{*}$} & $-$.001 & $-$.000 & $-$.000 & $-$.001 & $+$.001 \\
    BioASQ answers & $-$.001 & $-$.036\rlap{$^{*}$} & $-$.000 & $+$.002\rlap{$^{*}$} & $-$.000 & $+$.000 & $+$.000 \\
    CURE & $-$.011\rlap{$^{*}$} & $-$.155\rlap{$^{*}$} & $-$.006\rlap{$^{*}$} & $-$.009\rlap{$^{*}$} & $+$.005\rlap{$^{*}$} & $+$.004\rlap{$^{*}$} & $+$.004\rlap{$^{*}$} \\
    GSRM & $-$.003 & $-$.042\rlap{$^{*}$} & $-$.006 & $-$.011\rlap{$^{*}$} & $-$.004 & $-$.002 & $-$.002 \\
    HealthVer & $-$.011\rlap{$^{*}$} & $-$.069\rlap{$^{*}$} & $+$.002 & $+$.011\rlap{$^{*}$} & $-$.002 & $-$.003 & $-$.000 \\
    MDCR & $+$.004 & $-$.067\rlap{$^{*}$} & $-$.003 & $-$.009\rlap{$^{*}$} & $-$.003 & $-$.003 & $-$.003\rlap{$^{*}$} \\
    MeSH & $+$.004\rlap{$^{*}$} & $-$.042\rlap{$^{*}$} & $+$.000 & $-$.009\rlap{$^{*}$} & $-$.004\rlap{$^{*}$} & $-$.003 & $-$.001 \\
    MeSH (\texttt{\_out}) & $+$.000 & $-$.038\rlap{$^{*}$} & $-$.002 & $-$.008\rlap{$^{*}$} & $+$.002 & $+$.002 & $+$.001 \\
    MIR & $-$.014 & $-$.049\rlap{$^{*}$} & $-$.001 & $-$.008 & $+$.008 & $-$.002 & $+$.000 \\
    SciFact & $-$.001 & $-$.099\rlap{$^{*}$} & $-$.000 & $-$.000 & $+$.002 & $+$.000 & $+$.002 \\
    \midrule
    Mean, all (28) & $-$.002\rlap{$^{*}$} & $-$.066\rlap{$^{*}$} & $-$.001\rlap{$^{*}$} & $-$.005\rlap{$^{*}$} & $-$.000 & $-$.001 & $-$.001\rlap{$^{*}$} \\
    Mean, trained (17) & $-$.001\rlap{$^{*}$} & $-$.059\rlap{$^{*}$} & $-$.001\rlap{$^{*}$} & $-$.006\rlap{$^{*}$} & $-$.000 & $-$.001 & $-$.001\rlap{$^{*}$} \\
    Mean, held-out (11) & $-$.003\rlap{$^{*}$} & $-$.076\rlap{$^{*}$} & $-$.002\rlap{$^{*}$} & $-$.004\rlap{$^{*}$} & $+$.000 & $-$.000 & $+$.000 \\
    \bottomrule
  \end{tabular}
  \end{adjustbox}
  \caption{\rev{Training efficiency (against L6) and the compression options (against L7, at full dimension) per development set ($\Delta$ nDCG@10 against the run each option modifies, as in Table~\ref{tab:app-choices}; $^{*}$: the 95\% paired-bootstrap interval excludes 0). The last rows repeat the means of Table~\ref{tab:app-choices}.}}
  \label{tab:app-choices-eff}
\end{table}

\begin{table}[!htbp]
  \centering
  \scriptsize
  \setlength{\tabcolsep}{4.5pt}
  \renewcommand{\arraystretch}{0.95}
  \begin{adjustbox}{max width=\linewidth}
  \begin{tabular}{@{}l rrrrrrrrrrr@{}}
    \toprule
    Set & \rotatebox{90}{No prompts} & \rotatebox{90}{One prompt} & \rotatebox{90}{Group prompts} & \rotatebox{90}{Intent tokens} & \rotatebox{90}{Symmetric, two vectors} & \rotatebox{90}{Symmetric, one vector} & \rotatebox{90}{Document prompt} & \rotatebox{90}{Self-alignment (cosine)} & \rotatebox{90}{Self-alignment (InfoNCE)} & \rotatebox{90}{Doc.\ prompt $+$ self-align.} & \rotatebox{90}{Half prompted} \\
    \midrule
    \rowcolor{ai2beige}\multicolumn{12}{@{}l}{\textit{Trained tasks}} \\
    Abstractive descriptions & $+$.000 & $-$.001 & $-$.000 & $-$.000 & $+$.001 & $+$.001 & $+$.000 & $+$.001 & $+$.001 & $-$.000 & $+$.000 \\
    BELB & $-$.002\rlap{$^{*}$} & $-$.003 & $-$.001 & $-$.003\rlap{$^{*}$} & $-$.002\rlap{$^{*}$} & $-$.002\rlap{$^{*}$} & $-$.002 & $-$.003 & $-$.003 & $-$.003 & $-$.003 \\
    Citations & $-$.002 & $+$.000 & $-$.001 & $-$.001 & $+$.006\rlap{$^{*}$} & $-$.011\rlap{$^{*}$} & $+$.001 & $-$.006\rlap{$^{*}$} & $-$.010\rlap{$^{*}$} & $-$.007\rlap{$^{*}$} & $-$.003 \\
    Citations (\texttt{\_out}) & $-$.001 & $-$.000 & $+$.000 & $-$.000 & $+$.005\rlap{$^{*}$} & $-$.008\rlap{$^{*}$} & $-$.001 & $-$.007\rlap{$^{*}$} & $-$.008\rlap{$^{*}$} & $-$.005\rlap{$^{*}$} & $-$.003\rlap{$^{*}$} \\
    Paper & $+$.001 & $+$.001 & $+$.001 & $+$.002\rlap{$^{*}$} & $-$.001 & $-$.001 & $+$.001 & $-$.001 & $-$.002 & $-$.001 & $+$.001 \\
    Patent citations & $-$.002 & $+$.000 & $-$.001 & $-$.001 & $+$.000 & $-$.010\rlap{$^{*}$} & $-$.001 & $-$.008\rlap{$^{*}$} & $-$.011\rlap{$^{*}$} & $-$.007\rlap{$^{*}$} & $-$.004 \\
    Patent citations (\texttt{\_out}) & $+$.000 & $-$.002 & $-$.002\rlap{$^{*}$} & $-$.003 & $+$.006\rlap{$^{*}$} & $-$.019\rlap{$^{*}$} & $-$.002 & $-$.003 & $-$.014\rlap{$^{*}$} & $-$.004 & $-$.004 \\
    PatentMatch & $-$.001 & $+$.002 & $+$.004 & $-$.001 & $+$.002 & $+$.002 & $-$.004 & $+$.001 & $+$.000 & $+$.001 & $-$.003 \\
    QASPER & $-$.006 & $-$.002 & $+$.001 & $-$.002 & $+$.004 & $+$.004 & $-$.000 & $+$.001 & $+$.003 & $+$.000 & $+$.006\rlap{$^{*}$} \\
    Quote & $-$.023\rlap{$^{*}$} & $-$.018\rlap{$^{*}$} & $-$.007\rlap{$^{*}$} & $-$.017\rlap{$^{*}$} & $+$.013\rlap{$^{*}$} & $+$.013\rlap{$^{*}$} & $-$.002\rlap{$^{*}$} & $+$.005\rlap{$^{*}$} & $+$.008\rlap{$^{*}$} & $+$.008\rlap{$^{*}$} & $+$.001 \\
    Search & $+$.001 & $-$.000 & $+$.001 & $-$.001 & $+$.002 & $+$.002 & $-$.000 & $+$.001 & $+$.002 & $+$.000 & $+$.001 \\
    Search (\texttt{\_out}) & $-$.005 & $+$.001 & $+$.001 & $+$.001 & $-$.000 & $-$.000 & $+$.001 & $+$.001 & $+$.001 & $-$.000 & $+$.004\rlap{$^{*}$} \\
    Statement & $-$.002\rlap{$^{*}$} & $-$.000 & $-$.001 & $-$.000 & $+$.006\rlap{$^{*}$} & $-$.017\rlap{$^{*}$} & $+$.003\rlap{$^{*}$} & $-$.006\rlap{$^{*}$} & $-$.016\rlap{$^{*}$} & $-$.006\rlap{$^{*}$} & $-$.002 \\
    Long-query quote & $-$.080\rlap{$^{*}$} & $-$.051\rlap{$^{*}$} & $-$.027\rlap{$^{*}$} & $-$.053\rlap{$^{*}$} & $+$.039\rlap{$^{*}$} & $+$.039\rlap{$^{*}$} & $-$.007\rlap{$^{*}$} & $+$.018\rlap{$^{*}$} & $+$.029\rlap{$^{*}$} & $+$.021\rlap{$^{*}$} & $+$.024\rlap{$^{*}$} \\
    Long-query paper & $-$.001 & $-$.001 & $+$.000 & $-$.004 & $+$.001 & $+$.001 & $-$.000 & $-$.002 & $-$.003 & $-$.001 & $+$.003 \\
    S2AND & $-$.001 & $-$.000 & $-$.000 & $-$.001\rlap{$^{*}$} & $-$.002\rlap{$^{*}$} & $+$.000 & $-$.001 & $+$.001 & $+$.000 & $+$.000 & $-$.001 \\
    Quote, long context & $-$.002 & $-$.001 & $-$.001 & $-$.001 & $+$.001 & $+$.001 & $+$.001 & $-$.001 & $-$.001 & $-$.002 & $+$.000 \\
    \rowcolor{ai2beige}\multicolumn{12}{@{}l}{\textit{Held-out tasks}} \\
    BioASQ Synergy papers & $-$.004\rlap{$^{*}$} & $-$.001 & $+$.000 & $-$.001 & $+$.000 & $+$.000 & $+$.001 & $+$.002\rlap{$^{*}$} & $+$.002 & $+$.000 & $+$.003\rlap{$^{*}$} \\
    BioASQ Synergy snippets & $-$.005\rlap{$^{*}$} & $+$.000 & $-$.000 & $+$.000 & $+$.002 & $+$.002 & $+$.000 & $+$.003\rlap{$^{*}$} & $+$.003\rlap{$^{*}$} & $+$.005\rlap{$^{*}$} & $+$.005\rlap{$^{*}$} \\
    BioASQ answers & $-$.001\rlap{$^{*}$} & $-$.001 & $-$.002\rlap{$^{*}$} & $-$.002\rlap{$^{*}$} & $+$.002\rlap{$^{*}$} & $+$.002\rlap{$^{*}$} & $+$.000 & $+$.001 & $+$.002\rlap{$^{*}$} & $+$.001 & $+$.001\rlap{$^{*}$} \\
    CURE & $-$.014\rlap{$^{*}$} & $-$.000 & $-$.004 & $-$.000 & $+$.004\rlap{$^{*}$} & $+$.004\rlap{$^{*}$} & $-$.003 & $-$.000 & $+$.002 & $-$.002 & $-$.002 \\
    GSRM & $-$.002 & $-$.004 & $-$.000 & $-$.003 & $-$.011\rlap{$^{*}$} & $-$.005 & $-$.002 & $-$.003 & $-$.003 & $-$.003 & $-$.004 \\
    HealthVer & $-$.020\rlap{$^{*}$} & $-$.003 & $-$.003 & $-$.004 & $+$.004 & $+$.004 & $+$.001 & $+$.005 & $+$.006 & $+$.010\rlap{$^{*}$} & $+$.007\rlap{$^{*}$} \\
    MDCR & $-$.003 & $+$.001 & $-$.001 & $+$.002 & $+$.007\rlap{$^{*}$} & $+$.000 & $+$.002 & $+$.003 & $+$.001 & $+$.002 & $+$.002 \\
    MeSH & $+$.004\rlap{$^{*}$} & $+$.001 & $+$.001 & $+$.002 & $+$.009\rlap{$^{*}$} & $-$.012\rlap{$^{*}$} & $+$.001 & $-$.007\rlap{$^{*}$} & $-$.013\rlap{$^{*}$} & $-$.009\rlap{$^{*}$} & $-$.001 \\
    MeSH (\texttt{\_out}) & $-$.000 & $-$.000 & $+$.001 & $+$.001 & $-$.002 & $-$.014\rlap{$^{*}$} & $-$.001 & $-$.008\rlap{$^{*}$} & $-$.015\rlap{$^{*}$} & $-$.009\rlap{$^{*}$} & $-$.001 \\
    MIR & $+$.011 & $-$.002 & $-$.011 & $+$.008 & $-$.007 & $-$.007 & $-$.003 & $-$.001 & $-$.007 & $-$.006 & $-$.002 \\
    SciFact & $-$.002 & $+$.002 & $-$.003 & $-$.001 & $-$.001 & $-$.001 & $+$.000 & $+$.000 & $+$.000 & $+$.002 & $+$.002 \\
    \midrule
    Mean, all (28) & $-$.006\rlap{$^{*}$} & $-$.003\rlap{$^{*}$} & $-$.002\rlap{$^{*}$} & $-$.003\rlap{$^{*}$} & $+$.003\rlap{$^{*}$} & $-$.001\rlap{$^{*}$} & $-$.001 & $-$.000 & $-$.002\rlap{$^{*}$} & $-$.001 & $+$.001\rlap{$^{*}$} \\
    Mean, trained (17) & $-$.007\rlap{$^{*}$} & $-$.004\rlap{$^{*}$} & $-$.002\rlap{$^{*}$} & $-$.005\rlap{$^{*}$} & $+$.005\rlap{$^{*}$} & $-$.000 & $-$.001\rlap{$^{*}$} & $-$.000 & $-$.001\rlap{$^{*}$} & $-$.000 & $+$.001\rlap{$^{*}$} \\
    Mean, held-out (11) & $-$.003\rlap{$^{*}$} & $-$.001 & $-$.002\rlap{$^{*}$} & $+$.000 & $+$.001 & $-$.002\rlap{$^{*}$} & $-$.000 & $-$.000 & $-$.002 & $-$.001 & $+$.001 \\
    \bottomrule
  \end{tabular}
  \end{adjustbox}
  \caption{\rev{The prompt variants per development set, each against L6 ($\Delta$ nDCG@10 against the run each option modifies, as in Table~\ref{tab:app-choices}; $^{*}$: the 95\% paired-bootstrap interval excludes 0). The last rows repeat the means of Table~\ref{tab:app-choices}.}}
  \label{tab:app-choices-prompts}
\end{table}

\begin{table}[!htbp]
  \centering
  \footnotesize
  \setlength{\tabcolsep}{4pt}
  \begin{tabular}{@{}l rrr@{}}
    \toprule
    Aggregation & GSRM & S2AND & Mean \\
    \midrule
    Top-3 weighted sum ($s_1 + s_2/2 + s_3/3$) & \textbf{.825} & \textbf{.946} & \textbf{.886} \\
    Mean above the 75th percentile & .814 & .945 & .879 \\
    Maximum & .810 & .944 & .877 \\
    Whole set as one text & .795 & .945 & .870 \\
    Mean & .782 & .943 & .863 \\
    \bottomrule
  \end{tabular}
  \caption{\rev{Set-to-set aggregations on the development sets of reviewer matching (GSRM) and author disambiguation (S2AND), with L7 (0.6B; nDCG@10). Each paper is embedded once and the paper-pair similarities are aggregated; \emph{whole set as one text} embeds the set instead. Bold: best in the column. Every set-to-set result on test uses the top-3 weighted sum (\S\ref{sec:choices}).}}
  \label{tab:app-aggregation}
\end{table}

\section{Task instructions}
\label{app:prompts}

\begin{table}[!htbp]
  \centering
  \small
  \begin{tabular}{@{}p{0.27\linewidth} p{0.69\linewidth}@{}}
    \toprule
    Task & Instruction \\
    \midrule
    Quote & Given a query, find relevant passages from scientific papers. \\
    Paper, search & Given a query, find relevant scientific papers using their title and abstract. \\
    Abstractive descriptions & Given a query that uses an abstractive description or high level group term, find passages from scientific papers that answer the query and match any concrete entity of the group. \\
    QASPER & Given a question about a scientific paper, find passages from the paper that provide evidence for its answer. \\
    PatentMatch & Given a claim from a patent application, find passages from other patents that support or refute it. \\
    BELB & Given a biomedical text passage with a marked entity mention, find the corresponding knowledge base (KB) entity. \\
    \midrule
    Citations, patent citations, statement, S2AND & none (symmetric) \\
    \bottomrule
  \end{tabular}
  \caption{Task instructions of the training tasks, verbatim from the final training configuration. An instruction is prepended to the query as \texttt{Instruct: <instruction>} on its own line; documents and the symmetric tasks carry none, so each paper is embedded once. Held-out and test-only sets use an instruction of the same form describing their task.}
  \label{tab:app-prompts}
\end{table}

\begin{table}[!htbp]\color{revcolor}
  \centering
  \footnotesize
  \begin{tabular}{@{}p{0.30\linewidth} p{0.66\linewidth}@{}}
    \toprule
    Set & Instruction \\
    \midrule
    \rowcolor{ai2beige}\multicolumn{2}{@{}l}{\textit{Held-out}} \\
    \leavevmode\color{revcolor}MIR & \leavevmode\color{revcolor}Given a research proposal, find abstracts of scientific papers with a methodological citation relationship to it. \\
    \leavevmode\color{revcolor}SciFact (dev.\ only) & \leavevmode\color{revcolor}Given a scientific claim, find scientific papers using their title and abstract that support or refute it. \\
    \leavevmode\color{revcolor}HealthVer & \leavevmode\color{revcolor}Given a health-related claim, find passages from scientific papers that support or refute it. \\
    \leavevmode\color{revcolor}CURE & \leavevmode\color{revcolor}Given a clinical question, find relevant passages from scientific papers. \\
    \leavevmode\color{revcolor}BioASQ papers & \leavevmode\color{revcolor}Given a biomedical question, find relevant scientific papers using their title and abstract. \\
    \leavevmode\color{revcolor}BioASQ snippets & \leavevmode\color{revcolor}Given a biomedical question, find relevant passages from scientific papers. \\
    \leavevmode\color{revcolor}BioASQ answers & \leavevmode\color{revcolor}Given a biomedical question, find relevant answer texts. \\
    \midrule
    \rowcolor{ai2beige}\multicolumn{2}{@{}l}{\textit{Test-only, science}} \\
    \leavevmode\color{revcolor}LitSearch, NFCorpus & \leavevmode\color{revcolor}Given a query, find relevant scientific papers using their title and abstract. \\
    \leavevmode\color{revcolor}TREC-COVID & \leavevmode\color{revcolor}Given a query on COVID-19, find relevant scientific papers using their title and abstract. \\
    \leavevmode\color{revcolor}TREC BioGen & \leavevmode\color{revcolor}Given a biomedical statement, find scientific papers using their title and abstract that support or refute it. \\
    \leavevmode\color{revcolor}ADHTEB & \leavevmode\color{revcolor}Given a variable name or description from an Alzheimer's disease cohort study, find the definition of the standardized concept it maps to. \\
    \midrule
    \rowcolor{ai2beige}\multicolumn{2}{@{}l}{\textit{Test-only, patents}} \\
    \leavevmode\color{revcolor}PatenTEB effect $\rightarrow$ full & \leavevmode\color{revcolor}Given a description of an effect achieved by an invention, find patents using their title and abstract that achieve it. \\
    \leavevmode\color{revcolor}PatenTEB effect $\rightarrow$ substance & \leavevmode\color{revcolor}Given a description of an effect achieved by an invention, find patent abstracts describing the substance that achieves it. \\
    \leavevmode\color{revcolor}PatenTEB problem $\rightarrow$ full & \leavevmode\color{revcolor}Given a description of a technical problem, find patents using their title and abstract that solve it. \\
    \leavevmode\color{revcolor}PatenTEB problem $\rightarrow$ solution & \leavevmode\color{revcolor}Given a description of a technical problem, find patent abstracts describing the solution to it. \\
    \leavevmode\color{revcolor}PatenTEB title $\rightarrow$ full & \leavevmode\color{revcolor}Given a patent title, find the full patent text it belongs to. \\
    \midrule
    \leavevmode\color{revcolor}MDCR, MeSH, GSRM, SciDocs, RELISH, LR-Bench, PatenTEB retrieval, PatRepEval & \leavevmode\color{revcolor}none (symmetric) \\
    \bottomrule
  \end{tabular}
  \caption{\rev{Task instructions \specterthree reads on the held-out and test-only sets, as in Table~\ref{tab:app-prompts} for the training tasks (whose test splits use the same instructions); the symmetric sets carry none.}}
  \label{tab:app-prompts-eval}
\end{table}

Table~\ref{tab:app-prompts} lists the instructions used in training (\S\ref{sec:models}). \rev{Table~\ref{tab:app-prompts-eval} lists those of the held-out and test-only sets.} Replacing them with one instruction for all asymmetric tasks, three group instructions or short intent tokens costs .002--.003 on the development sets (\S\ref{sec:choices}).

\section[Labeling and decider prompts]{\rev{Labeling and decider prompts}}
\label{app:label-prompts}

\tcbset{promptbox/.style={colback=black!3, colframe=black!35, boxrule=0.4pt, arc=1pt, left=4pt, right=4pt, top=3pt, bottom=3pt, fonttitle=\sffamily\footnotesize\bfseries, coltitle=black, colbacktitle=black!10, fontupper=\footnotesize\ttfamily, colupper=revcolor, coltitle=revcolor}}

\rev{GPT-6.1 labels the negatives of each query--positive pair in one request (\S\ref{sec:data-labels}). The system message holds the rubric, the output rule, the query and up to 50 candidate negatives; the user message holds the reference positive. Figure~\ref{fig:gpt-prompt} shows the request for one HealthVer test claim with two of its 25 negatives: GPT-6.1 labeled N1 \emph{retain} and N2 \emph{remove}, so the row keeps N1. The rubric shown is the one for a free-text query and passage candidates. For paper candidates it says paper instead of text and adds that the texts are title-and-abstract summaries, to be judged by the papers' likely full contents. When the query is itself a document (citations, statement, MDCR, RELISH, PatentMatch and similar sets), the rubric asks instead whether a candidate is as good a match as the positive to the anchor's specific scientific point (for passages) or main scientific contribution (for papers), and not to decide on broad topic overlap alone. Reviewer matching, MeSH and Assignee Patent Match have rubrics of their own. The retrieval pools are labeled with the same prompt.}

\begin{figure}[!htbp]\color{revcolor}
\begin{tcolorbox}[promptbox, title={GPT-6.1 labeling request (system message)}]
You are a careful scientific relevance assessor. Follow the user instructions exactly and answer only with the requested JSON.\par\medskip
You are deciding, for each candidate negative text, whether it should be removed from a training or evaluation negative pool for a scientific search query.\par\medskip
The candidate negatives are listed first; the single reference positive, which shows what a correct result for this query looks like, comes last.\\
Judge every candidate on its own against the query, using the reference positive text as the standard for what counts as relevant.\\
Give each candidate exactly one label: remove, retain, or borderline.\\
Choose remove only if the candidate is clearly too relevant to the query to remain a valid negative compared with the reference positive text.\\
Choose retain if the candidate still looks like an acceptable negative.\\
Choose borderline if the candidate is only somewhat related, ambiguous, uncertain, or near the removal boundary.\par\medskip
Return a JSON object with a "labels" list holding exactly one entry \{"candidate\_id", "label"\} for every candidate ID below, in the order given, and nothing else.\par\medskip
Query:\\
Most children with COVID-19 have mild symptoms or have no symptoms at all.\par\medskip
Candidate negative text [N1]:\\
The Risk of Children Hospitalized With Severe COVID-19 in Wuhan.\par\smallskip
In laboratory, white blood cells count was significantly higher in severe children than non-severe children.\par\medskip
Candidate negative text [N2]:\\
Screening of COVID-19 in children admitted to the hospital for acute problems: preliminary data.\par\smallskip
Infected children may be asymptomatic or present fever, dry cough, fatigue or gastrointestinal symptoms.
\end{tcolorbox}
\begin{tcolorbox}[promptbox, title={GPT-6.1 labeling request (user message) and answer}]
Reference positive text [P1]:\\
A Mini Review on Current Clinical and Research Findings for Children Suffering from COVID-19\par\smallskip
Symptoms are mainly mild or even asymptomatic, which allow children to be a risk factor for transmission.\par\medskip
Label every candidate above against this reference positive.\par\medskip
\textrm{\textit{Answer:}} \{"labels":[\{"candidate\_id":"N1",\allowbreak "label":"retain"\},\allowbreak \{"candidate\_id":"N2",\allowbreak "label":"remove"\}]\}
\end{tcolorbox}
\caption{\rev{The GPT-6.1 labeling prompt, shown for a HealthVer test claim with two of its 25 negatives (the actual request lists all of them).}}
\label{fig:gpt-prompt}
\end{figure}

\rev{pplx-decider scores each query--candidate pair in a separate request (Figure~\ref{fig:decider-prompt}), and a candidate's score is the logit of the Yes criterion minus that of the No criterion. For the claim above, the positive scores $+$3.19 and the retained negative N1 $-$0.41. For reviewer matching, the state holds the whole reviewer profile.}

\begin{figure}[!htbp]\color{revcolor}
\begin{tcolorbox}[promptbox, title={pplx-decider request}]
\textrm{\textit{State:}}\\
Query:\\
Most children with COVID-19 have mild symptoms or have no symptoms at all.\par\medskip
Candidate:\\
A Mini Review on Current Clinical and Research Findings for Children Suffering from COVID-19\par\smallskip
Symptoms are mainly mild or even asymptomatic, which allow children to be a risk factor for transmission.\par\medskip
\textrm{\textit{Instruction:}} Should a search for the query return the candidate?\par\medskip
\textrm{\textit{Criteria:}}\\
Yes: the candidate is a relevant result for the query.\\
No: the candidate is not a relevant result for the query.
\end{tcolorbox}
\caption{\rev{The pplx-decider request for the positive of the HealthVer claim in Figure~\ref{fig:gpt-prompt}. The same request, with the task's query and candidate, is used on every set.}}
\label{fig:decider-prompt}
\end{figure}

\section[Negative filtering]{\rev{Negative filtering}}
\label{app:filter}

\rev{Table~\ref{tab:app-filter-train} gives the effect of the false-negative filter on each training task (\S\ref{sec:data-clean}), and Table~\ref{tab:app-filter-eval} that of GPT-6.1 relabeling on the development and test sets (\S\ref{sec:data-labels}).}

\begin{table}[!htbp]
  \centering
  \scriptsize
  \setlength{\tabcolsep}{4pt}
  \begin{adjustbox}{max width=\linewidth}
  \begin{tabular}{@{}l r r r r@{}}
    \toprule
    Task & Negatives scored & Removed & Rows & Rows that lost every negative \\
    \midrule
    Quote & 3.91M & 11.3\% & 283K & 10.5K (3.7\%) \\
    Paper & 8.90M & 11.2\% & 655K & 32.0K (4.9\%) \\
    Statement & 18.7M & 24.0\% & 1.49M & 26.5K (1.8\%) \\
    Abstractive descriptions & 7.14M & 14.0\% & 520K & 16 ($<$0.01\%) \\
    Citations & 57.0M & 5.9\% & 4.07M & 23.4K (0.6\%) \\
    Search & 4.56M & 24.7\% & 180K & 2.9K (1.6\%) \\
    Patent citations & 48.0M & 22.6\% & 4.43M & 4.2K (0.1\%) \\
    PatentMatch & 4.97M & 35.3\% & 126K & 7.3K (5.8\%) \\
    QASPER & 47K & 0.2\% & 2.1K & 0 \\
    BELB & 3.13M & 1.6\% & 107K & 633 (0.6\%) \\
    S2AND & \multicolumn{4}{l}{not filtered} \\
    \bottomrule
  \end{tabular}
  \end{adjustbox}
  \caption{\rev{False-negative filtering of the training splits.}}
  \label{tab:app-filter-train}
\end{table}

\begin{table}[!htbp]
  \centering
  \scriptsize
  \setlength{\tabcolsep}{4pt}
  \begin{adjustbox}{max width=\linewidth}
  \begin{tabular}{@{}l r r r r@{}}
    \toprule
    Task & Negatives judged & Remove & Borderline & Rows that lost every negative \\
    \midrule
    \rowcolor{ai2beige}\multicolumn{5}{@{}l}{\textit{Trained tasks}} \\ \midrule
    Quote & 214K & 22.7\% & 25.9\% & 3.2K (16.4\%) \\
    Paper & 220K & 27.4\% & 25.3\% & 1.3K (8.3\%) \\
    Statement & 261K & 21.6\% & 8.6\% & 595 (3.3\%) \\
    Abstractive descriptions & 87K & 10.8\% & 10.8\% & 0 \\
    Citations & 723K & 8.3\% & 4.8\% & 262 (1.8\%) \\
    Search & 54K & 20.8\% & 10.9\% & 14 (0.7\%) \\
    Patent citations & 616K & 14.2\% & 9.2\% & 1.1K (8.7\%) \\
    PatentMatch & 382K & 21.8\% & 25.5\% & 3.4K (25.6\%) \\
    QASPER & 35K & 2.6\% & 10.4\% & 0 \\
    BELB & 29K & 3.6\% & 9.0\% & 27 (2.7\%) \\
    S2AND & \multicolumn{4}{l}{gold labels, not relabeled} \\
    Quote, long context & 68K & 36.4\% & 31.3\% & 4.3K (43.3\%) \\
    Long-query paper & 38K & 26.4\% & 28.0\% & 65 (3.5\%) \\
    Long-query quote & 48K & 12.1\% & 21.4\% & 272 (5.7\%) \\
    \midrule
    \rowcolor{ai2beige}\multicolumn{5}{@{}l}{\textit{Held-out tasks}} \\ \midrule
    MDCR & 25K & 13.9\% & 7.0\% & 35 (1.9\%) \\
    MeSH (2 sets) & 203K & 13.5\% & 4.6\% & 1.0K (5.0\%) \\
    GSRM & 10K & 3.9\% & 6.5\% & 12 (2.4\%) \\
    MIR & 6.6K & 3.9\% & 10.9\% & 0 \\
    SciFact & 8.4K & 2.6\% & 7.7\% & 0 \\
    HealthVer & 96K & 17.5\% & 14.3\% & 2 (0.1\%) \\
    CURE & 726K & 6.5\% & 15.1\% & 10 (0.1\%) \\
    BioASQ answers & 442K & 1.6\% & 4.0\% & 32 (0.3\%) \\
    BioASQ Synergy papers & 846K & 4.1\% & 4.3\% & 0 \\
    BioASQ Synergy snippets & 1.06M & 1.7\% & 2.9\% & 48 (0.2\%) \\
    \midrule
    \rowcolor{ai2beige}\multicolumn{5}{@{}l}{\textit{Test-only sets}} \\ \midrule
    LitSearch & 11K & 1.6\% & 4.6\% & 1 (0.2\%) \\
    RELISH & 53K & 15.8\% & 10.2\% & 644 (8.4\%) \\
    SciDocs & 99K & 11.8\% & 15.9\% & 1 ($<$0.1\%) \\
    NFCorpus & 615K & 1.6\% & 3.0\% & 25 (0.2\%) \\
    TREC-COVID & 1.23M & 7.8\% & 13.2\% & 0 \\
    TREC BioGen & 34K & 40.3\% & 16.1\% & 26 (3.1\%) \\
    LR-Bench (2 sets) & 15K & 4.3\% & 10.5\% & 68 (9.6\%) \\
    ADHTEB & 5.5K & 2.2\% & 6.3\% & 13 (5.7\%) \\
    PatenTEB (8 sets) & 108K & 1.2\% & 4.5\% & 192 (3.8\%) \\
    PatRepEval (11 sets) & 1.71M & 48.8\% & 15.2\% & 45K (38.9\%) \\
    \bottomrule
  \end{tabular}
  \end{adjustbox}
  \caption{\rev{GPT-6.1 based filtering of the evaluation splits of \suite.}}
  \label{tab:app-filter-eval}
\end{table}

\clearpage  %
\section[Baseline settings]{\rev{Baseline settings}}
\label{app:baselines}

\begin{table}[!htbp]\color{revcolor}
  \centering
  \footnotesize
  \setlength{\tabcolsep}{4pt}
  \begin{adjustbox}{max width=\linewidth}
  \begin{tabular}{@{}l r r r l l@{}}
    \toprule
    Model & Params & Dim. & Max tokens & Score & Input format \\
    \midrule
    \rowcolor{ai2beige}\multicolumn{6}{@{}l}{\textit{General-purpose embedders}} \\
    \harrier, harrier-270M & 0.6B, 270M & 1,024, 640 & 4,096 (32K) & cosine & task instruction on every query \\
    Octen-Embedding-0.6B, 4B & 0.6B, 4B & 1,024, 2,560 & 4,096 (32K) & cosine & task instruction on every query \\
    Qwen3-Embedding-0.6B, 4B & 0.6B, 4B & 1,024, 2,560 & 4,096 (32K) & cosine & task instruction on every query \\
    mxbai-large & 335M & 1,024 & 512 & cosine & its fixed query prefix \\
    DenseOn & 149M & 768 & 512 & cosine & its query and document prefixes \\
    \rowcolor{ai2beige}\multicolumn{6}{@{}l}{\textit{Science embedders}} \\
    \spectertwo (proximity) & 110M & 768 & 512 & Euclidean & proximity adapter on both sides \\
    \spectertwo (ad-hoc query) & 110M & 768 & 512 & Euclidean & ad-hoc adapter on queries \\
    SciNCL & 110M & 768 & 512 & Euclidean & title [SEP] abstract \\
    SciTBERT & 149M & 768 & 512 & cosine & title [SEP] abstract \\
    Qwen3-Embedding-0.6B-academic & 0.6B & 1,024 & 4,096 (32K) & cosine & task instruction on every query \\
    \rowcolor{ai2beige}\multicolumn{6}{@{}l}{\textit{Patent embedders}} \\
    PaECTER & 344M & 1,024 & 512 & cosine & title [SEP] abstract \\
    patembed-large & 344M & 1,024 & 512 & cosine & PatenTEB prompts; elsewhere ours, their style \\
    patembed-large (no prompt) & 344M & 1,024 & 512 & cosine & none \\
    \rowcolor{ai2beige}\multicolumn{6}{@{}l}{\textit{Late interaction}} \\
    pplx-embed-v2-late-0.6B & 0.6B & 128/token & 512 / 1,000 & MaxSim & its query and document markers \\
    LateOn & 149M & 128/token & 512 / 1,000 & MaxSim & its query and document prefixes \\
    \specterthree-late & 0.6B & 128/token & 8,192 / 8,192 & mean MaxSim & task instruction on asymmetric queries \\
    \rowcolor{ai2beige}\multicolumn{6}{@{}l}{\textit{Rerankers}} \\
    \zerank & 4B & -- & 4,096 (32K) & Yes logit & raw query and document \\
    pplx-decider, pplx-decider-flash & 27B, 4B & -- & 32K & Yes$-$No margin & decider prompt (Appendix~\ref{app:label-prompts}) \\
    \zerank + pplx-decider & -- & -- & -- & z-score average & -- \\
    \rowcolor{ai2beige}\multicolumn{6}{@{}l}{\textit{Ours}} \\
    \specterthree-small, base, large & 270M, 0.6B, 4B & 640, 1,024, 2,560 & 4,096 (32K) & cosine & task instruction on asymmetric queries \\
    \bottomrule
  \end{tabular}
  \end{adjustbox}
  \caption{\rev{Settings of every model we score. \emph{Max tokens}: input length on the regular sets, with the whole-paper set in brackets; for late interaction, query / document. \emph{Task instruction}: our instruction for the set, in the model's own instruction format; documents carry none. \spectertwo and SciNCL read title [SEP] abstract. Decoder embedders use last-token pooling; mxbai-large, DenseOn, \spectertwo and SciNCL use the [CLS] vector, and SciTBERT, PaECTER and patembed-large mean pooling. Retrieval (\S\ref{sec:data-eval}) uses the same settings.}}
  \label{tab:app-baselines}
\end{table}

\section[Late-interaction training]{\latenew{Late-interaction training}}
\label{app:late}

\latenew{Table~\ref{tab:app-late-train} gives the untrained and trained scores of the late-interaction models of \S\ref{sec:late} next to \specterthree-base, and Table~\ref{tab:app-late-sets} the test sets on which the trained late models are furthest ahead of and behind \specterthree-base. late-24L and late-v1 are trained exactly like \specterthree-late (same rows, instructions, teacher scores, hyperparameters and 1,682 updates) and scored in the same harness at their last checkpoint. late-v1's shipped configuration pads or cuts every query to 32 tokens; we keep the 32-token minimum but lift the cap, so it reads queries as long as the other late models do.}

\begin{table}[!htbp]
  \color{latecolor}
  \centering
  \footnotesize
  \setlength{\tabcolsep}{3.5pt}
  \begin{adjustbox}{max width=\linewidth}
  \begin{tabular}{@{}l rrrr@{}}
    \toprule
    Model & All (54) & Trained (17) & Held-out (9) & Test-only (28) \\
    \midrule
    \harrier & .792 & .763 & .861 & .787 \\
    \rowcolor{ai2pinklight}\specterthree-base & .828 {\scriptsize($+$.037)} & .828 {\scriptsize($+$.065)} & .894 {\scriptsize($+$.033)} & .807 {\scriptsize($+$.020)} \\
    \midrule
    pplx-embed-v2-late-0.6B & .771 & .769 & .836 & .751 \\
    \rowcolor{ai2pinklight}\specterthree-late & .824 {\scriptsize($+$.054)} & .824 {\scriptsize($+$.055)} & .899 {\scriptsize($+$.063)} & .800 {\scriptsize($+$.050)} \\
    late-24L & .829 {\scriptsize($+$.059)} & .837 {\scriptsize($+$.068)} & .903 {\scriptsize($+$.067)} & .801 {\scriptsize($+$.051)} \\
    \midrule
    pplx-embed-v1-late-0.6B & .727 & .671 & .814 & .734 \\
    late-v1 & .800 {\scriptsize($+$.072)} & .787 {\scriptsize($+$.116)} & .876 {\scriptsize($+$.061)} & .783 {\scriptsize($+$.049)} \\
    \bottomrule
  \end{tabular}
  \end{adjustbox}
  \caption{\latenew{Untrained and trained scores of \specterthree-base and of three late-interaction models trained with the \specterthree-late recipe, on the test sets of Table~\ref{tab:late} (nDCG@10; in brackets, the change from the untrained model the row starts from: \specterthree-base from \harrier, \specterthree-late and late-24L from pplx-embed-v2-late-0.6B, late-v1 from pplx-embed-v1-late-0.6B). Every trained model sees the release data for 1,682 updates. late-24L: pplx-embed-v2-late-0.6B with the 12 Qwen3.5-0.8B-Base layers it lacks put back, initialized to start as pplx-embed-v2-late-0.6B. late-v1: pplx-embed-v1-late-0.6B, which has the Qwen3-0.6B architecture of \harrier. Untrained pplx-embed-v1-late-0.6B pads or cuts every query to 32 tokens, as released, except on long-context quote, the long-query sets and Assignee Patent Match, where it reads queries of up to 8,192 tokens, as late-v1 does.}}
  \label{tab:app-late-train}
\end{table}

\begin{table}[!htbp]
  \color{latecolor}
  \centering
  \footnotesize
  \setlength{\tabcolsep}{3.5pt}
  \begin{adjustbox}{max width=\linewidth}
  \begin{tabular}{@{}l rrrr@{}}
    \toprule
    Set & \specterthree-base & Late gap & late-v1 gap & Gap before training \\
    \midrule
    \rowcolor{ai2beige}\multicolumn{5}{@{}l}{\textit{Helped most}} \\
    TREC BioGen & .906 & $+$.059 & $+$.033 & $+$.039 \\
    TREC-COVID (50 queries) & .694 & $+$.039 & $+$.019 & $+$.004 \\
    Long-query paper & .741 & $+$.038 & $+$.009 & $+$.041 \\
    CURE & .776 & $+$.038 & $-$.054 & $+$.008 \\
    Quote, long context & .877 & $+$.034 & $+$.008 & $+$.024 \\
    BioASQ Synergy papers & .964 & $+$.026 & $+$.018 & $+$.023 \\
    Paper & .829 & $+$.018 & $-$.017 & $+$.012 \\
    \rowcolor{ai2beige}\multicolumn{5}{@{}l}{\textit{Hurt most}} \\
    Long-query quote & .840 & $-$.086 & $-$.267 & $+$.170 \\
    PatRepEval patent $\rightarrow$ inventor's paper & .681 & $-$.073 & $-$.083 & $-$.162 \\
    SciDocs & .486 & $-$.064 & $-$.038 & $-$.061 \\
    PatRepEval patent $\rightarrow$ cited paper & .675 & $-$.048 & $-$.094 & $-$.142 \\
    PatRepEval paper co-citation & .659 & $-$.030 & $-$.059 & $-$.074 \\
    PatRepEval paper $\rightarrow$ citing patent & .727 & $-$.029 & $-$.079 & $-$.060 \\
    PatRepEval paper $\rightarrow$ author's patent & .704 & $-$.028 & $-$.049 & $-$.108 \\
    PatRepEval assignee patent match & .622 & $-$.024 & $-$.040 & $-$.044 \\
    PatRepEval same inventor & .720 & $-$.016 & $-$.049 & $-$.098 \\
    \bottomrule
  \end{tabular}
  \end{adjustbox}
  \caption{\latenew{Test sets on which late interaction helps and hurts most (nDCG@10). \emph{Late gap}: the mean of \specterthree-late and late-24L minus \specterthree-base, both trained on the release data; rows are the seven highest and nine lowest late gaps among the sets where the two late models agree in sign (5 of the 54 sets, among them quote and QASPER, do not). \emph{late-v1 gap}: late-v1 minus \specterthree-base. \emph{Gap before training}: pplx-embed-v2-late-0.6B minus \harrier, both untrained.}}
  \label{tab:app-late-sets}
\end{table}

\end{document}